\documentclass[letterpaper]{article} 
\newif\ifcameraready
\camerareadyfalse
\ifdefined\BuildPreprint \camerareadyfalse \fi 

\ifcameraready
\usepackage{aaai2027}  
\usepackage[hyphens]{url}  
\usepackage{graphicx} 
\usepackage{natbib}  
\usepackage{caption} 
\usepackage{booktabs}
\makeatletter
\newcommand{\UsePdfPageGroup}{%
  \ifdefined\Gread@transgrouptrue
    \let\Gread@transgrouptrue\Gread@transgroupfalse
  \fi
}
\makeatother

\DeclareRobustCommand{\organizeit}{\textsc{Organize}\textsc{It}}

\else
  \let\OrganizeItAddContentsLine\addcontentsline
\usepackage[preprint]{aaai2027}
\usepackage[hyphens]{url}  
\usepackage{graphicx} 
\makeatletter
\newcommand{\UsePdfPageGroup}{%
  \ifdefined\Gread@transgrouptrue
    \let\Gread@transgrouptrue\Gread@transgroupfalse
  \fi
}
\makeatother
\usepackage{natbib}  
\usepackage{caption} 
\usepackage{algorithm}
\usepackage{algorithmic}

\usepackage{newfloat}
\usepackage{listings}
\DeclareCaptionStyle{ruled}{labelfont=normalfont,labelsep=colon,strut=off} 
\floatstyle{ruled}
\newfloat{listing}{tb}{lst}{}
\floatname{listing}{Listing}

\usepackage{booktabs}

\DeclareRobustCommand{\organizeit}{%
  \textsc{Organize}\textsc{It}%
}

\usepackage{xcolor}

\usepackage{upquote}   
\DeclareFontFamilySubstitution{TS1}{cmtt}{lmtt}

\lstdefinestyle{prompt}{
    basicstyle=\ttfamily\small,
    columns=fullflexible,
    keepspaces=true,
    breaklines=true,
    breakatwhitespace=false,
    showstringspaces=false,
    frame=single,
    framerule=0.4pt,
    xleftmargin=0.5em,
    xrightmargin=0.5em,
    aboveskip=0.8em,
    belowskip=0.8em
}

\definecolor{promptrule}{gray}{0.55}
\lstdefinestyle{promptblock}{
    basicstyle=\ttfamily\footnotesize,
    frame=leftline,
    framerule=1.1pt,
    rulecolor=\color{promptrule},
    framexleftmargin=3pt,
    framexrightmargin=1pt,
    xleftmargin=5pt,
    xrightmargin=0pt,
    columns=fullflexible,
    keepspaces=true,
    breaklines=true,
    breakatwhitespace=true,
    breakindent=0.6em,
    postbreak=\mbox{\textcolor{promptrule}{$\hookrightarrow$}\hspace{0.2em}},
    numbers=none,
    showstringspaces=false,
    captionpos=t,
    abovecaptionskip=0.4em,
    belowcaptionskip=0.3em,
    aboveskip=1.0em,
    belowskip=1.0em,
}
\fi
\title{OrganizeIt: Compiling Generated Images into Tidy Tabletop Arrangements}
\author{
    Junshan Huang,
    Xiyu Ke,
    Jintong Li,
    Litao Liu,
    Duo Zhang,
    Jingjin Yu
}
\affiliations{
    Rutgers University\\
    Piscataway, NJ 08854, USA\\
    \{junshan.huang, xiyu.ke, jintong.li, litao.liu, duo.zhang, jingjin.yu\}@rutgers.edu
}

\makeatletter
\g@addto@macro\@maketitle{%
    \par
    \vspace{0.8em}
    {\centering
        \UsePdfPageGroup
        \includegraphics[width=\textwidth]{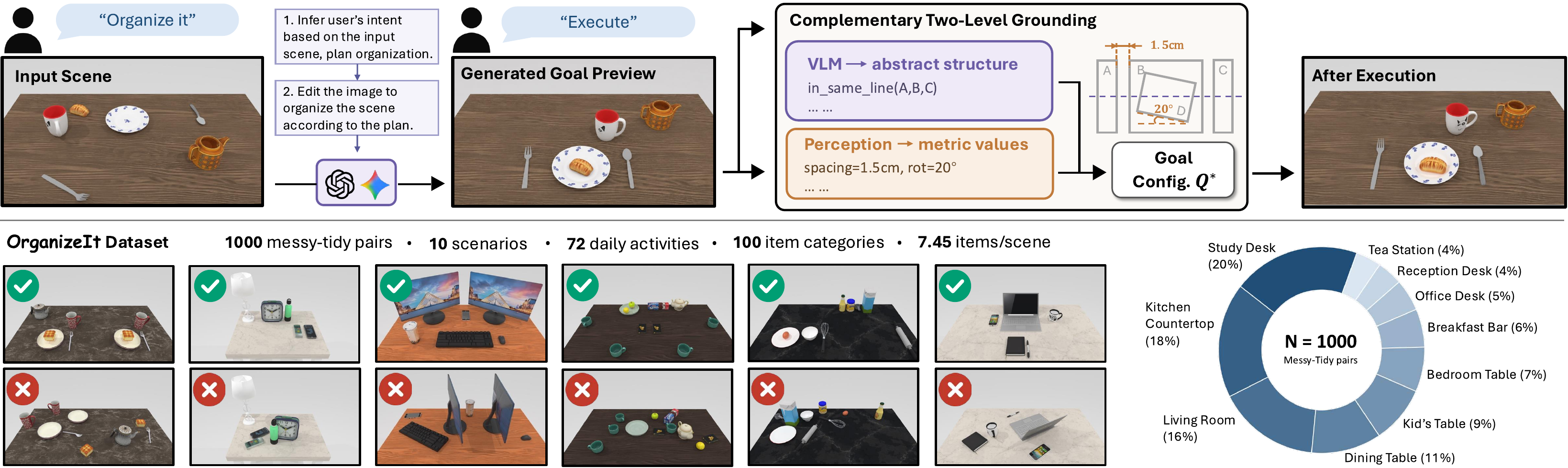}
        \par
        \captionof{figure}{
        Upper: \organizeit{} turns a high-level request into robot execution by first generating a tidy goal image, then compiling it into an executable target configuration $Q^\ast$: a VLM reads relational structure from the goal image, while perception grounds its metric parameters against the real scene.
        Lower: the \organizeit{} dataset. 1{,}000 human-verified
        messy--tidy pairs spanning 10 scenario types, 72 daily activities, and
        100 object categories, averaging 7.45 objects per scene. Each example
        pairs a tidy scene (green check) with a messy scene built from the
        same objects (red cross); the ring chart shows the scenario
        distribution.}
        \label{fig:overview}
    }
    \vspace{0.5em}
}
\makeatother

\ifcameraready
  \newcommand{\editiontext}[2]{#1}
\else
  \newcommand{\editiontext}[2]{#2}
\fi

\begin{document}
\maketitle
\begin{abstract}
We present \organizeit{}, a framework that uses visual and commonsense priors for open-ended tabletop organization. Given an RGB-D observation of a cluttered scene and a brief instruction (e.g., ``organize it''), a vision--language model (VLM) infers the intent as an object-wise organization plan, which an image generator renders as a tidy preview; \organizeit{} then carries out the arrangement.
The preview, however, commits in pixels rather than in directly usable poses. A key insight we establish is that tidiness is a joint function of object--object spatial relationships and each object's individual placement and pose: registering objects independently recovers only the latter, and the uncoupled errors leave the depicted rows and alignments ragged.
We parse the preview through two channels. The VLM channel compiles the depicted relational structure into an arrangement program with open metric parameters; the perception channel fills them by registering reconstructed meshes against the preview, supplying the spacings, offsets, and off-axis orientations language cannot state precisely. Evaluating the completed program derives all target poses jointly, so the depicted relational structure is preserved by construction, and the same program drives execution.
For validation, we build the \organizeit{} dataset: 1{,}000 human-verified messy--tidy pairs spanning 72 daily activities, 100 object categories, and 766 assets, with an open-ended pairwise evaluation protocol. On SG-Bot's own 90-scene benchmark and relation-graph input, three different VLM judges all prefer {\organizeit{}}, by 17.8 to 21.1 tidiness points. Across 1{,}000 scenes, the full system's tidiness win rate exceeds its loss rate against either single-channel ablation by at least 32.9 points, and a six-rater human study finds the primary judge's tidiness verdicts statistically equivalent to a human rater's. Real-robot trials in four tabletop domains demonstrate physical execution.
\end{abstract}

\ifcameraready
\begin{links}
    \link{Project page}{https://ru-arcl.github.io/OrganizeIt/}
    \link{Extended version}{https://arxiv.org/abs/2612.04581}
\end{links}
\else
\begin{links}
    \link{Project page}{https://ru-arcl.github.io/OrganizeIt/}
\end{links}
\noindent\textit{This is the extended version of the paper of the same title accepted at AAAI-27.}\par\medskip
\fi

\section{Introduction}
Presented with a messy scene, a capable household robot should readily
execute a request as simple as ``organize it.'' Yet such a
request gives neither a target arrangement structure nor object-level
placement constraints: what counts as acceptable depends on the
activity, the objects, and the user's intent, none of it stated
verbatim. The robot must turn an underspecified instruction into a
concrete multi-object goal and realize it precisely.
Existing methods make goals executable through
pre-specified relations, learned layout priors, or direct pose
prediction~\cite{structformer,structdiffusion,sgbot,setitup}.
Open-ended requests add an additional challenge: a system must first decide
what the target scene should be. Image generation offers a natural
bridge~\cite{kapelyukh2023dalle,mendez2024everyday,chen2025goalvla},
rendering one concrete tidy alternative that commits to grouping,
alignment, spacing, and orientation. Such an image, however, commits
in pixels rather than poses and carries perspective and other
inaccuracies: it shows what the result should look like, not where
each real object should go.

The difficulty runs deeper than geometric imperfection. A key insight
we establish is that \emph{tidiness is a joint function of
object--object spatial relationships and each object's individual
placement and pose}: a scene reads as tidy only when both hold at
once, so neither suffices alone. If several pens are
depicted as an evenly spaced row, registering each independently
attends only to individual placement: every pen lands near its
counterpart, yet the row comes out ragged because the errors are
uncoupled. A VLM has the complementary limitation: it recognizes the
row and its shared orientation, but not the exact spacing, offset, or
off-axis angle execution requires. A generated goal thus holds two
layers: \emph{relational structure}, recovered by semantic reasoning,
and \emph{metric instantiation}, which requires geometric measurement;
tidiness emerges only when the two are resolved together.

\organizeit{} treats a generated goal not as an
image to imitate but as a program to compile
(Figure~\ref{fig:overview}). A dual-channel compiler
 reads the generated preview: the VLM channel compiles the depicted relational
structure into an arrangement program with metric parameters left
open; the perception channel fills them by registering the real
objects against the preview at true scale. Evaluating the completed
program derives all target poses jointly, so shared lines, stacks, and insertions hold exactly by construction rather than emerging from independent estimates, while spacings and offsets remain adjustable for feasibility.

The same program then serves as a persistent contract for
relation-preserving refinement, execution planning, and post-execution
repair.

This paper makes three main contributions.
\begin{itemize}
    \item We identify tidiness as a joint function of object--object
    spatial relations and individual object placement, and accordingly
    cast the grounding of generated visual goals as compilation,
    introducing a dual-channel compiler: a VLM extracts relational
    structure into an arrangement program, while perception resolves
    its open metric parameters, so evaluating it yields jointly
    constrained target poses.

    \item We develop \organizeit{}, an end-to-end system applied to zero-shot
    tabletop organization requiring no pre-existing CAD models: from a
    single RGB-D observation and an underspecified instruction, it
    generates an inspectable preview, compiles it into a
    relation-preserving arrangement, and executes that arrangement on
    a real robot.

    \item We introduce the \organizeit{} dataset and benchmark: 1,000
    human-verified messy--tidy pairs across 72 daily activities, 100
    object categories, and 766 assets, with an open-ended, bidirectional pairwise protocol whose tidiness verdicts are validated against human raters.
\end{itemize}

Against SG-Bot~\cite{sgbot} on its own 90-scene benchmark and relation-graph input, three
different VLM judges all prefer \organizeit{} on both
tidiness and user intent. On 1,000 benchmark scenes, its tidiness win rate exceeds its
loss rate against either single-channel variant by at least 32.9
points, with the trend confirmed by a second judge. In a six-rater human study of tidiness, the primary VLM judge is statistically equivalent to a human rater. We also test how reliably a UR5e executes the generated plans in 20 scenes across four domains (\S\ref{sec:exp-real}). In completed runs, mean errors are about a centimeter for line alignment and spacing and about a degree for axis alignment.

\begin{figure*}[t]
    \centering
    \includegraphics[
        width=\textwidth
    ]{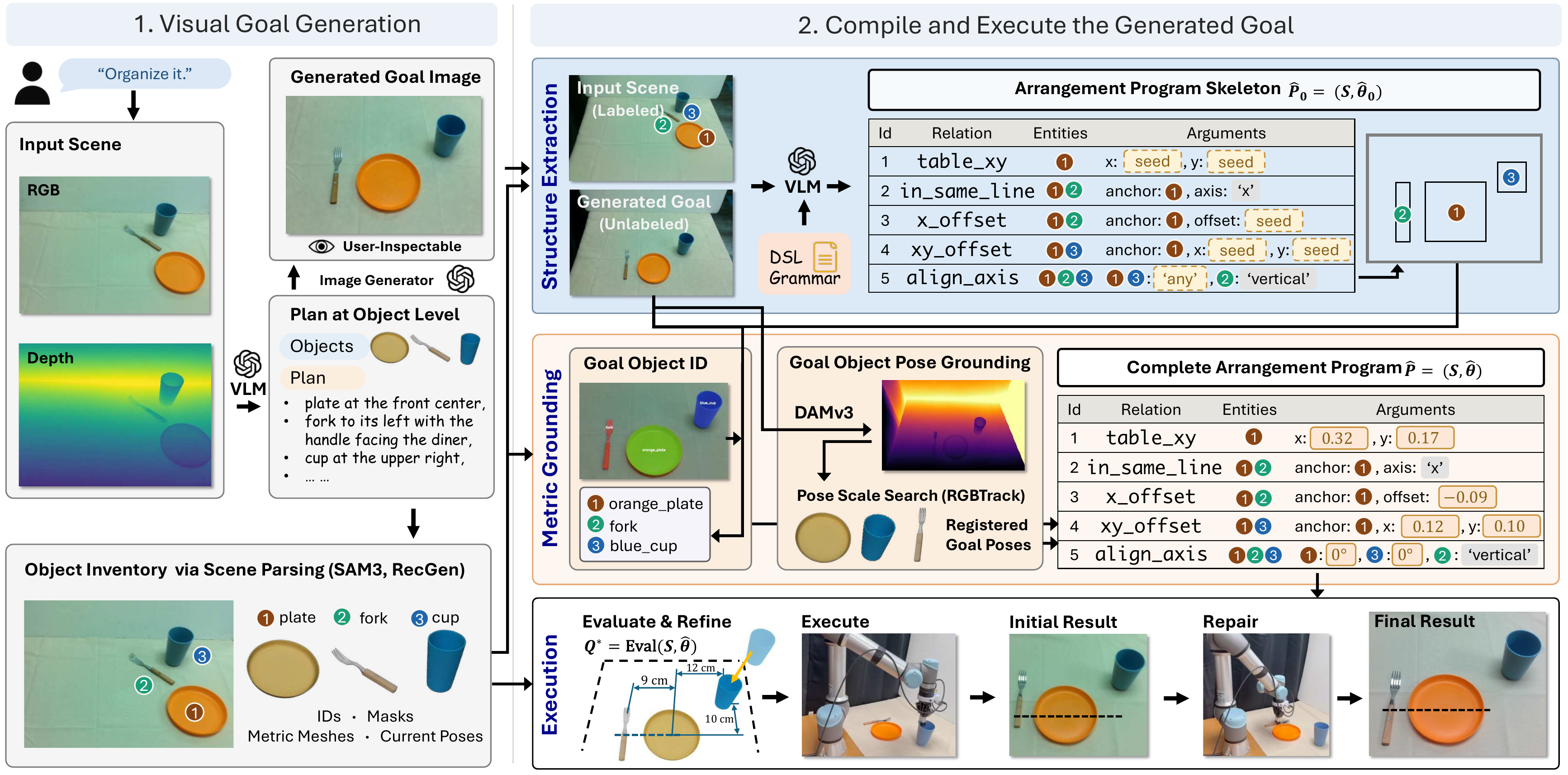}

    \caption{
Overview of \organizeit{}. Given a cluttered RGB-D observation and
a high-level instruction, a VLM produces an object-wise organization
plan, which an image generator renders as a tidy preview. The real
scene provides an authoritative inventory of object identities and
geometry. A dual-channel compiler extracts relational structure with
a VLM and grounds metric parameters through perception; the completed
program is refined into collision-free targets that drive
dependency-aware execution and post-execution repair.
}




    \label{fig:pipeline}
\end{figure*}

\section{Related Work}

\paragraph{Generative models as goal specification} Generative models increasingly specify robot goals in image or video space. Prior work recovers object-level targets from a generated goal image by matching, pose estimation, or 3D registration~\cite{kapelyukh2023dalle,mendez2024everyday,jin2025paca,chen2025goalvla,wang2026lamp}, renders and scores imagined arrangements in a reconstructed 3D scene~\cite{kapelyukh2024dream2real}, generates visual subgoals for goal-conditioned control~\cite{black2024susie,liu2026foam}, or turns video plans into actions via inverse dynamics or policies~\cite{du2023unipi,ajay2023hip,du2024vlp}. These make generated states actionable, but their executable representations are local transformations or ordered plans, which leave the joint structure of a complete arrangement implicit. \organizeit{} instead reads one image as a specification of the whole arrangement, compiling its relational structure into a program that perception grounds.

\paragraph{Semantic rearrangement priors}
Semantic rearrangement needs priors to infer desirable configurations from underspecified goals. Prior work learns layout distributions from task-specific data~\cite{structformer,structdiffusion,zeng2024lvdiffusor,lego_net}, inherits commonsense priors from image generators~\cite{kapelyukh2023dalle}, LLMs~\cite{tidybot}, and VLMs~\cite{chen2025dreamarrangement}, encodes structure through relation graphs or programs~(\citealp{sgbot}; \mbox{\citealp{setitup};} \citealp{llmgrop}), optimizes complete configurations to jointly satisfy compositional relations~\cite{gkanatsios2023energy}, or searches arrangements under geometric or learned tidiness objectives~\cite{lgmcts,tsmcts}. Embodied tidying benchmarks encode similar commonsense priors~\cite{housekeep,tidee}, and LLMs and VLMs can write executable plans or programs directly~\cite{saycan,codeaspolicies,progprompt,voxposer}, though \organizeit{}'s program declares the goal arrangement rather than the action sequence. Closest to ours, Set It Up~\cite{setitup} separates abstract relations from pose grounding but derives poses with compositional diffusion models; {\organizeit{}} instead reads both the relations and their metric values from one generated image, and combines two priors: a VLM resolves the instruction into an object-wise organization plan, supplying semantic structure, and an image generator instantiates that plan as a tidy arrangement, supplying fine-grained metric cues.

\paragraph{Evaluating tidiness}
Prior work evaluates tidiness using target-matching metrics~\cite{sgbot,huknolling}, predefined semantic or physical constraints~\cite{structformer,structdiffusion,lgmcts}, human judgments and task-specific checks~\cite{kapelyukh2023dalle,zeng2024lvdiffusor,setitup}, or learned discriminators~\cite{tsmcts}. VLMs now serve as scalable judges~\cite{gpt4vevaluator}, and pairwise comparison suits open-ended organization, needing neither a reference nor an absolute scale, though such judges can be order-sensitive~\cite{mjbench,zheng2023judging,wang2024fairevaluators}. We therefore collect bidirectional pairwise VLM judgments on post-execution images for tidiness and user-intent alignment, with tidiness verdicts validated against human raters.

\section{Method}
\label{sec:method}

\subsection{Overview and Problem Setup}
\label{sec:overview}

We study messy scene organization from a single calibrated RGB-D
observation and a high-level instruction. The scene contains objects
$\mathcal{O}=\{o_1,\dots,o_N\}$, and the system must ground a target
configuration $Q^\ast=(q_1^\ast,\dots,q_N^\ast)$, then find a feasible
pick-and-place sequence realizing it. An ordinary placement leaves an
object upright on a support surface, so we parameterize it by a $\mathrm{SE}(2)$
pose $q_i=(x_i,y_i,\psi_i)$ with $\psi_i$ the yaw in
the table frame; height is fixed by the table or a declared support
relation together with the reconstructed geometry. Perception
estimates full 6-DoF poses, so a depicted non-planar reorientation
retains its complete orientation.

We assume a roughly frontal view of the tabletop. Figure~{\ref{fig:pipeline}} summarizes the system. Stage~1 converts the observation and instruction into an inspectable tidy preview, the \emph{goal image} ({\S\ref{sec:goalgen}}). Stage~2 is a dual-channel
compiler: a VLM
compiles the depicted relational structure into an arrangement program
with metric values left open (\S\ref{sec:program}), and perception
grounds them from the goal image and real object geometry
(\S\ref{sec:grounding}). The result is refined for
feasibility, ordered by a dependency-aware planner, and executed
(\S\ref{sec:execution}).

The real scene is parsed once: we segment the observation~\cite{sam3},
register every detected object as a persistent entity, and reconstruct
a complete mesh for each~\cite{recgen}, which the calibrated depth
places at metric scale and current pose. This parse supplies the
inventory and geometry used downstream. All system-internal VLM calls
use GPT-5.5, and all goal images are generated by GPT-Image-2~\cite{openai_chatgpt_images_2_2026}.

\subsection{Scene-Aware Goal Generation}
\label{sec:goalgen}

The instruction ranges from a generic ``organize it'' to a
task-specific description supplying additional context, e.g., which
side of the table the user will sit at, but never object-level poses.

A single VLM call infers the scene context and drafts an object-wise
organization plan assigning each object a functional role and a coarse
placement in natural language, for example ``place the teapot at the
upper right, with its spout toward the mug.'' Passing the observation
and this plan to an image generator yields a tidied version of
the same scene. The plan separates semantic organization from
rendering: the VLM decides what the arrangement accomplishes, the
generator commits it to a concrete layout.

In our evaluation the first generated image is used directly; interactively, the user may request edits until satisfied. The accepted image carries the tidying intent into Stage~2, while the observed scene remains authoritative for which objects exist (\S\ref{sec:program}).

\subsection{Arrangement Structure Extraction}
\label{sec:program}

\paragraph{The language.}
We introduce a domain-specific language (DSL) for the depicted
structure. An arrangement program is $P=(S,\theta)$: the skeleton $S$
is an ordered list of relation declarations, each naming a relation
type, its entities, an optional anchor, and discrete arguments;
$\theta$ holds the continuous fields they expose. Extraction fixes $S$
and leaves $\theta$ open.

Declaration order is part of the semantics: any anchor a relation
reads must have been written earlier, inducing a define-before-use
dependency. Each relation declares its write-set over
$(o_i.x,o_i.y,o_i.\psi)$: \texttt{in\_holder} writes all three,
whereas \texttt{on\_top\_of} writes only the support relation that
fixes height, leaving a stacked object's planar variables to other
declarations. Every scalar pose variable is written exactly once, so a
pose may be assembled from several relations but never overwritten,
making inventory coverage, define-before-use, and write conflicts
statically checkable. A deterministic evaluator $\mathrm{Eval}(S,\theta)$
unrolls the declarations in order into a complete target configuration.
Table~\ref{tab:dsl} summarizes the minimal relation vocabulary.

\paragraph{Program synthesis.}
A VLM synthesizes the program from two images: the real scene with numbered segmentation masks, which binds program variables to entities, and the unlabeled goal image. The prompt supplies the
grammar and an inventory contract: a well-formed program over exactly
the registered inventory. Hallucinated objects are ignored; objects
missing from the goal image are completed from the depicted structure
or commonsense, so a three-pen row may extend to all six registered
pens. Because many programs evaluate to similar poses, we bias
synthesis toward higher-order relations rather than equivalent chains
of pairwise offsets: a shared-line and even-spacing declaration keeps
a row a row when its values change, whereas an offset chain does not. A program failing a static check is returned to the VLM with the error report; on the 1{,}000 benchmark scenes, 994 programs pass on the first attempt and the other six on the second.
The VLM may also provide initial parameter values to render a rough layout for reference-mask assignment~(\S\ref{sec:grounding}).

\subsection{Metric Grounding: The Program Parameters}
\label{sec:grounding}

\paragraph{Reference-mask assignment.}
Segmenting the goal image yields candidate masks, possibly duplicated,
merged, distorted, or hallucinated. To guide assignment we produce a
top-down layout render of the program, with every mesh at its seeded
pose and scale, so the render carries the authoritative inventory
while roughly following the depicted layout. A VLM then assigns
one reference mask per entity using layout and category cues; entities
may share a mask, unused masks are discarded, and the program rather
than the registration separates entities sharing one. The mask defines
the pose-detection region; the VLM supplies no metric value.

\paragraph{Parameter filling.}
The goal image has no measured depth. We estimate monocular
depth~\cite{depth_anything_3} and rectify it against the world table
plane, giving a pseudo-RGB-D observation in the
table frame. Each mesh is registered to it within its reference mask;
because that depth is only approximately metric and generation can
distort apparent scale, registration searches jointly over scale and
pose~\cite{guo2025rgbtrack,foundationpose}, refined by
render-and-compare.

A registration is a measurement, not a target: traversing the ordered program, perception fills only its open fields, and each declaration either measures a value from the relevant registered pose or derives what it writes from an earlier anchor. If $A$ is anchored on the table and $B$ shares $A$'s $y$, the shared-line declaration sets $B.y=A.y$ and only $B.x$ comes from $B$'s registration; offsets, spacings, and custom (off-axis) orientations follow analogously, with render-and-compare resolving the $180^\circ$ ambiguity that axis-aligned declarations leave\editiontext{. For the grounding procedure, see the extended version~\cite{huang2026organizeit}.}{ (Appendix~{\ref{app:dof_fill}}).} Writing $\hat{\theta}$ for the filled parameters, $\mathrm{Eval}(S,\hat{\theta})$ then produces $Q^\ast$: the evaluator never corrects poses independently, so every declared relation holds exactly before refinement.

\begin{table}[t]
\centering

\setlength{\tabcolsep}{3pt}
\small
\begin{tabular*}{\linewidth}{@{\extracolsep{\fill}}lll@{}}
\toprule
Relation & Writes & Arguments \\
\midrule
\texttt{table\_x/y} & $o.x$ and/or $o.y$ & position \\
\texttt{x/y\_offset\_from} & $o.x$ and/or $o.y$ & offset \\
\texttt{in\_same\_line} & $o.x$ or $o.y$ & axis \\
\texttt{evenly\_spaced} & $o.x$ or $o.y$ & axis, order, \\
 & & spacing, mode \\
\texttt{in\_holder} & $o.x$, $o.y$, $o.\psi$ & --- \\
\texttt{align\_axis} & $o.\psi$ & hori., vert., custom, any \\
\texttt{on\_top\_of} & support relation & --- \\
\bottomrule
\end{tabular*}

\caption{The relation vocabulary. $o$ denotes a constrained object.
The third column lists each relation's arguments; discrete arguments
belong to $S$, continuous ones to $\theta$. Relation names are
abbreviated for brevity. \editiontext{See the extended version for the}{See Appendix~\ref{app:dsl_vocabulary} for the}
full vocabulary and semantics.}
\label{tab:dsl}
\end{table}

\subsection{Refinement and Execution}
\label{sec:execution}

The evaluated configuration may still collide or extend beyond the table, since the generated viewpoint and geometry are imperfect. We resolve these by refining the metric parameters $\theta$ under the relational constraints of $S$. Shared lines, stacks, and insertions are preserved exactly, while even spacing becomes a soft objective (median gap deviation 1.76\,mm). Collision checks use two representations: reconstructed meshes, complete but approximate, and observed partial point clouds transformed to the candidate targets, sensor-grounded but incomplete. The final layout must be collision-free under both and within the table boundary, yielding one rigid transformation per entity\editiontext{.}{ (Appendix~{\ref{app:layout_optimization}}).} Across the 1{,}000 benchmark layouts, refinement reduces collision and out-of-table rates from 42.1\% and 26.0\% to zero.

Following prior work~\cite{zhang2025sdar}, we order the moves with a
dependency graph in which an edge $(i,j)$ means $i$ cannot move before
$j$ is handled: $j$ rests on or overhangs $i$, occupies its goal
region, or is its goal support. Depth-first search with backtracking
finds an executable sequence of goal and buffer \editiontext{moves,}{moves
(Appendix~\ref{app:dependency}),} exploring direct goal moves before buffer moves, so a dependency cycle is broken by relocating one movable blocker to a buffer pose.

Planar targets are executed by top-down transport, while non-planar reorientations like {\texttt{in\_holder}} insertion are routed to dedicated manipulation skills\editiontext{.}{ (Appendix~{\ref{app:details}}).} After execution, we re-perceive the scene and use the same program to detect and correct residual misalignments, so the program that derived the targets \editiontext{also specifies verification and repair. See the extended version for the refinement, planning, and execution algorithms.}{also specifies verification and repair.}

\section{\organizeit{} Dataset}

To evaluate tabletop organization under natural user instructions, we construct the \organizeit{} dataset (Figure~\ref{fig:overview}): 1,000 human-verified messy--tidy scene pairs grounded in 72 daily activities across 10 scenario types (e.g., office desk, dining table, kitchen countertop), with 4 to 13 objects per scene (7.45 on average). Each sample provides a physically stable messy scene, a human-authored tidy goal configuration, and a task prompt that conveys the task context and the user's seating position but never specifies where objects go. With the protocol of \S\ref{sec:exp-protocol}, it is the benchmark for most of our experiments; its per-object annotations also support training.

The asset library is seeded with household and tabletop objects from RoboTwin~\cite{mu2025robotwin}, Google Scanned Objects~\cite{gso2022google}, and SG-Bot~\cite{sgbot}, and extended with assets from Objaverse~\cite{deitke2023objaverse}, Lightwheel~\cite{lightwheel_simready_2025}, NutritionVerse-3D~\cite{tai2023nutritionverse}, and Sketchfab when an activity needs new categories. Its 766 assets are organized manually into 100 everyday object categories whose members share function and placement semantics and are interchangeable during instantiation. The dataset is organized hierarchically. A scenario is a common household surface such as a nightstand; it contains daily activities, concrete situations with a short narrative such as taking medicine before sleep; and each activity is realized by templates that pair a situational prompt with an object list fixing the categories and their counts. From 15 candidate scenarios, a VLM proposes 8 activities per scenario and 8 templates per activity, yielding 960 candidate templates. We curate these manually, retaining the 100 templates (covering 72 activities) that plausibly occur in daily life and merging overlapping or rare scenarios into 10 scenario types. Each retained template is annotated with the DSL of \S\ref{sec:program} to form a tidy template; these annotations serve only instantiation and evaluation, and no layout information is exposed to any evaluated method. We also verify manually that no prompt specifies placement.

Each tidy template is instantiated into 10 tidy scenes, 1,000 in total, differing in object appearance, as assets are drawn interchangeably within a category; in table texture; and in placement, by perturbing the DSL parameters within admissible ranges. From each we derive a messy scene with the same objects: each is dropped from above onto a random unoccupied table region and settles under simulated physics, producing physically plausible clutter. Every scene must pass verification. Automatic verification requires each object stable before and
after simulator reload and at least 60\% visible to the camera. A
manual pass discards implausible poses and confirms each
object is identifiable from its visible portion. Failed scenes are resampled.

\section{Experiments}
\label{sec:experiments}

\subsection{Evaluation Protocol}
\label{sec:exp-protocol}

Tidiness admits no unique ground truth: a cluttered table can be
organized into many equally tidy configurations. Prior work often
reports per-object
displacement error against one reference~\cite{sgbot,structformer},
which penalizes every valid alternative. We therefore evaluate open-endedly,
comparing two systems on one scene without a privileged reference.

Each comparison presents one image of each system's final
post-execution scene, rendered in the same simulator from the same
camera. The
judge picks the better result or declares a tie on two criteria:
\emph{tidiness}, which arrangement is tidier, and \emph{user intent},
which better serves the task context~in~the~prompt.
Every pair is judged twice, the second round swapping the presentation
order. A win or loss is counted when both rounds agree, or when one
returns that verdict and the other a tie; verdicts that flip are
reported as inconsistent. This mitigates positional bias and exposes judge uncertainty rather than hiding it; inconsistent verdicts concentrate on pairs of similar quality, and we report them in full.

The judges are VLMs: {\S\ref{sec:exp-sgbot}} uses three VLM judges---GPT-5.5, Claude Opus 4.8, and Gemini 3.1 Pro---whereas {\S\ref{sec:exp-main}} uses GPT-5.5 alone. Although GPT-5.5 is also used within our system, it judges only the post-execution observations, rendered identically for all methods. The other two judges agree with it on the direction of every SG-Bot comparison. To probe self-preference, we re-judge the full benchmark with Gemma-4-12B, an independent model family: it reproduces all eight directions of our method against the ablations and the reference (Table~\ref{tab:pairwise}), each significant after Holm correction \editiontext{(see the extended version)}{(Appendix~\ref{app:second_judge})}. On tidiness, GPT-5.5 is also statistically equivalent to a human rater (\S\ref{sec:judge_consistency}).

\subsection{Head-to-Head Comparison with SG-Bot}
\label{sec:exp-sgbot}

We first compare against the available strong baseline, SG-Bot~\cite{sgbot},
on its own benchmark of 90 scenes\editiontext{}{ (baseline selection: Appendix~\ref{app:baseline})}.
SG-Bot takes a scene relation graph as its native input, and our system
receives the same graph verbatim as its instruction; the graph
specifies placement-level structure ours normally operates without, so
supplying it lets SG-Bot compete with its full native input. Both configurations are executed by SG-Bot's own teleport
procedure and rendered by the same pipeline, so preference can only
come from the arrangement itself.

\begin{table}[t]
\centering
\small
\setlength{\tabcolsep}{0.98mm}
\begin{tabular*}{\linewidth}{@{\extracolsep{\fill}}l cccc cccc@{}}
\toprule
 & \multicolumn{4}{c}{Tidiness} & \multicolumn{4}{c}{User Intent} \\
\cmidrule(lr){2-5} \cmidrule(l){6-9}
Judge & Win & Loss & Tie & Inc. & Win & Loss & Tie & Inc. \\
\midrule
GPT-5.5 & \textbf{52.2} & 31.1 & 0.0 & 16.7 & \textbf{57.8} & 13.3 & 0.0 & 28.9 \\
Claude Opus 4.8 & \textbf{47.8} & 28.9 & 5.6 & 17.8 & \textbf{46.7} & 27.8 & 12.2 & 13.3 \\
Gemini 3.1 Pro & \textbf{52.2} & 34.4 & 10.0 & 3.3 & \textbf{45.6} & 34.4 & 1.1 & 18.9 \\
\bottomrule
\end{tabular*}

\caption{Head-to-head comparison with SG-Bot on its own benchmark
(90 scenes). Win/Loss are from our system's perspective. Inc.\ denotes inconsistent verdicts,
which flip under A/B order swap. All values are percentages.}
\label{tab:sgbot}
\end{table}

\begin{figure}[t]
    \centering
    \UsePdfPageGroup
    \includegraphics[width=\linewidth]{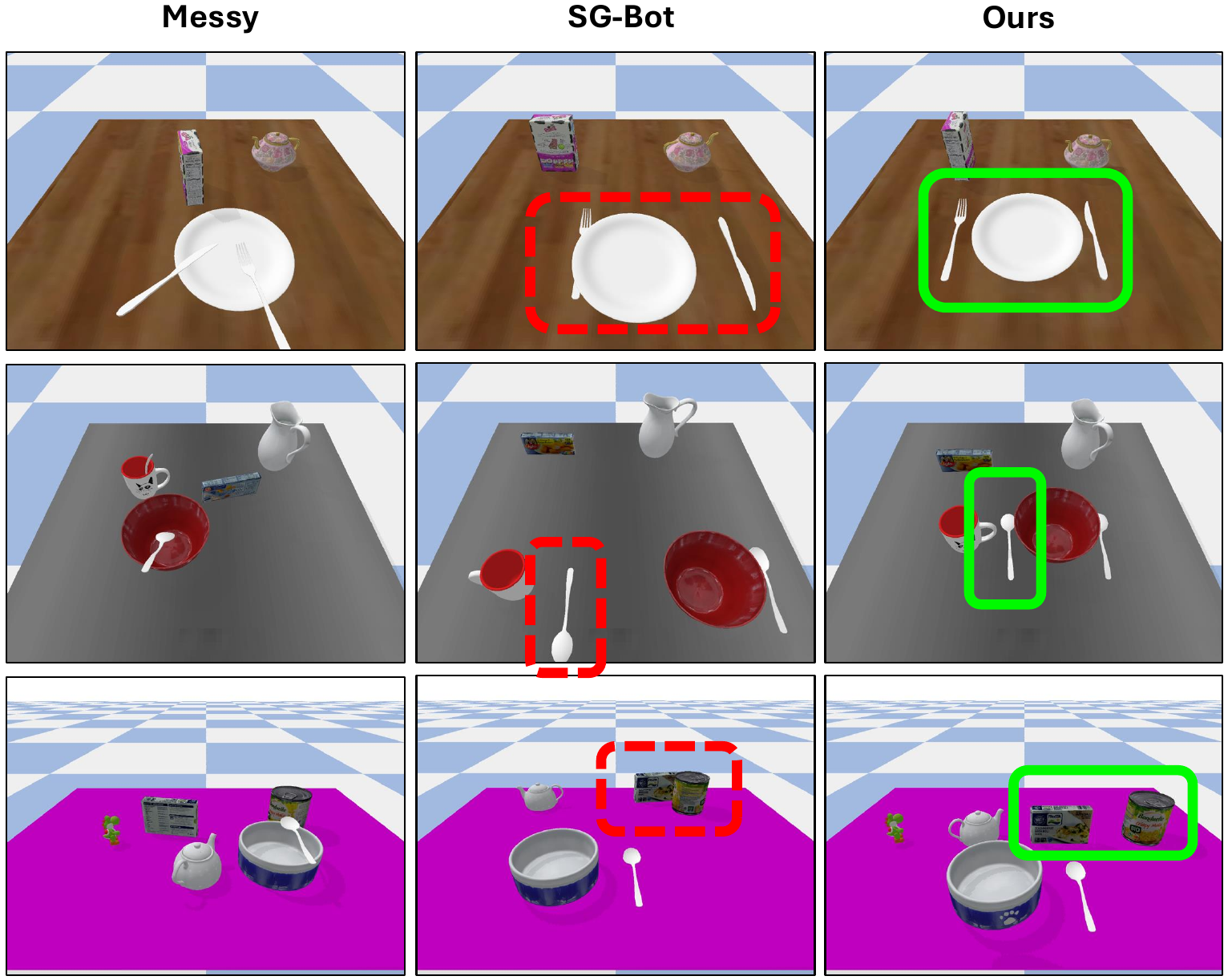}
    \caption{Qualitative comparison with SG-Bot. Red
dashed boxes mark imprecise placements by SG-Bot, and green solid
boxes the corresponding regions in~our~results.}
    \label{fig:qualitative-sgbot}
\end{figure}

Our system wins under every judge and on both criteria (Table~{\ref{tab:sgbot}}, Figure~{\ref{fig:qualitative-sgbot}}), by 17.8 to 21.1 points on tidiness; on user intent the largest gap is GPT-5.5's 57.8\% versus 13.3\%. \editiontext{All three judges agree on the direction of every comparison, so the direction of the result does not depend on the choice of judge. See the extended version for baseline selection and per-judge tests.}{All three judges agree on the direction of every comparison, so the direction of the result does not depend on the choice of judge (per-judge tests: Appendix~\ref{app:significance}).}

\subsection{Main Results on \organizeit{}}
\label{sec:exp-main}

We evaluate on all 1,000 scenes of {\organizeit{}}. Each system receives the messy observation and the task prompt; an idealized pick-and-place executor realizes its target configuration step by step in simulation, with initial object masks from the simulator. We compare ours with three ablations and a human-authored reference. \emph{Perception-only} removes VLM structure extraction, registering each object against the goal image independently with no program constraining the targets, though it retains the reference-mask association of {\S\ref{sec:grounding}} for fairness. \emph{VLM w/ goal} removes the perception channel. \emph{VLM w/o goal} removes the goal image too, writing the program from the messy observation and the organization plan. Both VLM variants share an enhanced DSL prompt supplying true object dimensions and a numeric delta-angle field, since they must otherwise state every metric value themselves. All variants share our refinement and executor: \emph{Perception-only} resolves collisions and boundaries on its independent poses without relational repair, while the VLM variants refine and repair with their own relations. \emph{Reference goal} is the human-authored tidy configuration from the {\organizeit{}} dataset. One goal image is generated per scene and shared across applicable variants.

\begin{table}[t]
\centering
{%
\small
\setlength{\tabcolsep}{0.98mm}
\begin{tabular*}{\linewidth}{@{\extracolsep{\fill}}lcccccccc@{}}
\toprule
 & \multicolumn{4}{c}{Tidiness}
 & \multicolumn{4}{c}{User Intent} \\
\cmidrule(lr){2-5}
\cmidrule(lr){6-9}
Comparison & Win & Loss & Tie & Inc.
           & Win & Loss & Tie & Inc. \\
\midrule
vs. Perception-only
    & \textbf{56.6} & 17.7 & 6.0 & 19.7
    & \textbf{43.5} & 22.1 & 11.8 & 22.6 \\

vs. VLM w/ goal
    & \textbf{52.9} & 20.0 & 1.6 & 25.5
    & \textbf{47.0} & 21.4 & 1.8 & 29.8 \\

vs. VLM w/o goal
    & \textbf{59.8} & 20.1 & 0.5 & 19.6
    & \textbf{47.8} & 25.1 & 0.4 & 26.7 \\

vs. Reference goal
    & 23.6 & \textbf{60.4} & 0.2 & 15.8
    & 32.5 & \textbf{46.6} & 0.5 & 20.4 \\

\midrule
\shortstack[l]{VLM w/ goal vs.\\VLM w/o goal}
    & \textbf{42.7} & 33.0 & 1.6 & 22.7
    & 30.5 & \textbf{37.6} & 4.0 & 27.9 \\
\bottomrule
\end{tabular*}
}
\caption{Pairwise VLM-judge results on 1{,}000 scenes. Rows 1--3 compare ours with each ablated baseline and row 4 with the human-authored reference; the last compares VLMs with and without the goal image. Win/Loss refer to the first-named system; Inc.\ denotes inconsistency. All values are percentages.}
\label{tab:pairwise}
\end{table}

The three ablations correspond to the dual-channel claim of {\S\ref{sec:overview}}, and ours beats each on both criteria (Table~{\ref{tab:pairwise}}\editiontext{}{; examples in Appendix~{\ref{app:qualitative}}}). \emph{Perception-only} independently grounds each object from the same goal image and is beaten 56.6\% to 17.7\% on tidiness. Its individually small but uncoupled errors degrade relational tidiness as predicted. \emph{VLM w/ goal} instantiates the same program class by estimation but is beaten 52.9\% to 20.0\%, showing metric values must come from perception. \emph{VLM w/o goal} never imagines a goal and is beaten by the largest margin, 59.8\% to 20.1\%. User intent shows the same pattern: wins at 43.5\%--47.8\% versus losses at 21.4\%--25.1\% across all three baselines. All six ablation comparisons remain significant after Holm correction when scenes are clustered by their 100 templates, the weakest at $p = 2.4{\times}10^{-6}$\editiontext{. See the extended version for examples and cluster-adjusted tests.}{ (Appendix~\ref{app:cluster}).}

The last row examines the goal image in isolation. \emph{VLM w/ goal} beats \emph{VLM w/o goal} on tidiness (42.7\% versus 33.0\%) but not on user intent (30.5\% versus 37.6\%, not significant under template clustering): naive conditioning recovers little of the image's value. Read through our two channels, the same image beats \emph{VLM w/o goal} by 39.7 points on tidiness, so extraction, not the image alone, is what turns that information into results.

The reference row calibrates the remaining headroom. Against the human-authored reference we win 23.6\% and lose 60.4\% on tidiness, so human layouts remain clearly better in geometric polish, while on user intent, as judged by GPT-5.5, the gap narrows to 32.5\% versus 46.6\% and is not significant under template clustering.

\paragraph{Compiler accuracy.} On 20 randomly sampled, human-annotated tidy scenes, 326 of 338 extracted relations (96.4\%) are consistent with the goal images; spurious collinearity is the most common error. Reconstructed-mesh registration grounds offsets with a median error of 8.27\,mm (mean 27.27\,mm), spacings with a mean error of 5.7\,mm, and axis-aligned orientations with a mean error of $10^\circ$; for general off-axis objects, angular error with ground-truth meshes has a median of $6.3^\circ$ (mean $45.8^\circ$). These direct measurements support the mechanism behind the gains above.

\begin{figure}[t]
\centering
\UsePdfPageGroup
\includegraphics[width=\linewidth]{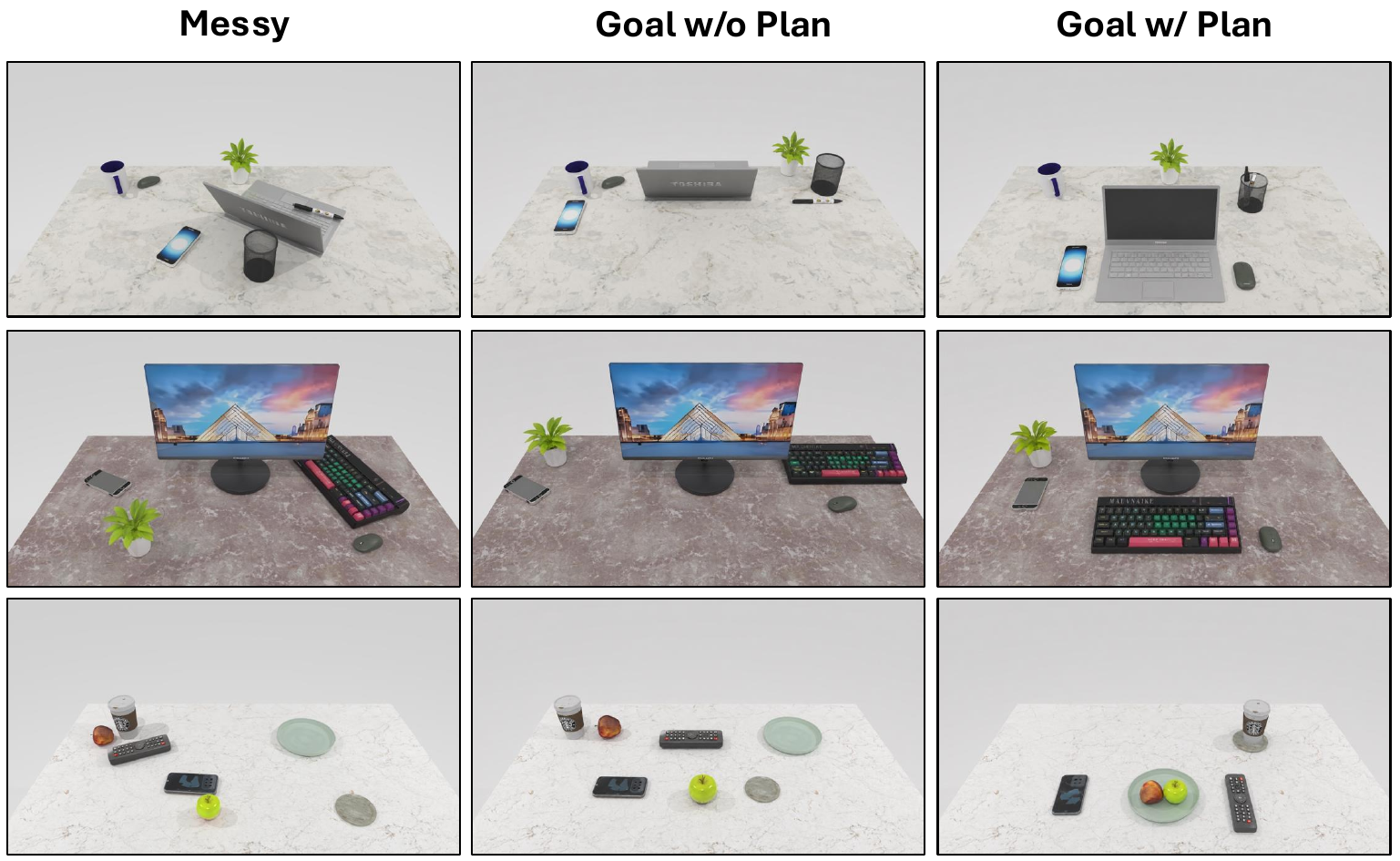}
\caption{Direct generation (\emph{w/o Plan}) vs.\ our plan-then-edit
pipeline (\emph{w/ Plan}): each row shows an initial cluttered scene
(left) and the goal image each variant generates.
}
\label{fig:plan_ablation_qual}
\end{figure}

\subsection{Plan-before-Edit Ablation}
\label{sec:exp-plan}
 To test whether the organization plan of Stage~1 is necessary, we prompt the image-editing model directly to tidy the scene, controlling the prompts so both variants receive the same information. On a 100-scene subset, planning wins decisively (51\% vs.\ 22\% on tidiness, 85\% vs.\ 5\% on user intent\editiontext{). See the extended version for the full counts}{; Appendix~{\ref{app:plan_ablation}})}.
Figure~\ref{fig:plan_ablation_qual} suggests why: without a plan the
editing model must resolve intent, spatial reasoning, and rendering in
one pass, and it sacrifices the first two for the last, dropping or
deforming objects (collapsed laptop, row~1) or leaving them ungrouped (fruit
left off the plate, row~3).


\subsection{Human Validation of Tidiness Judgments}
\label{sec:judge_consistency}

 Six humans and six VLM judges rate the same pairs from 100 representative main-experiment scenes double-blind under the bidirectional tidiness protocol.

On comparisons where both raters commit to a winner, agreement is $83.0\%$ across the $15$ human--human pairs and $79.9\%$ across the $36$ human--VLM pairs ($\kappa{=}0.64/0.57$). We treat the human--human rate as a ceiling and measure each judge's shortfall, with confidence intervals from a scene-level bootstrap. Our least-consistent human falls $5$~pt short, so we test equivalence at a $\pm5$~pt margin. GPT-5.5, the judge behind our main results, passes ($\Delta{=}-1.6$, $90\%$~CI $[-4.0,+0.7]$; TOST, $\alpha{=}.05$), as do Gemini~3.1~Pro and Qwen3.6-27B. Four of six humans fail. All twelve judges rank ours below the reference and above every ablation, so the tidiness verdicts of Table~\ref{tab:pairwise} track human judgment in direction \editiontext{(see the extended version)}{(Appendix~{\ref{app:exp_details}})}. User intent was not rated by humans.

\subsection{Real-Robot Experiments}
\label{sec:exp-real}

\begin{figure}[t]
    \centering
    \includegraphics[width=\linewidth]{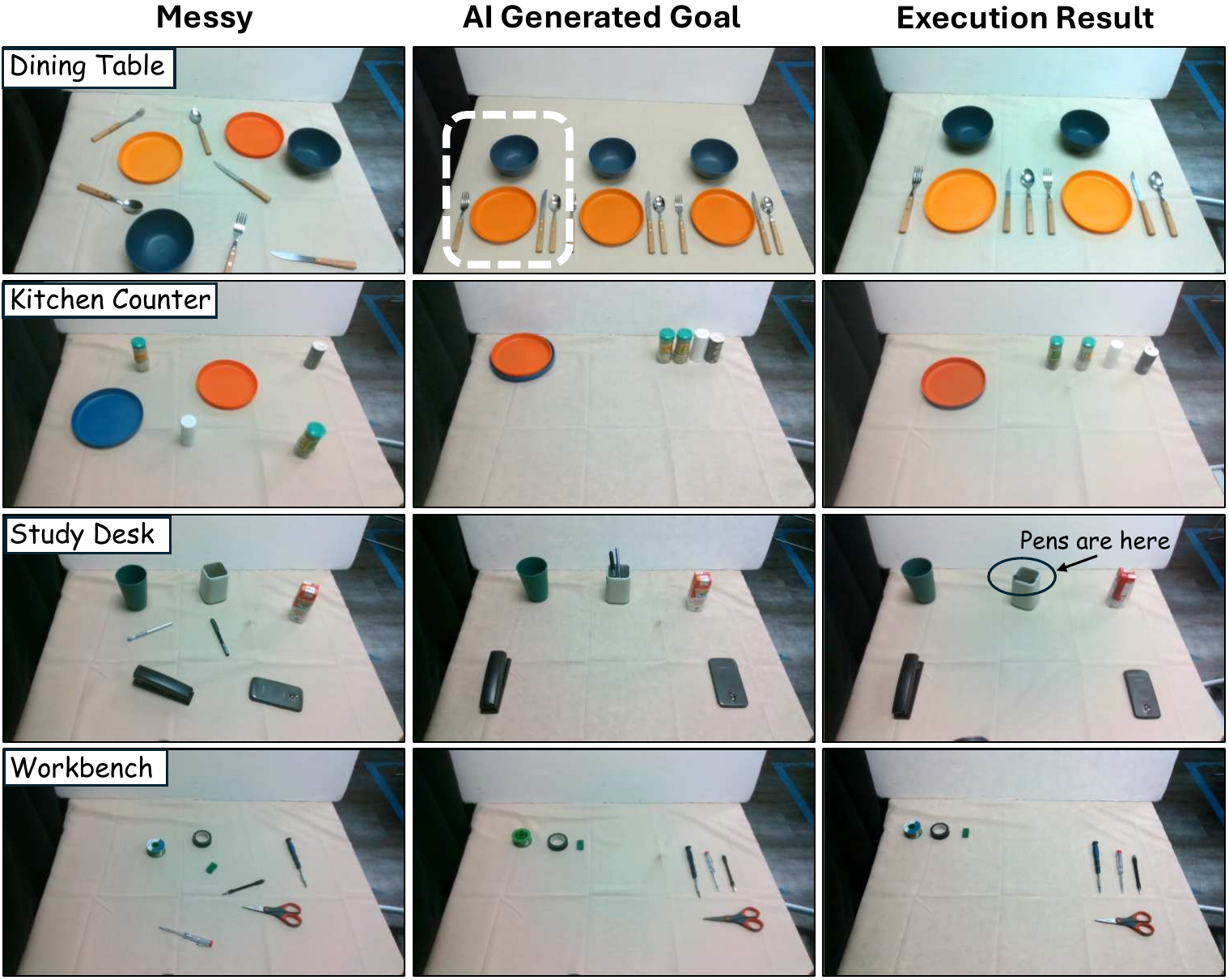}
    \caption{Real-robot execution across four tabletop domains: initial scene, generated goal, and execution result. White dashed boxes mark generator-duplicated items, which the inventory contract discards.}
    \label{fig:real-robot}
\end{figure}

We deploy the full system on a UR5e arm with a wrist-mounted RGB-D camera, synthesizing grasps with AnyGrasp~\mbox{\cite{fang2023anygrasp}}. Each scene in four everyday domains receives only the cluttered observation and the instruction \mbox{``Organize it.''} (Figure~{\ref{fig:real-robot}}). We re-shuffle each domain into a fresh clutter five times and physically execute all $20$ scenes, whose plans average 8.5 moves. Of all pick-and-place attempts, 86\% succeed; since a failed move triggers a full-sequence retry until the scene is completed, about 30\% of full-sequence attempts succeed. In completed runs, final RGB-D observations give mean errors of 9.28\,mm for shared lines, 11.53\,mm for even spacing, and $1.11^\circ$ for axis alignment: the robot realizes the depicted structure to about a centimeter and a degree. Planning from observation to executable targets takes 208.0\,s on average (warm services, excluding robot motion), mostly in goal generation and program synthesis. \editiontext{See the extended version for all 20 trials.}{All 20 trials appear in Appendix~\ref{app:real_details}.}

\section{Conclusion}
We presented \organizeit{}, a framework for zero-shot, CAD-free tabletop organization from a single RGB-D observation and an underspecified instruction. It renders the instruction as an inspectable tidy preview, then compiles that image into a relation-preserving, executable target arrangement. At its core is a persistent arrangement program: a VLM extracts the goal image's relational structure, while perception grounds its metric parameters. The completed program determines object targets and drives relation-preserving refinement, dependency-aware execution, and post-execution repair. Across the 1,000-scene \organizeit{} dataset, the full system is consistently preferred over variants removing either structure extraction or metric grounding. Human raters corroborated the tidiness comparisons. Physical trials demonstrated execution with retries. Broader tests of user intent and first-attempt reliability remain open. The \organizeit{} dataset and code will be released upon publication.

\section*{Acknowledgments}
We thank the reviewers and editorial staff for their insightful suggestions.
This work is supported in part by NSF awards IIS-2132972, CCF-2309866, an
Amazon Research Award, and an NVIDIA Academic Award.

\bibliography{aaai2027}

\ifcameraready\else
\onecolumn
\pagestyle{plain}
\let\addcontentsline\OrganizeItAddContentsLine
\section*{Supplementary Materials}
\setcounter{tocdepth}{2}
\tableofcontents
\twocolumn
\appendix
\section{Additional Experimental Results}
\label{app:more_results}

\subsection{Baseline Selection}
\label{app:baseline}

\paragraph{What the comparison requires.}
Open-ended organization admits no privileged reference configuration
(\S\ref{sec:exp-protocol}), so our protocol executes two systems on the same
scene and judges the rendered results pairwise. That needs a shared venue: each
system must accept its required input without retraining or a method-specific
adapter, and both outputs must be executed, rendered from the same camera, and
judged by the same pipeline. Numbers produced under different simulators,
success predicates, oracle inputs, and sampling budgets are not comparable, so
we do not juxtapose our results with figures published elsewhere. Two venues
satisfy this, and we use both.

\paragraph{On our benchmark: \emph{Perception-only}.} No released prior
system consumes our input contract, a single RGB-D observation with an
underspecified instruction, and returns a complete arrangement over an open
object vocabulary. Structure-conditioned
methods~\cite{structformer,structdiffusion,lgmcts} require the
target structure to be named, which is the intent our setting asks the
system to infer. Set It Up~\cite{setitup} requires a structured task
specification and a few training examples for each task family.
Learned layout
priors~\cite{lego_net,zeng2024lvdiffusor,chen2025dreamarrangement} are
trained for restricted structure, asset, or activity distributions, and
receptacle-assignment and geometric-tidiness methods~\cite{tidybot,tsmcts}
optimize destinations or unconditioned regularity rather than a
prompt-conditioned configuration of every object. The one paradigm whose
contract does match ours is generated-goal
matching~\cite{kapelyukh2023dalle,jin2025paca}, which registers each object
independently against a generated image, and neither system is released. We
therefore test its defining assumption directly: \emph{Perception-only}
(\S\ref{sec:exp-main}) is independent per-object grounding sharing our goal
generation, segmentation, registration, executor, and judges, so the
comparison isolates exactly the design choice the paradigm asserts. It also
inherits the plan-then-edit goal generation that \S\ref{sec:exp-plan} shows
outperforms direct generation, which makes it a strengthened representative
of the family rather than a weakened one. We do not retrain learned
baselines on our benchmark: the 1{,}000 scenes are an evaluation set, and
training on them would expose the evaluated activities and layouts and
conflict with our zero-shot setting.

\paragraph{On a prior benchmark: SG-Bot.} A prior benchmark must be a
self-contained executable artifact, with assets, scenes, and simulator in a
runnable state, and must define a native goal specification both systems can
consume verbatim. SG-Bot~\cite{sgbot} satisfies both: its complete 90-scene
held-out benchmark ships with a runnable environment and its own teleport
executor, and its scene graph can be handed to our system unchanged as
instruction text. The nearest alternative,
StructDiffusion~\cite{structdiffusion}, ships calibrated observations but no
environment, so no target configuration, theirs or ours, can be executed and
rendered, and the pairwise protocol has nothing to judge. We give SG-Bot the
full graph and give our system the same graph verbatim, deliberately
supplying the placement-level structure our system normally has to infer, so
the baseline is neither deprived of its native information nor moved out of
distribution. At 90 scenes we read the outcome as directional and treat the
1{,}000-scene evaluation as the statistically powered evidence
(Appendix~\ref{app:significance}).

\paragraph{Scope.}
The comparison isolates one controlled question, and answers it on SG-Bot's own
benchmark under its own executor: given the same explicit relational goal,
which system produces the better complete metric arrangement. What it does not
speak to is the other systems discussed above, whose native task-specific
settings we do not evaluate; SG-Bot stands for itself here rather than for
prior rearrangement work as a whole. The 1{,}000-scene experiments separately
test what the open-ended setting requires, and our claims and experimental
wording are restricted accordingly.

\subsection{Qualitative Results on \organizeit{}}
\label{app:qualitative}

\begin{figure*}[t]
\centering
\UsePdfPageGroup
\includegraphics[width=\textwidth]{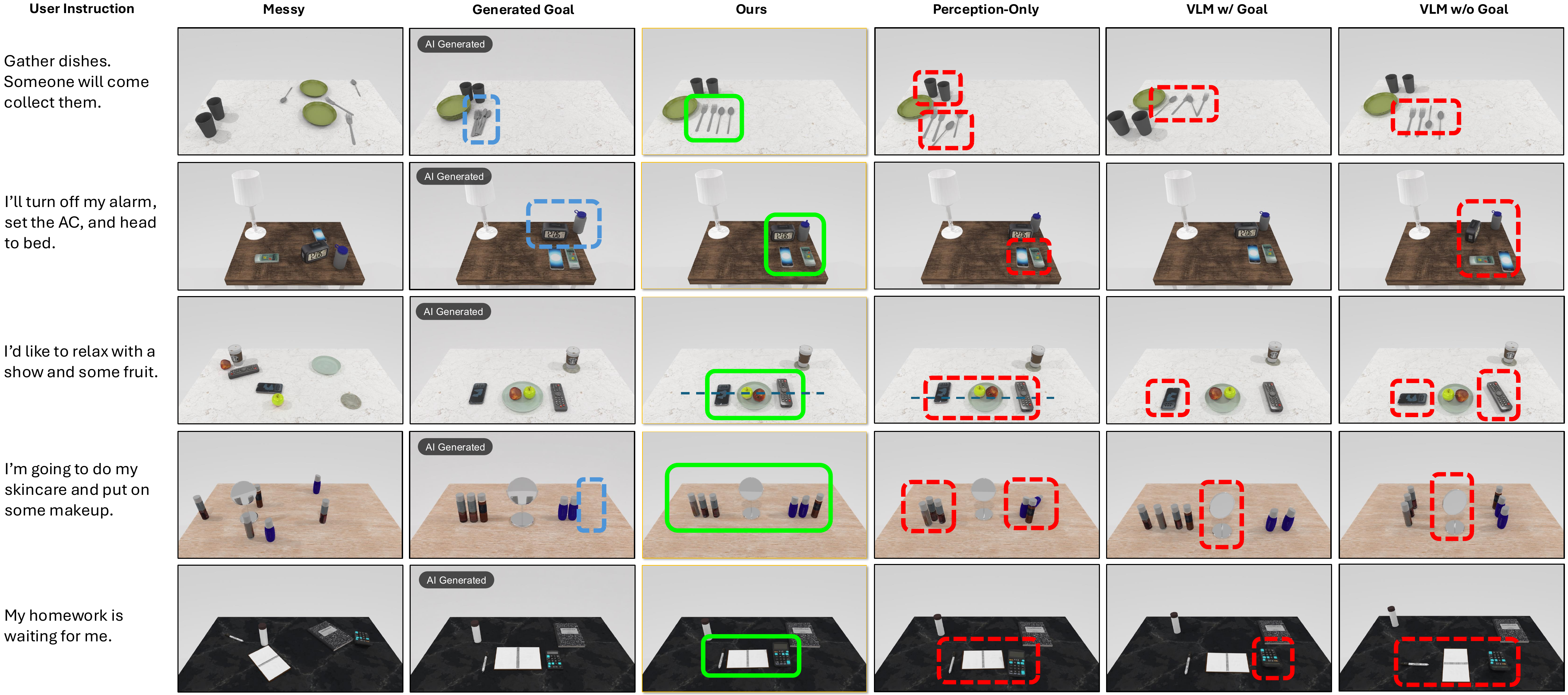}
\caption{Qualitative comparison on \organizeit{}. Each row is one scene: the
instruction, the messy observation, the generated goal image, our
post-execution result, and the three ablations of \S\ref{sec:exp-main}. Blue
dashed boxes mark the region of the goal image the row is about; green solid
boxes mark the structure our system realizes; red dashed boxes mark where an
ablation loses it. The dashed blue line in the third row is the shared line the
program declares. All results are rendered from the same camera by the same
executor, so only the arrangement differs.}
\label{fig:qualitative-main}
\end{figure*}

Figure~\ref{fig:qualitative-main} shows why the aggregate margins of
Table~\ref{tab:pairwise} take the shape they do. No ablation fails by
putting an object somewhere absurd, and every panel is recognizably the
arrangement the goal image asks for. The two channels lose in different
details.

\emph{Perception-only} measures everything, so each object is individually
about right in both position and orientation. What it cannot express is that
the objects belong together, so its small independent errors never cancel: a
row stops being collinear, a group stops being evenly spaced. It comes close
and loses the joint structure.

The VLM variants have the opposite deficit. They write programs in the same
language ours does (\S\ref{app:dsl_ablation}), so the structure is declared;
what they must supply themselves are the numbers, and orientation is where
guessing costs most. \texttt{align\_axis} names an axis but not a direction,
leaving a $180^{\circ}$ flip that ours resolves by measurement
(\S\ref{app:grounding_pose}) and an ablation can only guess; a pose that is not
axis-aligned at all, which ours marks \texttt{custom} and measures, they can
only state as a numeric offset from the object's current yaw. The arrangement
that results has the right structure and the wrong angles.

\subsection{Plan-before-Edit Ablation}
\label{app:plan_ablation}

\begin{table}[ht]
\centering
\small
\begin{tabular}{@{}l cccc@{}}
\toprule
Perspective & Win & Loss & Tie & Inconsistent \\
\midrule
Tidiness    & \textbf{51} & 22 & 1 & 26 \\
User Intent & \textbf{85} & 5 & 0 & 10 \\
\bottomrule
\end{tabular}
\caption{Ablation on planning: plan-then-edit vs.\ direct
generation with an information-equivalent prompt, judged by
GPT-5.5, on the 100-scene representative set. All values are
percentages, so they are also counts.}
\label{tab:plan_ablation}
\end{table}

\subsection{Human Validation of the Judging Protocol}
\label{app:exp_details}

\S\ref{sec:judge_consistency} rests on the claim that our VLM judges track human
judgment closely enough for a 1{,}000-scene VLM-only evaluation to be
trustworthy. This subsection gives the study behind that claim.

\paragraph{Raters.} Six raters were recruited, and are referred to as $H_1$
through $H_6$ throughout. $H_1$--$H_5$ are computer-science students aged
18--25; $H_6$ has no technical background and is aged 50. None of the six
had seen any part of this project before taking part: no scenes, no goal
images, no results, and no description of the method. No rater could
therefore recognize our output by its style rather than judging it on the
merits. The VLM judges are labeled $V_1, V_2, \dots$ under the same
convention, and their roster is given with the results below.

\paragraph{Task and protocol.}
Each rater completes the same set of comparisons: the $100$ representative
scenes of \S\ref{app:significance}, each compared against five opponents, in
both presentation orders. That is $100 \times 5 \times 2 = 1{,}000$ items per
rater. The five opponents are the three ablations of \S\ref{sec:exp-main}
(\emph{perception-only}, \emph{VLM w/ goal}, \emph{VLM w/o goal}), the
human-authored \emph{reference goal}, and the
\emph{messy} scene as it was before any tidying.

The study is double-blind. A rater is never told which image comes from which
system, and the images are served without any method name attached, so nothing
in the interface identifies a side. Which of the two appears on the left is
randomized per item, and the full list of $1{,}000$ items is randomly permuted
independently for each rater.

\paragraph{Criterion.}
Humans are asked about tidiness only, which keeps the workload per rater to one
question per item. A rater sees the scene's situational prompt and picks the
arrangement they consider tidier, or declares the two roughly equal, judging by
their own preference rather than against a rubric we supply. Ties carry no
directional information and are treated as abstentions in the agreement
computation, exactly as for the VLM judges. Those judges are then run on the
identical items under the identical protocol, so the human and VLM verdicts
compared in \S\ref{sec:judge_consistency} differ only in who produced them.

\paragraph{Judge roster.}
The six VLM judges are $V_1$ GPT-5.5, $V_2$ Gemini~3.1~Pro, $V_3$ Claude
Opus~4.8, $V_4$ Claude Sonnet~5, $V_5$ Qwen3.6-27B, and $V_6$ Gemma-4-12B.
The first four are the current frontier releases of the three major labs; the
last two are open-weight models served locally, included to test whether the
protocol's conclusions survive a much weaker judge. Every judge, human or
model, sees the identical $1{,}000$ items.

\paragraph{Reducing an item pair to one verdict.}
A rater answers each scene--opponent pair twice, once in each presentation
order. We fold the two answers into a single verdict per pair: \emph{ours} or
\emph{opponent} when the two orders agree, or when one order is a tie and the
other is not; \emph{tie} when both orders are ties; and
\emph{order-inconsistent} when the two orders name opposite winners. This is
the same folding used for the win/loss/tie counts elsewhere in the paper. With
$100$ scenes and, excluding the \emph{messy} floor, four opponents, each judge
therefore contributes $400$ folded verdicts.

\begin{figure}[t]
\centering
\includegraphics[width=\linewidth]{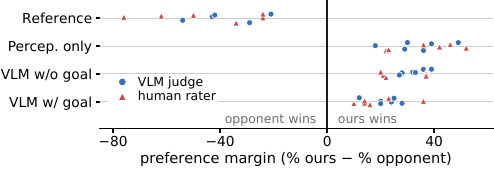}
\caption{Preference margin of every judge against every opponent. Each row is
one opponent and each mark one of the twelve judges; a mark right of zero means
that judge preferred our result. Every row lies entirely on one side, so all
twelve judges name the same winner in all four comparisons.}
\label{fig:app_unanimity}
\end{figure}

\paragraph{Preference margins.} Figure~\ref{fig:app_unanimity} and
Table~\ref{tab:app_margins} give each judge's margin per opponent, the
percentage of the $100$ scenes it awards to us minus the percentage it
awards to the opponent. All twelve judges place our result below the
human-authored reference and above all three ablations: $48$ of $48$
judge--opponent cells agree in sign. This is the strongest form of the
agreement claim, because it involves no threshold and no choice of agreement
metric, since it only asks who each judge declared the winner.

\begin{table}[t]
\centering
\normalsize
\setlength{\tabcolsep}{2pt}
\begin{tabular}{lrrrr}
\toprule
& \textbf{Reference} & \textbf{VLM} & \textbf{VLM} & \textbf{Percep.} \\
\textbf{Judge} & \textbf{goal} & \textbf{w/o goal} & \textbf{w/ goal} & \textbf{only} \\
\midrule
$V_1$ GPT-5.5      & $-43$ & $+28$ & $+24$ & $+49$ \\
$V_2$ Gemini 3.1 Pro & $-54$ & $+27$ & $+25$ & $+36$ \\
$V_3$ Opus 4.8     & $-29$ & $+39$ & $+12$ & $+39$ \\
$V_4$ Sonnet 5     & $-29$ & $+36$ & $+28$ & $+29$ \\
$V_5$ Qwen3.6-27B  & $-42$ & $+32$ & $+20$ & $+30$ \\
$V_6$ Gemma-4-12B  & $-21$ & $+33$ & $+20$ & $+18$ \\
\midrule
$H_1$ & $-76$ & $+37$ & $+36$ & $+52$ \\
$H_2$ & $-62$ & $+21$ & $+10$ & $+42$ \\
$H_3$ & $-24$ & $+22$ & $+14$ & $+22$ \\
$H_4$ & $-24$ & $+20$ & $+23$ & $+23$ \\
$H_5$ & $-50$ & $+37$ & $+16$ & $+46$ \\
$H_6$ & $-34$ & $+37$ & $+14$ & $+36$ \\
\midrule
\textbf{Sign} & all $-$ & all $+$ & all $+$ & all $+$ \\
\bottomrule
\end{tabular}
\caption{Preference margin (\% ours $-$ \% opponent) over the $100$
representative scenes. Negative means the judge prefers the opponent. Every
judge ranks ours below the reference and above every ablation.}
\label{tab:app_margins}
\end{table}

\paragraph{Agreement metric.}
Two raters are compared on the $400$ folded verdicts. We report agreement only
over the pairs on which \emph{both} raters committed to a winner, discarding
any pair where either declared a tie or contradicted itself across orders. This
is deliberately the conservative choice: the looser convention, in which a tie
counts as not objecting to the other rater, cannot distinguish an abstention
from a match and inflates every rate by roughly ten points. Restricting to
committed pairs also makes the comparison binary, which removes the class
imbalance that depresses $\kappa$ under the four-way coding: $\kappa$ rises
from $0.24$--$0.32$ to $0.57$--$0.69$. For completeness, under the looser
convention the three rates below are $92.8\%$, $90.9\%$ and $92.7\%$; no
conclusion in this subsection changes between the two conventions.

Pooling all pairs within a group, agreement is $83.0\%$ over the $15$
human--human pairs ($\kappa = 0.638$), $79.9\%$ over the $36$ human--VLM pairs
($\kappa = 0.570$), and $85.6\%$ over the $15$ VLM--VLM pairs
($\kappa = 0.690$).

\paragraph{Equivalence to a human rater.} An absolute agreement rate is not
interpretable on its own, because there is no threshold at which a judge
becomes acceptable. We therefore calibrate every judge against the agreement
humans reach among themselves. For a judge $X$ we compute $\Delta_X$, the
agreement between $X$ and the human raters other than $X$, minus the
agreement those same humans reach with each other. A human rater is scored
by exactly the same leave-one-out construction as a model, so the two are
directly comparable. Confidence intervals come from resampling the $100$
scenes with replacement ($4{,}000$ draws), which respects the fact that the
$400$ verdicts of a judge are clustered within scenes.

A conventional test here could only fail to reject $\Delta_X = 0$, which is
weak evidence: with $100$ scenes, a null result is as consistent with low power
as with genuine equivalence. We instead test equivalence directly, with two
one-sided tests at $\alpha = .05$ against a margin of $\pm5$~pt. The margin is
not chosen for convenience: $5$~pt is the deviation of our least-consistent
human rater, so the test asks whether a judge is at least as close to the human
consensus as the weakest human we actually recruited. Operationally, a judge
passes when its $90\%$ interval lies entirely inside $(-5, +5)$.

\begin{figure}[t]
    \centering
    \includegraphics[width=\linewidth]
    {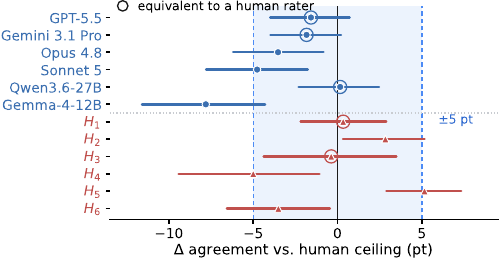}
    \caption{
    Each judge's agreement with our $6$ human raters minus the raters'
    agreement among themselves ($90\%$ bootstrap CIs, $100$
    scenes). A judge is equivalent when its interval lies inside the
    $\pm5$~pt margin (circled): GPT-5.5, Gemini~3.1~Pro, and
    Qwen3.6-27B qualify; four of six humans do not.
    }
    \label{fig:judge_consistency}
\end{figure}

Figure~\ref{fig:judge_consistency} and Table~\ref{tab:app_equiv} report the outcome. GPT-5.5, the judge that
produces the $1{,}000$-scene results of \S\ref{sec:exp-main}, and Gemini
3.1~Pro both pass, as does Qwen3.6-27B. Four of the six human raters do not.
The comparison is therefore not that these models are tolerably close to
human judgment, but that they sit closer to the human consensus than most
individual humans do. Widening the margin to $\pm6$~pt, an obvious
sensitivity check, changes no VLM verdict and admits one further human
($H_2$). The margin is anchored in the data rather than prespecified, so we
also report the stricter direction: at $\pm4$~pt both frontier judges sit
exactly on the boundary (each CI lower bound is $-4.0$) and only Qwen3.6-27B
and $H_1$ still pass, likewise at $\pm3$~pt. The anchoring rater does not
pass the margin they define ($H_4$, $\Delta=-5.0$, CI $[-8.9,-1.1]$).

\begin{table}[t]
\centering
\small
\setlength{\tabcolsep}{3pt}
\begin{tabular}{lrrrrc}
\toprule
\textbf{Judge} & \textbf{Cmt.} & \textbf{vs.\ H} & $\Delta$ & \textbf{$90\%$ CI} & \textbf{Eq.} \\
\midrule
$V_1$ GPT-5.5     & $78.0$ & $81.4$ & $-1.6$ & $[-4.0,+0.7]$ & yes \\
$V_2$ Gemini 3.1 Pro& $79.5$ & $81.1$ & $-1.8$ & $[-4.0,+0.3]$ & yes \\
$V_3$ Opus 4.8    & $69.8$ & $79.4$ & $-3.5$ & $[-6.3,-0.8]$ & -- \\
$V_4$ Sonnet 5    & $66.0$ & $78.2$ & $-4.8$ & $[-7.8,-1.9]$ & -- \\
$V_5$ Qwen3.6-27B & $66.0$ & $83.1$ & $+0.1$ & $[-2.3,+2.4]$ & yes \\
$V_6$ Gemma-4-12B & $56.0$ & $75.1$ & $-7.8$ & $[-11.5,-4.2]$ & -- \\
\midrule
$H_1$ & $81.8$ & $83.2$ & $+0.3$ & $[-2.2,+2.9]$ & yes \\
$H_2$ & $64.8$ & $84.8$ & $+2.8$ & $[+0.3,+5.1]$ & -- \\
$H_3$ & $41.5$ & $82.7$ & $-0.4$ & $[-4.4,+3.5]$ & yes \\
$H_4$ & $50.5$ & $79.4$ & $-5.0$ & $[-8.9,-1.1]$ & -- \\
$H_5$ & $63.8$ & $86.3$ & $+5.2$ & $[+3.0,+7.3]$ & -- \\
$H_6$ & $63.8$ & $80.6$ & $-3.5$ & $[-6.7,-0.5]$ & -- \\
\bottomrule
\end{tabular}
\caption{Equivalence to a human rater. \textbf{Cmt.} is the percentage of the
$400$ folded verdicts on which the judge names a winner rather than abstaining;
\textbf{vs.\ H} is agreement with the other human raters over pairs both
committed on; $\Delta$ is that value minus the agreement those humans reach
among themselves. \textbf{Eq.} is yes when the $90\%$ interval lies inside the
$\pm5$~pt equivalence margin (TOST, $\alpha = .05$). All values are
percentages.}
\label{tab:app_equiv}
\end{table}

\paragraph{What the metric does not capture.} The commit column of
Table~\ref{tab:app_equiv} is reported because the strict metric is scored
only on pairs a judge commits to, and judges differ sharply in how much they
commit and why. Human abstentions are almost entirely declared ties, which
are honest statements that two arrangements are comparable;
order-inconsistency accounts for $4$--$7\%$ of the abstentions of $H_3$,
$H_4$ and $H_5$. Several models abstain the opposite way: $98\%$ of
Qwen3.6-27B's abstentions and $91\%$ of GPT-5.5's are self-contradictions
rather than declared ties. Discarding those pairs lets a judge be scored on
a subset it selected, and the selection favors the pairs it found easy.

Qwen3.6-27B is the clearest case, and we report it as a caution rather than
a result: it attains the highest agreement of any VLM ($83.1\%$) while
committing on only $66\%$ of pairs and contradicting itself on a third of
them. Charging each self-contradiction as a disagreement instead of
discarding it, while keeping declared ties exempt because those are
informative, moves Qwen from $+0.1$ to $-14.2$ and Gemma from $-7.8$ to
$-22.7$, while the human ceiling falls only from $83.0\%$ to $70.0\%$ and
Gemini, the most decisive judge, becomes the best model at $-4.4$. We
nevertheless report the discarding convention as primary because it matches
how the protocol uses verdicts. Order-inconsistent comparisons are
excluded from every significance test and decided-pair win rate.
Inconsistency therefore reduces the effective sample size. The
conclusion this qualifies is a narrow one: the equivalence result for
GPT-5.5 and Gemini~3.1~Pro is a statement about the verdicts they commit to,
and both commit to roughly four pairs in five.

\paragraph{Limitation.}
GPT-5.5 judges the 1{,}000-scene comparisons of \S\ref{sec:exp-main} and is
also the system's internal VLM, so self-evaluation is something we have to
argue away rather than assume away. The protocol removes most of the channel.
Every method is executed by the same executor and re-rendered from the same
camera, and the judge is shown only those post-execution observations and the
task prompt (\S\ref{sec:exp-protocol}); it never sees the goal image, the
program, or any other internal artifact, and the rubric asks only which
arrangement is tidier and which better serves the stated task. The design
removes most of what is left. All four arms of Table~\ref{tab:pairwise} are
built from the same GPT-5.5 organization plan and, if applicable, goal image, so a preference
for the model's own output would act on every arm alike and could not open a
margin between them; the one compared arrangement GPT-5.5 had no part in is the
human-authored reference, and that is the arrangement it ranks above ours by
the largest margin in the table. Three judges from three vendors agree on the
direction of every SG-Bot comparison, twelve judges agree on the direction of
all four comparisons on the representative set
(Table~\ref{tab:app_margins}), and Appendix~\ref{app:second_judge} reproduces
every direction over the full benchmark under an open-weight judge.

What none of that removes is that the tidying intent originates with GPT-5.5.
Its sense of what a tidy table looks like enters as the organization plan,
survives goal generation, program synthesis, grounding, refinement and
execution, and is re-rendered as an image the same model is asked to score. A
trace of that preference can cross the whole chain, and no arrangement of the
protocol available to us would remove it. Bounding it further needs an
independent judge of comparable capability run at full scale, which
Appendix~\ref{app:second_judge} reports as a cost we could not meet rather than
a design we rejected.

\subsection{Real-Robot Experiment Details}
\label{app:real_details}

\paragraph{Protocol.}
The real-robot experiment asks two questions: whether the pipeline derives a
good tidy goal configuration from a real observation, and whether that
configuration can then be executed on real hardware. Both are answered over
the same $20$ scenes: every scene is planned and then physically executed.

The $20$ scenes cover four representative tabletop domains: a dining table, a
kitchen countertop, a study desk, and a workbench. Each domain is re-shuffled
into a fresh cluttered configuration five times rather than reset to its
previous start state, so the five scenes of a domain differ in what is on the
table and where. Every scene receives a single RGB-D observation and the
instruction ``Organize it.'', and is carried through goal generation, program
synthesis, metric grounding, refinement and execution planning without human
intervention. Physical execution is shown as nine rollouts in
Figure~\ref{fig:real-exec}, and in Figure~\ref{fig:real-robot} of the main
text. The nine rollouts show one example from each of nine object groups:
the four groups of the $20$-scene study and five further groups executed the
same way. All statistics below refer to the $20$ scenes only.

\begin{figure*}[t]
\centering
\includegraphics[width=\textwidth]{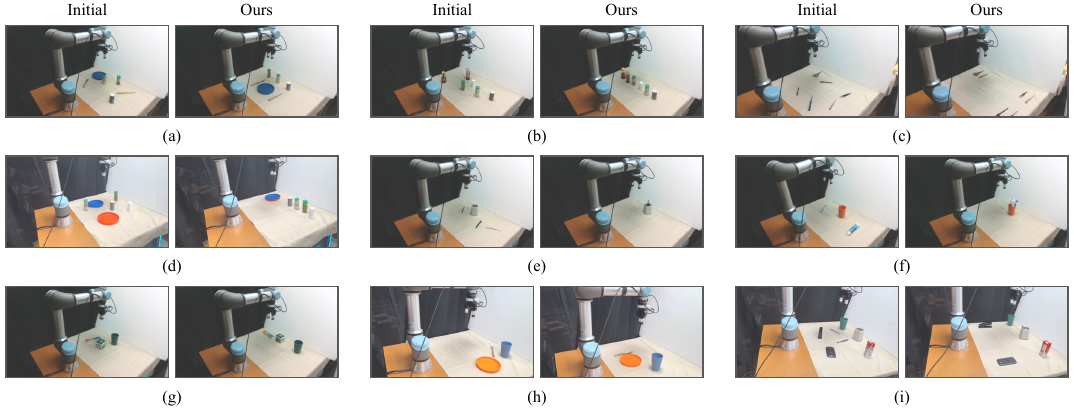}
\caption{Qualitative real-robot execution. Nine rollouts, (a) to (i); each
pair shows the cluttered scene the system observes and the same table after
the arm has carried out the plan derived from it.}
\label{fig:real-exec}
\end{figure*}

\begin{figure*}[p]
\centering
\includegraphics[width=\textwidth,height=0.90\textheight,keepaspectratio]
  {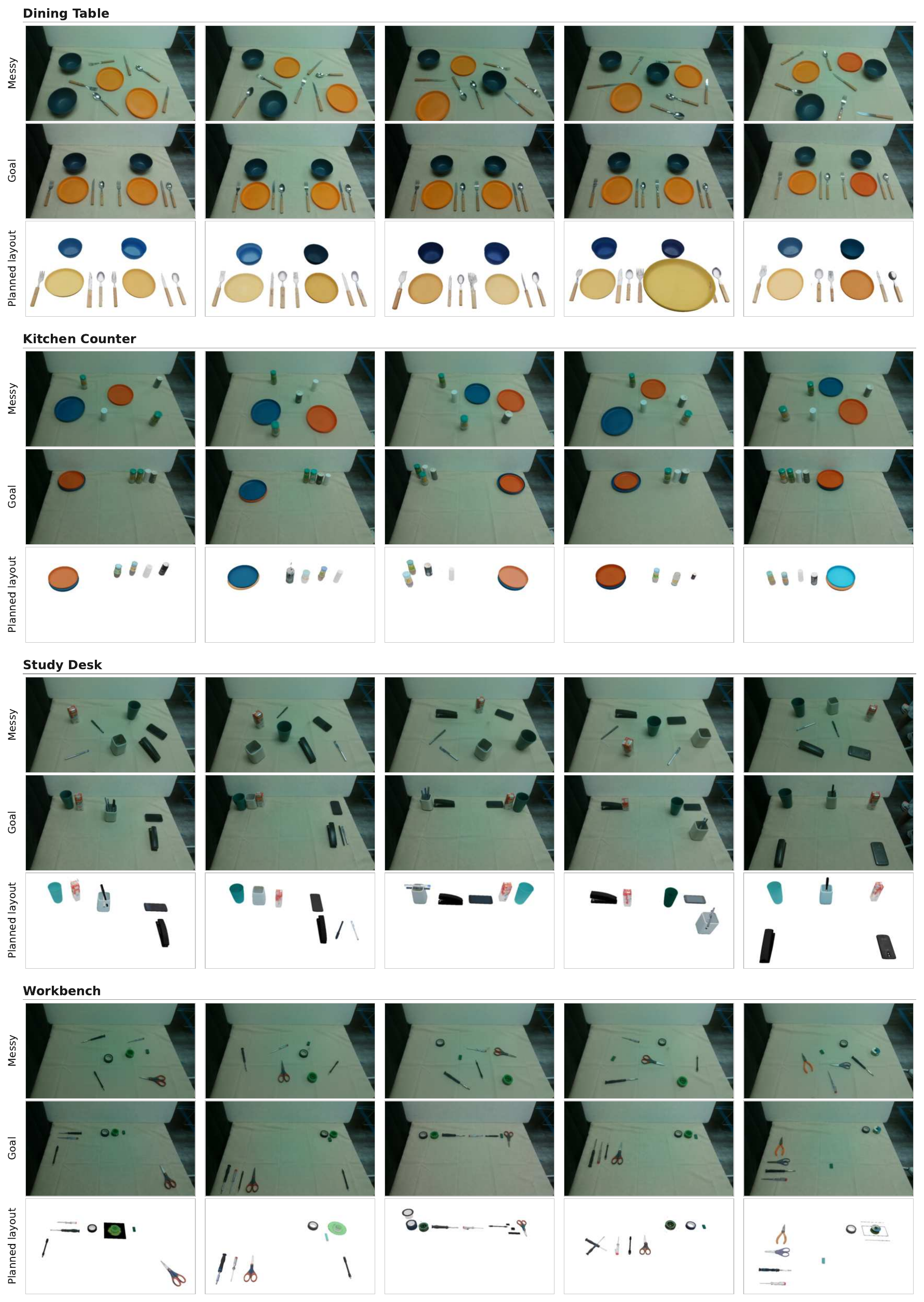}
\caption{All $20$ real-robot trials. Each block is one domain and each column
one trial; within a block the rows are the messy RGB-D observation the system
receives, the goal image it generates, and the target configuration its
program derives, rendered from the reconstructed meshes. The layout row is a
render of $Q^\ast$ before execution, so it shows what the system decided
rather than what the arm achieved.}
\label{fig:real-all-trials}
\end{figure*}

\paragraph{The $20$ shuffled trials.}
Figure~\ref{fig:real-all-trials} shows the observation, the generated goal,
and the derived target configuration for every trial. The layout row is
rendered from RecGen meshes reconstructed from a single view, so it carries
reconstruction artifacts that the physical scene does not: an object's mesh
may be coarse, mis-scaled, or missing surface detail. These artifacts belong
to the render, not to the program, which places entities by the pose and
extent grounding assigns them.

Two cases in the figure are worth reading closely, because each is a defect
that reaches the program's input and is nonetheless absorbed.

The study-desk pens are the clearest case, because they carry two independent
defects at once. The generated goal draws more pens standing in the holder than
the desk actually holds, and pose estimation on a pen in a holder is unreliable
in any case: the object is thin, largely occluded, and its visible extent
barely constrains its axis. The program absorbs both. Synthesis is constrained
to the inventory registered from the real observation (\S\ref{sec:program}), so
a depicted pen with no real counterpart has nothing to bind to and is dropped;
the pens that do exist are declared \texttt{in\_holder}, which routes them to
the insertion skill of \S\ref{app:execution} and places them by the holder's
opening rather than by their own recovered poses. The inventory contract
discards what the generator invented, and a relation the VLM reads correctly
substitutes for a measurement perception reads poorly.

One kitchen-counter layout appears to be missing an object. It is not. RecGen
returned a mesh for the white shaker at an anomalous scale, which the renderer
draws too small to see. The system assigned that entity a target position as
usual, and the program declared its shared line with the remaining shakers, so
the arrangement is complete even though the render does not show it. The
failure is in the reconstruction that draws the figure, not in the
configuration the figure is meant to depict.

\paragraph{Planning and execution outcomes.}
Planning succeeded on all $20$ scenes without restarts or manual edits.
The plans averaged $8.5$ moves. A sequence succeeds when the
robot completes the planned rearrangement. A failed move during the
plan triggers a full retry. The robot completed $20$ of $68$ sequence
attempts (about $30\%$). The per-move success rate includes subsequent
fine adjustments and was $304/355$ ($86\%$). Of the $51$ failed moves,
$48$ triggered sequence retries and $3$ occurred during fine adjustment
after successful rearrangements. These three failures left the sequence
outcomes unchanged. Final RGB-D observations
of the successful runs give mean errors of $9.28$\,mm for shared-line
alignment, $11.53$\,mm for even spacing, and $1.11^\circ$ for axis
alignment; these placement errors therefore describe successful runs.
Completion of the planning pipeline is thus a statement about deriving the
target, not about first-attempt execution, whose reliability is limited by
the error sources discussed next.

\paragraph{Where the residual error comes from.} The stages that derive the
target configuration $Q^\ast$ (goal generation, program synthesis, metric
grounding, refinement, and move ordering) were reliable across the trials:
each produced a usable result every time, and none was the cause of a
visible defect in a finished scene. The error that remains is concentrated
in the last step, physically carrying the plan out, and it has two sources.

The first is grasping. Grasp candidates come from AnyGrasp run on the observed
point cloud, and are then constrained to a top-down approach and filtered for
collision (\S\ref{app:execution}), so their quality tracks the quality of that
cloud. A sparse or noisy return, which is what a thin, dark or specular surface
tends to give, yields candidates that score well and hold poorly. The object
can then shift in the fingers, slip or rotate while it is carried, or be
brushed by the arm on the way. Each of these costs placement accuracy.

The second is the gap between the real scene and the observation of it. Every
stage after Stage~1 works on reconstructed geometry: a goal image whose depth is
estimated and rectified, a mesh whose unobserved back is predicted rather
than measured, and an extrinsic calibration. Each is close but not exact, so the pose the arm is
commanded to reach differs slightly from the pose the program intends. The
discrepancy is largest for small and thin objects, whose reconstruction is the
least constrained by the observation. This is the error the post-execution
repair stage of \S\ref{app:execution} exists to absorb, and it is why that stage
grades the declared relations against a fresh observation instead of trusting
the commanded poses.

Both sources sit downstream of the pipeline this paper contributes. They
arise in carrying a target configuration out rather than in deriving it, and
they are the kind of error that individual components address: a more robust
grasp synthesizer, observation from several RGB-D views or from video instead
of a single frame, and re-perception during execution in place of an open
loop would each raise placement accuracy without changing how the
configuration is obtained. What the trials establish is accordingly that the
arrangement a generated image specifies can be recovered and physically
realized.

\paragraph{Wall-clock cost.}
We timed the same $20$ runs from the RGB-D observation to an executable
target configuration, that is, goal generation, program synthesis, metric
grounding, refinement, and move ordering. Robot execution is not included,
nor is the simulated teleport-and-refine stage, which is skipped on real
scenes. A run takes $208.0$\,s on average (median $203.8$, s.d.\ $31.5$,
range $168.0$--$288.6$), or roughly three to four minutes. Per domain the
means are $228.7$\,s for the dining table, $215.3$\,s for the kitchen
counter, $196.6$\,s for the study desk, and $191.4$\,s for the workbench.

Two conditions qualify these numbers. Runs were strictly serial, one scene
at a time, so each had the whole reconstruction fleet to itself; scenes run
concurrently would queue behind one another and no single wall clock would
be representative. And the model services were already warm, so these are
not cold-start figures.

The cost is dominated by the two VLM calls rather than by geometry. Goal
image generation and program synthesis together account for $64.3\%$ of the
wall clock on average, and object count acts almost entirely through program
synthesis: it averages $86.8$\,s on the ten-object dining table against
$50.4$--$67.6$\,s elsewhere, while the geometric stages barely move. The
geometry tail is also the stable part: the layout render, goal-depth
rectification, and refinement took the same $1$, $1$, and $5$\,s in all $20$
runs.
Fleet fan-out is what keeps reconstruction off the critical path: per-object
RecGen averages $15$--$25$\,s and per-object RGBTrack $18$--$28$\,s, yet
reconstructing all six to ten objects of a scene costs $20$--$71$\,s and
pose estimation $24$--$48$\,s. The one mechanism that pushes a run past four
minutes is not inference but goal segmentation: in $2$ of $20$ runs,
ambiguous masks in the goal image made reference-mask assignment and its
SE(3) check cost about $120$\,s more than usual.

\subsection{Statistical Significance}
\label{app:significance}

\paragraph{Procedure.}
For each pair of outputs, the same judge sees both presentation orders.
The outcome is a win, a loss, a tie, or an order-inconsistent verdict.
\emph{Perception-only} failed on one of the 1{,}000 scenes, leaving
$999$ pairs for judging. Tables~\ref{tab:pairwise} and~\ref{tab:sig_main}
count that failure as a loss for \emph{Perception-only} on both criteria. Ties
and inconsistent verdicts carry no directional information, so we
restrict each test to the \emph{decided} pairs, $n_{\mathrm{dec}} =
\mathrm{wins} + \mathrm{losses}$, and apply a two-sided exact binomial
(sign) test of $H_0\!:\Pr(\mathrm{win}) = 0.5$. Interval estimates are
Clopper--Pearson exact $95\%$ confidence intervals on the win rate
among decided pairs. Because each table reports several comparisons, we
also give Holm-corrected $p$-values within each table; the correction
changes no conclusion in Table~\ref{tab:sig_main}. All $p$-values are
computed exactly from the binomial coefficients rather than by normal
approximation. These tests treat scenes as independent; Appendix~\ref{app:cluster}
repeats them with the 100 dataset templates as clusters.

\paragraph{Main results.} Table~\ref{tab:sig_main} tests the ten comparisons
of Table~\ref{tab:pairwise}. \organizeit{} is preferred over every ablation
at $p \le 2{\times}10^{-16}$, with confidence intervals whose lower bounds
are at least $62\%$, and the reference is in turn preferred over ours ($p \le
1.8{\times}10^{-6}$). The benchmark separates all five systems decisively at
this sample size. Appendix~\ref{app:second_judge} reports a second
judge's results on the available image pairs.

\paragraph{Sensitivity to inconsistent verdicts.}
The tests above exclude order-inconsistent verdicts, so we bound their
possible influence using the rates of Table~\ref{tab:pairwise}.
An inconsistent verdict is one the judge returned both ways, so the
neutral resolution is to split each comparison's inconsistent share
equally between win and loss. That leaves every direction in
Table~\ref{tab:pairwise} unchanged, on both criteria. The tidiness
conclusions are stronger still: they survive assigning the entire
inconsistent share to the opponent ($56.6$ vs.\ $37.4$, $52.9$ vs.\
$45.5$, $59.8$ vs.\ $39.7$), which no reading of an order-inconsistent
verdict would justify but which brackets the question outright.

\paragraph{Power on the SG-Bot benchmark.}
Table~\ref{tab:sig_sgbot} repeats the analysis for
Table~\ref{tab:sgbot}. Our system wins on every judge and both criteria
by win rate, but only GPT-5.5 on tidiness ($p = 0.037$), GPT-5.5 on
user intent ($p < 10^{-6}$), and Claude Opus 4.8 on user intent ($p =
0.050$) reach $\alpha = 0.05$ unadjusted. This reflects the size of the
benchmark rather than the absence of an effect: SG-Bot's benchmark
contains 90 scenes, which leaves only 64--78 decided pairs after ties
and inconsistent verdicts are removed. At the observed win rates, a
two-sided exact test on that many pairs has a power of only $20\%$ to
$46\%$ in the non-significant cells, and would need $123$ to $411$
decided pairs to reach the conventional $80\%$. We therefore read
Table~\ref{tab:sgbot} as a consistent directional result on a small
established benchmark, and treat the 1{,}000-scene evaluation of
Table~\ref{tab:pairwise}, where every comparison is significant by
several orders of magnitude, as the statistically powered evidence.

\begin{table*}[t]
\centering
\small
\setlength{\tabcolsep}{1.1mm}
\begin{tabular}{@{}llrrrcl@{}}
\toprule
Comparison & Crit. & W & L & $n_{\mathrm{dec}}$ & Win\% [95\% CI] & $p$ (Holm) \\
\midrule
vs.\ Perception-only & Tid. & 566 & 177 & 743 & 76.2 [72.9, 79.2] & $3{\times}10^{-47}$ \\
vs.\ VLM w/ goal     & Tid. & 529 & 200 & 729 & 72.6 [69.2, 75.8] & $3{\times}10^{-34}$ \\
vs.\ VLM w/o goal    & Tid. & 598 & 201 & 799 & 74.8 [71.7, 77.8] & $1{\times}10^{-45}$ \\
vs.\ Reference goal  & Tid. & 236 & 604 & 840 & 28.1 [25.1, 31.3] & $5{\times}10^{-37}$ \\
VLM w/ vs.\ w/o goal & Tid. & 427 & 330 & 757 & 56.4 [52.8, 60.0] & $9.5{\times}10^{-4}$ \\
\midrule
vs.\ Perception-only & UI & 435 & 221 & 656 & 66.3 [62.6, 69.9] & $2{\times}10^{-16}$ \\
vs.\ VLM w/ goal     & UI & 470 & 214 & 684 & 68.7 [65.1, 72.2] & $3{\times}10^{-22}$ \\
vs.\ VLM w/o goal    & UI & 478 & 251 & 729 & 65.6 [62.0, 69.0] & $2{\times}10^{-16}$ \\
vs.\ Reference goal  & UI & 325 & 466 & 791 & 41.1 [37.6, 44.6] & $1.8{\times}10^{-6}$ \\
VLM w/ vs.\ w/o goal & UI & 305 & 376 & 681 & 44.8 [41.0, 48.6] & $7.3{\times}10^{-3}$ \\
\bottomrule
\end{tabular}
\caption{Exact binomial tests for Table~\ref{tab:pairwise}
(1{,}000 scenes). $n_{\mathrm{dec}}$ is the number of decided pairs;
win\% and the confidence interval are computed among those.
Holm correction is applied across the ten tests.}
\label{tab:sig_main}
\end{table*}

\begin{table*}[t]
\centering
\small
\setlength{\tabcolsep}{1.1mm}
\begin{tabular}{@{}llrrrcll@{}}
\toprule
Judge & Crit. & W & L & $n_{\mathrm{dec}}$ & Win\% [95\% CI] & $p$ (Holm) & Pow. \\
\midrule
GPT-5.5    & Tid. & 47 & 28 & 75 & 62.7 [50.7, 73.6] & 0.037 (0.18) & 55\% \\
Opus 4.8   & Tid. & 43 & 26 & 69 & 62.3 [49.8, 73.7] & 0.053 (0.20) & 46\% \\
Gemini 3.1 Pro & Tid. & 47 & 31 & 78 & 60.3 [48.5, 71.2] & 0.089 (0.20) & 37\% \\
\midrule
GPT-5.5    & UI & 52 & 12 & 64 & 81.2 [69.5, 89.9] & $4.6{\times}10^{-7}$ ($2.7{\times}10^{-6}$) & 100\% \\
Opus 4.8   & UI & 42 & 25 & 67 & 62.7 [50.0, 74.2] & 0.050 (0.20) & 55\% \\
Gemini 3.1 Pro & UI & 41 & 31 & 72 & 56.9 [44.7, 68.6] & 0.289 (0.29) & 20\% \\
\bottomrule
\end{tabular}
\caption{Exact binomial tests for Table~\ref{tab:sgbot} (90 scenes).
Unadjusted $p$; Holm-corrected values appear in parentheses. Power is
the probability that a two-sided exact test at $\alpha = 0.05$ would
detect an effect of the observed size at this $n_{\mathrm{dec}}$.}
\label{tab:sig_sgbot}
\end{table*}

\paragraph{Representative set.}
Two analyses are run on a 100-scene representative subset rather than
the full benchmark: the plan-before-edit ablation
(Table~\ref{tab:plan_ablation}) and the human validation of the judging
protocol (\S\ref{sec:judge_consistency}). The subset is built by
sampling one scene from each of the 100 templates, so it covers every
template exactly once and contains 100 distinct scenes. Both analyses
use the same subset.

\paragraph{Plan-before-edit ablation.}
Applying the same test to Table~\ref{tab:plan_ablation}, planning wins
on tidiness with $51$ wins against $22$ losses ($n_{\mathrm{dec}} =
73$, $69.9\%$ [$58.0$, $80.1$], $p = 9.1{\times}10^{-4}$) and on user
intent with $85$ against $5$ ($n_{\mathrm{dec}} = 90$, $94.4\%$
[$87.5$, $98.2$], $p = 7.5{\times}10^{-20}$). Both are significant at
$\alpha = 0.05$ despite the smaller subset, because the effect is far
larger than the one separating our system from SG-Bot.

\subsection{Template-Clustered Re-analysis of the Main Results}
\label{app:cluster}

The tests of Appendix~\ref{app:significance} treat the 1{,}000 scenes as
independent. This subsection relaxes that assumption.

\paragraph{Procedure.} The 1{,}000 scenes are instantiated from 100
templates, 10 per template (\S4), so the tests of
Appendix~\ref{app:significance} treat as independent a sample that is nested
by construction. We therefore repeat all ten comparisons treating each
template as a cluster (Table~\ref{tab:sig_cluster}). For every comparison we
estimate the intra-cluster correlation of the binary win indicator among
decided pairs, the resulting design effect $1 + (m_0 - 1)\,\mathrm{ICC}$
with $m_0$ the mean cluster size, and the effective sample size
$n_{\mathrm{eff}} = n_{\mathrm{dec}} / \mathrm{DEFF}$; we then re-test the
win rate against $0.5$ with a cluster-robust (sandwich) Wald statistic
referred to a $t$ distribution on $99$ degrees of freedom, and Holm-correct
across the ten clustered tests. As a check that does not depend on the
sandwich approximation, we also collapse each template to a single
observation, its win rate among its own decided pairs, and apply a sign test
to the 100 template-level values. A cluster bootstrap over templates
($20{,}000$ resamples) gives intervals matching the sandwich ones to within
a percentage point throughout.

Clustering inflates standard errors by $1.2$--$1.7\times$ for the
ablations and $2.1$--$2.3\times$ for the reference. Effective sample
sizes range from $163$ to $476$. For user intent against
\emph{Perception-only}, GPT-5.5 selected a winner in $655$ pairs. The automatic
win brings the count to $656$ in Table~\ref{tab:sig_main}. The conclusions
of \S\ref{sec:exp-main} nonetheless survive: all six comparisons of
\organizeit{} against the three ablations remain significant after Holm
correction, the weakest at $p = 2.4{\times}10^{-6}$, and the
template-level sign test agrees, with $64$--$86$ of the $87$--$98$
decided templates favoring \organizeit{} in each case. Two secondary
readings do not survive and should be qualified accordingly. The reference
row stays significant on tidiness ($p = 8.3{\times}10^{-9}$) but not on
user intent ($p = 0.054$; $44$ templates against $52$), so the
narrowing of the human-reference gap on user intent
(\S\ref{sec:exp-main}) is a descriptive observation rather than a
tested one. In the last row, the tidiness advantage of \emph{VLM w/
goal} over \emph{VLM w/o goal} holds ($p = 0.033$) while its user-intent
disadvantage does not ($p = 0.054$; sign test $p = 0.12$), and the main
text accordingly reports that difference as not significant.

\paragraph{Why the template clusters are weak.}
The measured ICCs, $0.07$--$0.25$ across the ablation comparisons, are
modest for a design with ten observations per cluster, and the
instantiation procedure explains why. A template fixes only the object
categories and their counts, which is the one thing its ten scenes do
share. Everything else is resampled. The assets realizing those
categories are drawn interchangeably, leaving the ten scenes with
near-disjoint inventories: the mean pairwise Jaccard similarity of
asset sets within a template is $0.163$, and in $98$ of $100$ templates
all ten asset multisets are distinct. Table texture is resampled
independently, giving a mean of $7.4$ distinct textures per ten scenes.
The DSL parameters are perturbed within their admissible ranges, with a
median jitter of $3$\,cm in $x$ and $5$\,cm in $y$. And the messy scene
that each system actually observes is produced by a physics drop onto a
random unoccupied region, retaining $89\%$ of the dataset-wide
positional spread within a single template (Appendix~\ref{app:bias}).
Two scenes from one template thus share a category list and little
else, which is why grouping by template removes far less independent
information than the nominal ten-to-one nesting would suggest.

\begin{table*}[t]
\centering
\small
\setlength{\tabcolsep}{1.1mm}
\begin{tabular}{@{}llrrrcrrrr@{}}
\toprule
Comparison & Crit. & ICC & DEFF & $n_{\mathrm{eff}}$
& CR $95\%$ CI & $p$ (CR, Holm) & $T^{+}$ & $T^{-}$ & $p$ (sign) \\
\midrule
vs.\ Perception-only & Tid. & 0.111 & 1.71 & 433 & [72.1, 80.2] & $1.1{\times}10^{-21}$ & 86 & 12 & $5.9{\times}10^{-15}$ \\
vs.\ VLM w/ goal     & Tid. & 0.151 & 1.95 & 374 & [67.8, 77.3] & $1.5{\times}10^{-14}$ & 76 & 17 & $4.5{\times}10^{-10}$ \\
vs.\ VLM w/o goal    & Tid. & 0.115 & 1.81 & 443 & [70.7, 79.0] & $7.1{\times}10^{-20}$ & 82 & 11 & $1.4{\times}10^{-14}$ \\
vs.\ Reference goal  & Tid. & 0.441 & 4.26 & 197 & [21.6, 34.6] & $8.3{\times}10^{-9}$  & 23 & 71 & $7.3{\times}10^{-7}$ \\
VLM w/ vs.\ w/o goal & Tid. & 0.117 & 1.77 & 429 & [51.5, 61.3] & $0.033$               & 57 & 34 & $0.021$ \\
\midrule
vs.\ Perception-only & UI & 0.068 & 1.38 & 476 & [61.9, 70.6] & $2.8{\times}10^{-10}$ & 69 & 18 & $3.3{\times}10^{-8}$ \\
vs.\ VLM w/ goal     & UI & 0.232 & 2.35 & 291 & [63.1, 74.3] & $9.3{\times}10^{-9}$  & 69 & 23 & $1.7{\times}10^{-6}$ \\
vs.\ VLM w/o goal    & UI & 0.248 & 2.56 & 285 & [59.8, 71.4] & $2.4{\times}10^{-6}$  & 64 & 28 & $2.2{\times}10^{-4}$ \\
vs.\ Reference goal  & UI & 0.559 & 4.86 & 163 & [33.2, 49.0] & $0.054$               & 44 & 52 & $0.475$ \\
VLM w/ vs.\ w/o goal & UI & 0.154 & 1.89 & 360 & [39.5, 50.1] & $0.054$               & 38 & 54 & $0.117$ \\
\bottomrule
\end{tabular}
\caption{Template-clustered re-analysis of Table~\ref{tab:sig_main},
treating each of the 100 templates as a cluster. ICC is the
intra-cluster correlation of the win indicator among decided pairs;
DEFF $= 1 + (m_0-1)\,\mathrm{ICC}$; $n_{\mathrm{eff}} =
n_{\mathrm{dec}}/\mathrm{DEFF}$, to be read against the
$n_{\mathrm{dec}}$ of Table~\ref{tab:sig_main}. The interval and
$p$-value are cluster-robust (sandwich, $t_{99}$), with Holm applied
across the ten tests. $T^{+}$ and $T^{-}$ count templates whose own win
rate is above and below $50\%$; templates tied at exactly $50\%$ enter
neither and the sign test is taken over the rest.}
\label{tab:sig_cluster}
\end{table*}

\subsection{A Second Judge over the Full Benchmark}
\label{app:second_judge}

To check whether the preferences in Table~\ref{tab:pairwise} depend on
GPT-5.5, we re-judge the available image pairs with Gemma-4-12B, the
open-weight model served locally that appears as $V_6$ in
Appendix~\ref{app:exp_details}. It is not a peer of GPT-5.5: by
Table~\ref{tab:app_equiv} it is the weakest of the twelve judges, missing the
human-consensus margin by $7.8$~pt. That works in the argument's favour, since
a direction produced by the judge rather than by the systems should break down
under the judge least like the original. It is also the only judge we could
run at this scale: the other open-weight judge, Qwen3.6-27B, scores better on
the equivalence test but answers in about $30$\,s per call against Gemma's
$1.5$\,s, and that ratio is what decides a ten-thousand-call sweep. Everything else is held fixed: the
same rendered post-execution images, the same prompt, and the same
bidirectional protocol with the same folding of the two presentation orders
(\S\ref{sec:exp-protocol}). The sweep covers \organizeit{} against the three
ablations and the reference, plus the \emph{messy} input as a floor, about
$10{,}000$ judgments in all; the fifth row of Table~\ref{tab:pairwise}, which
compares two ablations with each other, was not re-judged.

\paragraph{Results.}
All eight judge--criterion cells of Table~\ref{tab:second_judge} reproduce the
direction of Table~\ref{tab:pairwise}, and every test is significant after
Holm correction, the weakest at $p = 2.9{\times}10^{-13}$. Read as win rates
among decided pairs, the quantity comparable across judges with different tie
rates, Gemma's tidiness figures land within $2.1$ points of GPT-5.5's on all
four comparisons and reproduce its ordering of the three ablations exactly;
user intent moves by up to $8.1$ points but leaves every cell on the same side
of $50\%$. Scene by scene, on the $1{,}838$ tidiness pairs where both judges
commit to a winner they name the same winner $84.5\%$ of the time, against the
$83.0\%$ that human raters reach with each other
(Appendix~\ref{app:exp_details}).

Gemma abstains far more than GPT-5.5, most heavily where the arrangements are
most alike: it calls $48.0\%$ of the \emph{Perception-only} tidiness
comparisons a tie against GPT-5.5's $6.0\%$. That is a sensitivity threshold
rather than indifference, as the floor row shows, since against the untouched
messy scene it commits on $88.4\%$ of pairs and wins $99.5\%$ of them. The
cost is statistical power, visible in the table as a smaller
$n_{\mathrm{dec}}$ rather than as a changed direction.

\paragraph{Why not a frontier judge at full scale.}
Rerunning Gemini 3.1 Pro or Claude Opus 4.8 over all 1{,}000 scenes was a
budget decision rather than a methodological one. Each judgment carries two
rendered images and a reasoning trace, so a single comparison judged over the
100-scene representative set already costs roughly $6$M tokens with GPT-5.5,
and a full sweep multiplies that by ten in scenes and by five in comparisons:
on the order of $300$M tokens per judge, or $600$M for both, metered per
token at the two remaining vendors and well beyond the budget available for
the evaluation. Gemma-4-12B runs on our own hardware at no marginal token
cost, which is why it is the judge we could afford to run ten thousand
times. Magnitudes under an equally capable
independent judge at this scale therefore remain to be reported.

\begin{table*}[t]
\centering
\small
\setlength{\tabcolsep}{1.1mm}
\begin{tabular}{@{}ll rrrr rcl r@{}}
\toprule
 & & \multicolumn{4}{c}{Gemma-4-12B (\%)} & & & & GPT-5.5 \\
\cmidrule(lr){3-6}
Comparison & Crit. & Win & Loss & Tie & Inc.
& $n_{\mathrm{dec}}$ & Win\% [95\% CI] & $p$ (Holm) & Win\% \\
\midrule
vs.\ Perception-only & Tid. & \textbf{30.8} & 9.6  & 48.0 & 11.5 & 404 & 76.2 [71.8, 80.3] & $3{\times}10^{-26}$ & 76.2 \\
vs.\ VLM w/ goal     & Tid. & \textbf{46.3} & 18.2 & 13.8 & 21.7 & 645 & 71.8 [68.1, 75.2] & $2{\times}10^{-28}$ & 72.6 \\
vs.\ VLM w/o goal    & Tid. & \textbf{53.0} & 17.4 & 3.5  & 26.1 & 704 & 75.3 [71.9, 78.4] & $9{\times}10^{-42}$ & 74.8 \\
vs.\ Reference goal  & Tid. & 15.5 & \textbf{35.9} & 0.9  & 47.7 & 514 & 30.2 [26.2, 34.3] & $5{\times}10^{-19}$ & 28.1 \\
vs.\ Messy input     & Tid. & \textbf{88.0} & 0.4  & 0.1  & 11.5 & 884 & 99.5 [98.8, 99.9] & $4{\times}10^{-255}$ & 99.0$^{\dagger}$ \\
\midrule
vs.\ Perception-only & UI & \textbf{22.3} & 8.8  & 61.3 & 7.6  & 311 & 71.7 [66.3, 76.6] & $2{\times}10^{-14}$ & 66.3 \\
vs.\ VLM w/ goal     & UI & \textbf{36.9} & 17.3 & 27.6 & 18.2 & 542 & 68.1 [64.0, 72.0] & $7{\times}10^{-17}$ & 68.7 \\
vs.\ VLM w/o goal    & UI & \textbf{49.0} & 17.5 & 10.4 & 23.1 & 665 & 73.7 [70.2, 77.0] & $1{\times}10^{-34}$ & 65.6 \\
vs.\ Reference goal  & UI & 21.5 & \textbf{39.5} & 1.1  & 37.9 & 610 & 35.2 [31.5, 39.2] & $2.9{\times}10^{-13}$ & 41.1 \\
vs.\ Messy input     & UI & \textbf{77.9} & 4.5  & 0.4  & 17.2 & 824 & 94.5 [92.8, 96.0] & $7{\times}10^{-173}$ & 95.8$^{\dagger}$ \\
\bottomrule
\end{tabular}
\caption{Gemma-4-12B results. Win/Loss/Tie/Inc.\ are percentages of
judged pairs from \organizeit{}'s perspective. Both judges saw $999$
pairs for \emph{Perception-only}. Gemma's columns use only those pairs
for this comparison. The GPT-5.5 column repeats the decided-pair rates
from Table~\ref{tab:sig_main}, including the automatic win.
Gemma judged 1{,}000 pairs for each other comparison. Win\% and intervals
use decided pairs. We apply Holm correction to the ten $p$-values.
$^{\dagger}$GPT-5.5 judged the messy input on the 100-scene subset only.}
\label{tab:second_judge}
\end{table*}

\subsection{What the Benchmark Can and Cannot Favor}
\label{app:bias}

Our tidy templates are annotated with the same DSL that
\S\ref{sec:program} uses as a target language, which invites the
question of whether the benchmark rewards DSL-shaped arrangements and
therefore flatters our system. This subsection traces where the
annotation actually enters the evaluation.

\paragraph{The inventory is fixed before any DSL is written.} The order in
which the dataset is built already rules out the most direct form of the
concern. A template's content (the activity, the situational prompt, and the
object list fixing which categories appear and how many of each) is proposed
by a VLM from the scenario alone and then curated by hand for everyday
plausibility (\S4). Only afterwards do annotators author the tidy
configuration for that already-fixed inventory, and the DSL is the notation
they write it in. No object is admitted because it is convenient to express,
and none is dropped because it is not: the annotation is fitted to the
inventory rather than the inventory to the annotation. The DSL is thus
confined to a single step of construction, one that changes where the given
objects go and never what they are. The curated templates carry a median of
$7$ categories under a median of $15$ constraints each, drawn from the same
open inventory of $766$ assets in $100$ categories that every evaluated
system must handle.

\paragraph{Where the DSL enters, and where it does not.} The DSL annotation
is used for exactly two things: instantiating the tidy scene of each dataset
entry, and defining the \emph{Reference goal} in
\S\ref{sec:exp-main}. It does not touch the input any system sees. The
evaluated observation is the \emph{messy} scene, which carries no DSL
constraint at all: every object is dropped from above onto a random
unoccupied table region and settles under physics (\S4), so its layout is a
physical outcome rather than an annotated one. Measured across the
benchmark, the within-template standard deviation of object $xy$ position in
the messy scenes is $19.3$\,cm against $21.6$\,cm across the whole dataset.
The input a system is asked to organize retains $89\%$ of the dataset-wide
spatial spread even among scenes built from the same template. No evaluated
system receives the template, the constraint file, the DSL program, or the
tidy configuration; each receives the messy RGB-D observation and the task
prompt, and our own program is extracted from a generated goal image rather
than read off the annotation. The judge, in turn, sees two rendered
post-execution images and the task prompt, with system identities withheld
and presentation order swapped (\S\ref{sec:exp-protocol}); it is never shown
the annotation, the reference configuration, or which arrangement came from
a program.

\paragraph{The comparison is internal to one pipeline.}
Rows 1--3 of Table~\ref{tab:pairwise} compare \organizeit{} against
ablations of \organizeit{}. All arms share the same pipeline
except for the components removed by each ablation
(\S\ref{sec:exp-main}). A benchmark-level preference for DSL-shaped
layouts, if one existed, would act identically on all four arms and so
could not open a margin between them. The margins are also not ordered
by whether an arm writes a program: \emph{Perception-only} uses no
program at all and loses on tidiness by $38.9$ points, which falls
between the two program-writing arms ($32.9$ and $39.7$). If the
evaluation were rewarding programs as such, the one arm without a
program would be the outlier, and it is not.

\paragraph{The reference row runs the other way.}
The single place the annotation appears as a competitor is the
\emph{Reference goal} row, and there it beats us: $60.4\%$ to $23.6\%$
on tidiness. A benchmark tilted toward our compiled output would not
rank that output below the annotated configuration by the largest
margin in the table. What the row shows instead is a judge that
prefers the human-curated layout to the machine-produced one, which is
the direction an unbiased evaluation of a system still short of human
quality should produce. That the judge's preferences are human-like
rather than annotation-shaped is established independently in
\S\ref{sec:judge_consistency}: on the 100-scene subset, VLM verdicts
agree with human raters at a rate statistically indistinguishable from
human--human agreement, and those raters saw only rendered images and
never any part of the DSL.

\section{Arrangement DSL: Syntax and Semantics}
\label{app:dsl}

This appendix gives the full syntax and semantics of the arrangement
DSL summarized in Table~\ref{tab:dsl}, the static checks that decide
whether a synthesized program is well formed, and the evaluator that
turns a program into a target configuration. It closes with statistics
over the 16{,}865 relation declarations that the system wrote across
the 1{,}000 scenes of \S\ref{sec:exp-main}.

\subsection{Design Rationale}

The language exists to make one distinction operational: which
properties of a depicted arrangement are \emph{structural} and must
survive metric estimation, and which are \emph{measurements} that
estimation is supposed to supply. Three commitments follow.

\paragraph{Relations own the structure; perception owns the numbers.}
Every relation separates a discrete part, fixed by the VLM, from a
continuous part, left open for perception. A row of three items is
declared once as a shared line plus an even-spacing group; what the
spacing \emph{is} never appears in the VLM's output. This is what lets
the two channels of \S\ref{sec:program} and \S\ref{sec:grounding}
disagree about millimeters without disagreeing about whether the row is
a row.

\paragraph{Single assignment over pose variables.} Each object exposes
exactly three scalar variables, $o.x$, $o.y$, and $o.\psi$; every
declaration publishes the write-set it claims, and each variable must be
claimed exactly once. A pose may therefore be assembled from several
relations, a keyboard's $x$ from a shared column with the monitor and its
$y$ from an absolute placement, while remaining free of the silent
overwrites that make a chain of pairwise offsets ambiguous. Height is
deliberately not a variable: $z$ follows from the table plane or from a
declared support relation together with the reconstructed geometry, so no
declaration can put an object at an unsupported height.

\paragraph{Well-formedness is decidable without geometry.}
Because write-sets and read-sets are declared rather than inferred,
inventory coverage, define-before-use, and write conflicts are checked
symbolically, before any mesh is touched. A malformed program is
rejected with the two declarations that collide, which turns program
synthesis into a loop the VLM can close by itself
(\S\ref{app:dsl_static}).

\subsection{Program Form and Coordinate Conventions}

A program is a JSON object with a single key, \texttt{constraints},
holding an ordered list of relation declarations; nothing else is
accepted at the top level. Object references are the \texttt{object\_id}
strings of the registered inventory, and a declaration naming an
unregistered identifier is rejected. Writing $S$ for the list of
declarations stripped of its continuous arguments and $\theta$ for those
arguments, a program is the pair $P=(S,\theta)$ of \S\ref{sec:program}.

Positions live in the table frame, seen from the user's side of the
table: $x$ increases to the right, $y$ increases away from the user, and
the table center is the origin. Yaw $\psi$ is the rotation about the
table normal, in degrees. Extraction emits $\theta$ in table-normalized
units, where the table edges sit near $\pm 1$ on each axis, because the
VLM reads the goal image and not a ruler; grounding replaces those
values with meters in the same frame (\S\ref{sec:grounding}). The
skeleton $S$ carries over unchanged, so the normalized program and the
grounded one are the same program under two unit systems.

\subsection{The Relation Vocabulary}\label{app:dsl_vocabulary}

Table~\ref{tab:dsl_full} lists the twelve relation types with their
read-sets, write-sets, and the split of their arguments between $S$ and
$\theta$. Table~\ref{tab:dsl} in the main text groups them by family:
\texttt{table\_x/y} covers the three absolute placements,
\texttt{x/y\_offset\_from} the three offsets, and \texttt{in\_same\_line}
the two shared-coordinate relations.

Two entries deserve comment. \texttt{on\_top\_of} writes no pose variable at
all: it declares that one object rests on another, which fixes the supported
object's height and assigns it to a stacking layer, while its planar
variables must still be written by other declarations; concentric stacking
is expressed as \texttt{on\_top\_of} plus an offset of zero.
\texttt{in\_holder}, by contrast, writes all three variables at once,
because inserting a pen into a cup determines position and yaw together; an
object placed this way therefore admits no further declaration, not even
\texttt{align\_axis}.

\begin{table*}[t]
\centering
\small
\setlength{\tabcolsep}{3pt}
\begin{tabular}{@{}lllp{138pt}l@{}}
\toprule
Relation & Reads & Writes & Discrete arguments ($S$) & Continuous arguments ($\theta$) \\
\midrule
\texttt{table\_x}                  & ---                & $o.x$                     & \texttt{object}                                              & \texttt{x} \\
\texttt{table\_y}                  & ---                & $o.y$                     & \texttt{object}                                              & \texttt{y} \\
\texttt{table\_xy}                 & ---                & $o.x$, $o.y$              & \texttt{object}                                              & \texttt{x}, \texttt{y} \\
\texttt{x\_offset\_from}           & $a.x$              & $o.x$                     & \texttt{object}, \texttt{anchor}                             & \texttt{dx} \\
\texttt{y\_offset\_from}           & $a.y$              & $o.y$                     & \texttt{object}, \texttt{anchor}                             & \texttt{dy} \\
\texttt{xy\_offset\_from}          & $a.x$, $a.y$       & $o.x$, $o.y$              & \texttt{object}, \texttt{anchor}                             & \texttt{dx}, \texttt{dy} \\
\texttt{in\_same\_vertical\_line}  & $a.x$              & $o.x$ for each $o \neq a$ & \texttt{objects}, \texttt{anchor}                            & --- \\
\texttt{in\_same\_horizontal\_line}& $a.y$              & $o.y$ for each $o \neq a$ & \texttt{objects}, \texttt{anchor}                            & --- \\
\texttt{evenly\_spaced\_from\_anchor} & $a.u$           & $o.u$ for each $o \neq a$ & \texttt{objects}, \texttt{anchor}, \texttt{order}, \texttt{axis}: \texttt{x} $|$ \texttt{y}, \texttt{mode}: \texttt{obj\_center} $|$ \texttt{footprint} & \texttt{spacing} \\
\texttt{align\_axis}               & ---                & $o.\psi$                  & \texttt{object}, \texttt{axis}: \texttt{horizontal} $|$ \texttt{vertical} $|$ \texttt{custom} $|$ \texttt{any} & yaw, when \texttt{axis} is \texttt{custom} \\
\texttt{on\_top\_of}               & ---                & --- (support only)        & \texttt{object}, \texttt{anchor}                             & --- \\
\texttt{in\_holder}                & $h.x$, $h.y$       & $o.x$, $o.y$, $o.\psi$    & \texttt{object}, \texttt{holder}                             & --- \\
\bottomrule
\end{tabular}
\caption{Complete relation vocabulary. $o$ is the constrained object,
$a$ the anchor, $h$ the holder, and $u \in \{x,y\}$ the declared axis.
Reads must have been written by an earlier declaration; writes must be
unclaimed. Arguments in the $S$ column are discrete and fixed by the
VLM; those in the $\theta$ column are continuous and filled by
perception.}
\label{tab:dsl_full}
\end{table*}

\paragraph{Orientation.}
\texttt{align\_axis} takes one of four discrete values.
\texttt{horizontal} and \texttt{vertical} put the object's long axis
along $x$ and along $y$ respectively; \texttt{any} marks an orientation
that carries no meaning, as for a plate or a bowl, and leaves the
downstream stages free; \texttt{custom} marks a visibly off-axis
placement whose angle the VLM does not attempt to state, and is the one
case in which \texttt{align\_axis} contributes a continuous field for
perception to fill. This is the mechanism behind the claim of
\S\ref{sec:grounding} that off-axis orientations are measured rather
than named.

\subsection{Static Well-Formedness}
\label{app:dsl_static}

A candidate program is accepted only if it passes four checks, all of
them symbolic. \textbf{Completeness}: every registered object has
$x$, $y$, and $\psi$ written. \textbf{Single assignment}: no variable is
written twice, within a declaration or across declarations.
\textbf{Define-before-use}: every variable a declaration reads was
written by an earlier one, which makes the anchor structure a directed
acyclic order rather than a system to be solved. \textbf{Layer
consistency}: an even-spacing group may not contain both objects of an
\texttt{on\_top\_of} pair, since spacing an object against the very
object it rests on is not realizable; shared-line relations carry no
such restriction and may cross layers, so a mouse on a mousepad can
still share a column with the monitor.

Schema-level conditions are checked alongside: each declaration carries
exactly the keys its type defines, the anchor belongs to the group it
anchors, \texttt{order} is a permutation of \texttt{objects},
\texttt{spacing} is non-negative, and an object is never its own anchor.

Rejection is reported as a machine-readable code together with the
offending declaration index; an over-definition additionally names the
earlier declaration that claimed the variable, so the report identifies
both ends of the conflict. That report, the rejected program, and the
original prompt are returned to the VLM, which may retry, to a maximum
of three attempts.

Across the 1{,}000 scenes of \S\ref{sec:exp-main}, $994$ programs ($99.4\%$)
were accepted on the first attempt. All $6$ rejections were the same check
firing, an even-spacing group that mixed a stacked object with its support,
and all $6$ were accepted on the second attempt, so one round of feedback
repaired every rejected program. No program needed a third attempt, and
every program in the benchmark was ultimately accepted. The check that fires
is also the one the language cannot make unnecessary: completeness, single
assignment, and define-before-use are properties of the program text that
the prompt can and does teach, whereas layer consistency couples two
declarations through a stacking relation that may be several lines apart,
which is the one condition the VLM occasionally misses on a first pass.

\subsection{Evaluation Semantics}

$\mathrm{Eval}(S,\theta)$ maps a well-formed program to a complete
configuration in two passes.

\paragraph{Pass 1: orientation.}
Every \texttt{align\_axis} declaration is resolved first, independently
of the others, since it reads nothing. Let $w$ and $h$ be the object's
footprint extents along the two table axes in its local frame. Then
\texttt{any} yields $0^\circ$; \texttt{horizontal} yields $0^\circ$ if
$w \ge h$ and $90^\circ$ otherwise; \texttt{vertical} yields the
complement; and \texttt{custom} takes the angle supplied in $\theta$,
for which the ungrounded layout render substitutes a fixed $45^\circ$
placeholder. Yaw is resolved before position because footprint spacing
depends on how much room a rotated object occupies along the spacing
axis.

\paragraph{Pass 2: position.}
The declarations are then swept once in order, each writing the
variables it claims:
\begin{itemize}
\itemsep0pt
\item \texttt{table\_x}, \texttt{table\_y}, \texttt{table\_xy} write
their literal arguments.
\item \texttt{x\_offset\_from} writes $o.x = a.x + \mathtt{dx}$, and
\texttt{y\_offset\_from} and \texttt{xy\_offset\_from} analogously.
\item \texttt{in\_same\_vertical\_line} writes $o.x = a.x$ for every
member other than the anchor; \texttt{in\_same\_horizontal\_line} does
the same for $y$.
\item \texttt{evenly\_spaced\_from\_anchor} propagates outward from the
anchor in both directions along \texttt{order}. The step between
consecutive members $a$ and $b$ is $\delta(a,b) = s$ in
\texttt{obj\_center} mode and
$\delta(a,b) = s + \left(e_u(a) + e_u(b)\right)/2$ in
\texttt{footprint} mode, where $s$ is the declared spacing and $e_u(o)$
is the extent of $o$ along the spacing axis $u$ at the yaw resolved in
pass~1. Footprint mode therefore declares an edge-to-edge gap, which
stays collision-free when objects of different size share a row.
\item \texttt{on\_top\_of} has no numeric effect.
\item \texttt{in\_holder} copies the holder's $x$, $y$, and yaw.
\end{itemize}

Because single assignment and define-before-use hold, the sweep needs no
iteration, no ordering heuristic, and no conflict resolution: each
variable is written once, at the moment its declaration is reached, from
values already present. $\mathrm{Eval}$ is thus a deterministic
function of $(S,\theta)$, and the configuration it returns satisfies
every declaration by construction rather than by optimization.

\paragraph{Grounded evaluation.} The grounded pass calls the same evaluator
on $(S,\hat\theta)$, with two differences. Extents are metric rather than
table-normalized, and yaw is supplied directly from the registered goal-side
pose of each object rather than derived in pass~1, so \texttt{align\_axis}
contributes no number to the grounded configuration, and its discrete value
acts earlier, as a constraint on the render-and-compare pose search. The
result is $Q^\ast$.

\subsection{A Worked Example}

Scene \texttt{oi\_0003} holds a plate, a slice of bread, a coffee cup, a
phone, and a carton of milk. The synthesized program is thirteen
declarations:

\begin{lstlisting}[style=prompt, numbers=none, basicstyle=\ttfamily\footnotesize,
caption={Extracted program for \texttt{oi\_0003}, with $\theta$ in
table-normalized units. Eight declarations fix structure and five
supply initial parameter values.},
label={lst:dsl_example}]
{"type":"table_xy","object":"plate","x":-0.10,"y":-0.35}
{"type":"align_axis","object":"plate","axis":"any"}
{"type":"on_top_of","object":"bread","anchor":"plate"}
{"type":"xy_offset_from","object":"bread","anchor":"plate","dx":0.0,"dy":0.0}
{"type":"align_axis","object":"bread","axis":"horizontal"}
{"type":"in_same_horizontal_line","objects":["plate","coffee_cup"],
 "anchor":"plate"}
{"type":"x_offset_from","object":"coffee_cup","anchor":"plate","dx":0.42}
{"type":"align_axis","object":"coffee_cup","axis":"any"}
{"type":"xy_offset_from","object":"phone","anchor":"plate",
 "dx":-0.48,"dy":-0.12}
{"type":"align_axis","object":"phone","axis":"vertical"}
{"type":"in_same_vertical_line","objects":["phone","milk"],"anchor":"phone"}
{"type":"table_y","object":"milk","y":0.55}
{"type":"align_axis","object":"milk","axis":"vertical"}
\end{lstlisting}

The program exercises most of the vocabulary. The plate anchors the scene
absolutely. The bread is stacked on it and placed concentrically, which is
why \texttt{on\_top\_of} appears alongside a zero offset rather than instead
of one. The cup shares the plate's row, so only its $x$ is free and a
single-axis offset supplies it. The milk shares the phone's column, so only
its $y$ is free and \texttt{table\_y}, not \texttt{table\_xy}, supplies it,
because the two-axis form would claim $x$ a second time and be rejected.
Each of the five objects has $x$, $y$, and $\psi$ written exactly once.

Grounding preserves the thirteen declarations and resolves their eight
parameters in meters (Table~\ref{tab:dsl_example_theta}).

\begin{table}[ht]
\centering
\small
\setlength{\tabcolsep}{3pt}
\begin{tabular}{@{}llrr@{}}
\toprule
Declaration & Field & Extracted & Grounded (m) \\
\midrule
\texttt{table\_xy}(plate)            & \texttt{x}  & $-0.10$ & $-0.063$ \\
                                     & \texttt{y}  & $-0.35$ & $-0.156$ \\
\texttt{xy\_offset\_from}(bread)     & \texttt{dx} & $0.00$  & $0.000$ \\
                                     & \texttt{dy} & $0.00$  & $0.000$ \\
\texttt{x\_offset\_from}(coffee\_cup)& \texttt{dx} & $0.42$  & $0.197$ \\
\texttt{xy\_offset\_from}(phone)     & \texttt{dx} & $-0.48$ & $-0.278$ \\
                                     & \texttt{dy} & $-0.12$ & $+0.001$ \\
\texttt{table\_y}(milk)              & \texttt{y}  & $0.55$  & $0.283$ \\
\bottomrule
\end{tabular}
\caption{Continuous parameters of Listing~\ref{lst:dsl_example} before
and after grounding. The VLM supplies initial values for the layout
render (\S\ref{sec:grounding}). Grounding preserves the bread's zero
offsets and replaces the phone's estimated $y$ offset of $-0.12$ with
a measured $+1$\,mm, placing it in the plate's row.}
\label{tab:dsl_example_theta}
\end{table}

Refinement (Appendix~\ref{app:layout_optimization}) then moves the milk
$1$\,cm toward the user to clear the table margin, by changing the one
number in $\theta$ that no other declaration reads. Every other
parameter is left alone, and in the executed layout the cup's $y$ equals
the plate's $y$ and the milk's $x$ equals the phone's $x$ exactly, as
declared.

\subsection{Corpus Statistics}

Across the 1{,}000 scenes of \S\ref{sec:exp-main} the system wrote
16{,}865 declarations, $16.9$ per program on average (median $16$, range
$8$ to $39$) over $7.45$ objects. Table~\ref{tab:dsl_usage} gives the
breakdown.

\begin{table}[ht]
\centering
\small
\setlength{\tabcolsep}{4pt}
\begin{tabular}{@{}lrr@{}}
\toprule
Relation & Count & Share \\
\midrule
\texttt{align\_axis}                  & 7{,}325 & 43.4\% \\
\texttt{table\_xy}                    & 2{,}124 & 12.6\% \\
\texttt{in\_same\_horizontal\_line}   & 1{,}639 &  9.7\% \\
\texttt{x\_offset\_from}              & 1{,}542 &  9.1\% \\
\texttt{xy\_offset\_from}             & 1{,}534 &  9.1\% \\
\texttt{on\_top\_of}                  &    731  &  4.3\% \\
\texttt{evenly\_spaced\_from\_anchor} &    625  &  3.7\% \\
\texttt{in\_same\_vertical\_line}     &    546  &  3.2\% \\
\texttt{y\_offset\_from}              &    331  &  2.0\% \\
\texttt{table\_y}                     &    233  &  1.4\% \\
\texttt{in\_holder}                   &    125  &  0.7\% \\
\texttt{table\_x}                     &    110  &  0.7\% \\
\bottomrule
\end{tabular}
\caption{Relation usage over the 1{,}000 extracted programs.}
\label{tab:dsl_usage}
\end{table}

Every object receives exactly one orientation declaration unless
\texttt{in\_holder} places it, which writes yaw itself. The two counts close
exactly: $7{,}325$ \texttt{align\_axis} plus $125$ \texttt{in\_holder}
declarations account for all $7{,}450$ objects in the benchmark. This is an
independent check that the single assignment invariant held on every program
the system wrote. This is also why \texttt{align\_axis} accounts for
$43.4\%$ of all declarations, and why its distribution is informative on its
own: $45.5\%$ of objects are \texttt{any}, $26.4\%$ \texttt{vertical},
$24.5\%$ \texttt{horizontal}, and $3.6\%$ \texttt{custom}. That last figure
is small but not negligible: $261$ objects across the benchmark are placed
at an angle the VLM declines to name and perception measures instead.

Structural relations outnumber absolute placements. Shared lines,
even-spacing groups, and offsets account for $36.9\%$ of declarations
against $14.6\%$ for the three \texttt{table\_*} forms, so the typical
object is positioned relative to another object rather than to the
table, which is the behavior the synthesis prompt of
\S\ref{sec:program} asks for.

Because parameter-free relations expose nothing for grounding or refinement
to adjust, they are a direct test of the claim that the program survives the
metric stages. Over the $2{,}185$ shared-line declarations in the executed
layouts, the residual, the spread of the shared coordinate within a declared
line, is exactly zero in every case.

\paragraph{Expressivity.} The relation set is deliberately axis-aligned, and
that is its main limitation. Structure that is neither axis-parallel nor
concentric, such as a diagonal row or a radial layout, has no dedicated
relation and is written as a chain of offsets, which reproduces the
positions but does not record that they form one structure, so refinement is
free to treat its members independently. Off-axis \emph{orientation} is
handled: the $261$ \texttt{custom} declarations above are exactly the
depicted angles that fall outside the axis-aligned set, and perception
measures them instead of the VLM naming them. Naming higher-order
non-axis-aligned structure is left to future work. What the DSL does and
does not determine about the benchmark is a separate question, treated in
Appendix~\ref{app:bias}: a scene's object inventory is fixed before any
program is written for it, and no evaluated system is ever shown a
declaration.

\subsection{The Relaxed Variant Used by the Ablations}
\label{app:dsl_ablation}

The \emph{VLM w/ goal} and \emph{VLM w/o goal} ablations of
\S\ref{sec:exp-main} must state every metric value themselves, since
they have no perception channel to fill $\theta$. Two provisions keep
that comparison fair rather than merely harder. Their prompt supplies
each object's true mesh dimensions, so a spacing can be chosen against
real sizes instead of guessed ones. And \texttt{align\_axis} exposes an
alternative axis value, \texttt{delta}, which takes a numeric
\texttt{delta\_deg} argument and rotates the object by that angle from
its \emph{current} yaw in the observation. This replaces the
\texttt{custom} value, which is unavailable to the ablations: where our
system marks an off-axis orientation for measurement, the ablations
state the angle. The rest of the language, the static checks, and the
evaluator are unchanged, so all three systems produce programs in the
same class and differ only in where the numbers come from.

\section{Metric Grounding from Generated Goals}
\label{app:dof_fill}

Extraction (\S\ref{sec:program}) fixes the skeleton $S$ and leaves
$\theta$ open. This appendix describes how the perception channel closes
$\theta$ from the goal image. Three problems have to be solved in order:
which pixels of the generated image belong to which registered entity
(\S\ref{app:grounding_assoc}), what metric geometry those pixels imply
once the image is given a depth and each mesh a pose
(\S\ref{app:grounding_pose}), and how each open field of each
declaration is computed from that geometry
(\S\ref{app:grounding_fill}).

The governing constraint throughout is that perception is never allowed
to decide the arrangement. It measures quantities; which quantities
matter, and how they compose into poses, is fixed by $S$. A consequence
worth stating early is that a failure of association or registration
degrades a value rather than the structure: a mis-measured spacing
leaves a row a row.

\subsection{Entity--Mask Association}
\label{app:grounding_assoc}

\paragraph{Goal-side segmentation.}
The goal image is segmented by the same tabletop perception stack used
on the real observation, prompted with the names of the registered
inventory, and yields a set of candidate item masks together with a
goal-side table mask. At this point these are regions, not entities.
They carry no identity, and a generated image gives no guarantee that
they correspond one-to-one with the real inventory: the generator
duplicates objects, merges neighboring ones into a single blob,
distorts silhouettes, and occasionally invents an object that was never
on the table.

\paragraph{The layout render.} Association is made tractable by giving the
VLM a second view of the same arrangement whose inventory is authoritative.
The extracted program is evaluated with the VLM's own numeric seeds, and
every reconstructed mesh is drawn top-down at the resulting pose and scale,
together with each object's metric bounding box in the table frame. The
render is therefore approximately faithful to the depicted layout, since it
is the same program, while containing exactly the registered objects, each
already named. It is a bridge from the symbolic program to something the VLM
can compare against pixels.

\paragraph{Assignment.}
A single VLM call receives the layout render, the program, the goal
image with its candidate masks numbered, and the real observation with
its own numbered masks, and returns one goal mask per entity. The
response is validated against the inventory before it is accepted, and
the assignment is written back onto each entity as its reference mask
together with the identifier of the raw mask it came from. That
identifier, not the mask pixels, is what later stages use to test
whether two entities were given the same region.

\paragraph{Many-to-one is allowed, and one-to-many is not.}
The assignment is deliberately not a matching. Several entities may be
assigned the same mask, which is what happens when the generator draws a
stack as one silhouette or merges two adjacent objects; masks that no
entity claims are simply discarded, which is how a hallucinated object
leaves the pipeline without ever reaching the program. What cannot
happen is an entity receiving no mask, since the inventory contract
requires every registered object to be assigned.

Across the 1{,}000 scenes of \S\ref{sec:exp-main} the $7{,}450$ entities
were assigned $7{,}310$ distinct goal masks. Sharing is real but uncommon:
$262$ entities ($3.5\%$) share their mask with at least one other,
concentrated in $110$ scenes ($11.0\%$), and the shared groups are small:
$107$ pairs, $12$ triples, and $3$ groups of four. Sharing is not treated as
a failure; \S\ref{app:grounding_fill} shows how the program supplies what a
shared footprint cannot.

\subsection{Goal-Side Geometry and Pose Candidates}
\label{app:grounding_pose}

\paragraph{Depth, and why it must be rectified.}
The goal image has no measured depth, so a monocular estimate is
computed at the goal image's intrinsics. A monocular estimate is only
approximately metric, and its error is dominated by an unknown scale and
offset rather than by shape. We therefore fit a single affine
correction, $d' = a\,d + b$, defined by the requirement that the
\emph{visible table surface} land on the world table plane $z = 0$.

The fitting region is the set of pixels that are bare table in
\emph{both} images: the goal-side table mask minus every goal-side item
mask, intersected with the real table mask minus every real item mask.
Restricting to the intersection matters, because a pixel that is table
in the generated image but occupied in the real one is not evidence
about the plane. At least $200$ such pixels are required. Under the
camera model each pixel's world height is affine in its depth, so
imposing $z = 0$ over the region gives an overdetermined linear system
in $(a,b)$; it is solved by least squares, then refit once on the
residual inliers, keeping pixels within $3.5$ median absolute deviations
so that a few mis-segmented pixels cannot drag the plane. The corrected
depth is clipped to $[50, 5000]$\,mm, and the residual table height
before and after correction is recorded for inspection.

The appeal of this construction is what it does \emph{not} need. It requires
no correspondence between real and generated objects, no known object scale,
and no assumption that the generator preserved the viewpoint exactly, only
that some bare table is visible in both images. Together with the goal RGB,
the result is a pseudo-RGB-D observation expressed in the real table frame.

\paragraph{Registration.}
Each entity's reconstructed mesh is registered against that
pseudo-RGB-D observation within its reference mask. Because the depth is
only approximately metric and generation can alter apparent size, the
search is over scale as well as pose. The registration returns a
per-object pre-pose in the camera frame, which is transformed into the
world frame.

A pre-pose whose translation disagrees with the image is not trusted:
the registered translation is compared against the world point obtained
by averaging the depth over the entity's reference mask, and if the two
differ by more than $10$\,cm the mask-depth point is used instead. This
catches the case where registration locks onto the wrong depth layer,
which the subsequent orientation search cannot recover from on its own
because it holds translation fixed.

\paragraph{Deciding $\mathrm{SE}(2)$ or $\mathrm{SE}(3)$.} Most tidying
leaves objects upright, and searching the full orientation space for those
objects invites a physically absurd but photometrically plausible answer,
such as a plate scored as if standing on edge. Before the orientation
search, a VLM is therefore shown the paired real and goal views and asked,
per object, whether the depicted current-to-goal transform is a planar
reorientation, $\mathrm{SE}(2)$, or a genuine reorientation out of the
plane, $\mathrm{SE}(3)$. The verdict gates the candidate set rather than the
result, and the default when the verdict is missing or unparseable is
$\mathrm{SE}(3)$, so the default widens the search instead of silently
constraining it.

\paragraph{Candidate set.} Orientation is chosen by render-and-compare over
a discrete set. The full set is the six canonical base orientations, one for
each face of the object's bounding box that can point down, each swept over
$12$ yaws at $30^{\circ}$, plus the registration pre-pose. The set is then
pruned:

\begin{itemize}
\itemsep0pt
\item An $\mathrm{SE}(2)$ object keeps only the single base orientation closest to
its current gravity-stable face, swept over yaw, and \emph{drops} the
pre-pose, since a planar move is precisely the case in which the tracked
3D rotation should not be trusted.
\item An $\mathrm{SE}(3)$ object keeps the whole set, with the pre-pose serving as
the candidate that no discretization can express.
\item A \texttt{horizontal} or \texttt{vertical} declaration in the
program then keeps only candidates whose projected long axis falls
within $30^{\circ}$ of the corresponding table axis. If no candidate
satisfies the constraint the filter is dropped rather than the object,
so an unsatisfiable declaration degrades the search instead of failing
the scene.
\end{itemize}

This is where a discrete argument of $S$ acts on perception: the axis
value chosen by the VLM does not supply a number, it removes candidates.

\paragraph{Scoring.} Each candidate is rendered at the fixed translation and
scored against the goal image inside the reference mask by \[ C =
C_{\mathrm{mask}} + C_{\mathrm{depth}} + 0.2\,C_{\mathrm{color}}, \] lowest
total winning. $C_{\mathrm{mask}} = 1 - \mathrm{IoU}$ between the rendered
silhouette and the reference mask. $C_{\mathrm{depth}}$ is the median
absolute depth difference over their overlap, in millimeters, scaled by
$10^{-3}$ and capped at $1$. $C_{\mathrm{color}}$ compares \emph{spatial
color layout} rather than color: the object's bounding box is divided into a
$2 \times 2$ and a $3 \times 3$ grid, the mean LAB color of each cell is
taken, each signature is centered by subtracting its own mean, and the two
signatures are compared cell-wise; the two grid resolutions are averaged.
Centering is what makes this usable on generated pixels. The generator
shifts an object's overall color and lighting freely, but it preserves which
end of a mug is darker, and that is the part that disambiguates a
$180^{\circ}$ yaw when silhouette and depth cannot.

The winning candidate supplies each entity's goal orientation. Its
rotation is the measured yaw that Appendix~\ref{app:dsl} refers to as
overriding \texttt{align\_axis} in the grounded evaluation, and its
center is the entity's goal-side position.

\subsection{Filling Program Parameters}
\label{app:grounding_fill}

\paragraph{Footprints.} The corrected goal depth is back-projected into
world points, and each entity's points are those falling inside its
reference mask. Masks on generated images bleed onto whatever lies behind
the object, so the points are cut on the far side first: the masked depths
are histogrammed in $1$\,cm bins, bins holding at least $10\%$ of the peak
count are treated as occupied, and everything beyond the first gap of two or
more empty bins past the dominant cluster is discarded as background. The
axis-aligned bounding box of the surviving points gives the entity's
footprint, a center and a range on each table axis. All of these cross into
the DSL frame at this point and once only, so every relation below composes
in DSL coordinates rather than mixing frames.

\paragraph{Concentric groups.} An object resting concentrically on another
is declared as \texttt{on\_top\_of} plus a zero offset, and its footprint is
the less reliable of the two: a slice of bread on a plate occupies few
pixels and sits at a depth barely distinguishable from the plate's. Entities
linked by a zero offset (below $1.1$\,cm) are therefore pooled, and the
whole group adopts the footprint center of whichever member has the largest
reference mask. The declared concentricity is thus realized by construction
rather than measured twice and reconciled.

\paragraph{Per-relation filling.}
The program is then traversed and each open field is written:

\begin{itemize} \itemsep0pt \item \texttt{table\_x}, \texttt{table\_y},
\texttt{table\_xy} take the corresponding component of the entity's
footprint center. \item The offsets take the difference of the two entities'
footprint centers along the relevant axes. An offset the VLM authored as
zero is kept at exactly zero, so concentricity survives as an equality
rather than as a small measured residual. \item
\texttt{evenly\_spaced\_from\_anchor} has its \texttt{mode} set to
\texttt{footprint} and its \texttt{spacing} measured edge-to-edge. Group
members are first deduplicated by reference mask, so a merged silhouette
contributes one entity rather than several, then sorted along the declared
axis; the spacing is the \emph{minimum} gap between consecutive entities.
Taking the minimum rather than the mean matters because the declaration will
re-space the whole group uniformly: the mean would let one loosely drawn
pair inflate the row until it runs off the table, whereas the tightest
observed pair is by construction achievable. A group that collapses to a
single entity falls back to $1$\,cm. \item \texttt{align\_axis} with axis
\texttt{custom} is filled by the orientation chosen in
\S\ref{app:grounding_pose}. The remaining relations (shared lines,
\texttt{on\_top\_of}, \texttt{in\_holder}) expose no continuous field and
are passed through untouched. \end{itemize}

\paragraph{Entities that share a footprint.} If an entity and its anchor
were assigned the same reference mask, their measured centers are identical
and the difference between them is zero, which would collapse the two
objects onto each other. There is nothing to measure in this case, and the
system does not pretend otherwise: the offset instead keeps the value the
VLM authored, converted from the normalized DSL scale to meters against the
table's extent on that axis. This is the concrete mechanism behind the claim
of \S\ref{sec:grounding} that the program, not the registration, separates
entities sharing a mask: the $262$ entities of \S\ref{app:grounding_assoc}
are placed relative to one another by the depicted structure, while their
common footprint still fixes where the group as a whole sits on the table.

\paragraph{Output.}
The result is the same skeleton with $\theta$ replaced by the measured
values $\hat{\theta}$, in meters. It is written out before any feasibility reasoning has
been applied, and it is this unrefined program that
Appendix~\ref{app:layout_optimization} takes as input.

\section{Relation-Preserving Layout Refinement}
\label{app:layout_optimization}

Evaluating the grounded program gives $Q^\ast$, the configuration the
goal image depicts as measured through real geometry. It need not be
physically realizable. Reconstructed meshes differ in size from the
assets they stand for, the monocular depth of
Appendix~\ref{app:dof_fill} is only approximately metric, and the
generator freely draws objects overlapping or half off the table. The
refinement stage removes those defects.

The difficulty is that the obvious formulation is the wrong one. If the
declared relations are turned into penalty terms and minimized against a
collision term, then relations and feasibility compete, and the solver is
free to buy a millimeter of clearance by bending a row, exactly the failure
the arrangement program exists to prevent. Our solver is therefore built on
a different division: the relations that carry no continuous parameter are
made \emph{unbreakable by construction}, and only the parameterized ones are
allowed to absorb the correction. No force in the system can break the
former, because the displacement that would break them is not representable.

\paragraph{The variables are relation groups, not objects.}
The solver does not optimize per-object positions. For each table axis
independently, objects are merged by union--find according to the
program:
\texttt{on\_top\_of} and \texttt{in\_holder} merge their two objects on
\emph{both} axes, so a stack is a single rigid body in the plane;
\texttt{in\_same\_vertical\_line} merges its members on $x$ only, and
\texttt{in\_same\_horizontal\_line} on $y$ only. Each resulting group is
one scalar variable per axis, and every object in it moves by exactly
the same amount along that axis.

This is what makes the refinement relation-preserving. A shared line cannot
bend because its members do not have independent coordinates on the shared
axis; a book cannot float off the plate it rests on because the two share
both coordinates. These are precisely the relations that
Appendix~\ref{app:dsl} lists as exposing no field in $\theta$: there is
nothing for refinement to adjust, and correspondingly no way for it to
interfere. Across the 1{,}000 scenes of \S\ref{sec:exp-main} all $856$
stacked or inserted pairs received bit-identical displacements, and all
$3{,}664$ shared-line member pairs received bit-identical displacements on
their fused axis.

The same fusion has a consequence for collisions. If two objects are
\emph{directly} related by a line or a stack, a separating force between
them along the fused axis would cancel inside their shared variable and
merely waste a step, so that axis is frozen for that pair. The test is a
declaration naming both objects, not transitive membership in the same
group: two rows that happen to share an anchor do not freeze each
other's members.

\paragraph{Four forces.} Everything else is expressed as a force on these
variables. The forces are not all gradients of a single energy, which is
deliberate, since two of them are more naturally written as forces than as
potentials, and it is why the layout is relaxed by explicit stepping rather
than minimized by a quasi-Newton method.

\begin{itemize} \itemsep0pt \item \textbf{Springs.} Every offset relation,
and every consecutive link of an even-spacing group, becomes a spring whose
rest length is the value measured in Appendix~\ref{app:grounding_fill}.
These are the only relations permitted to stretch, and stretching them is
how the configuration makes room. \item \textbf{Collision.} Contacts are
evaluated on two representations at once: the reconstructed mesh at its goal
pose, complete but approximate, and the observed partial point cloud carried
to the same goal pose, sensor-grounded but incomplete. Both are rasterized
to $5$\,mm cells. For a pair, the clearance is a \emph{swept} quantity: bin
both objects by cell row along the perpendicular axis and take the tightest
facing-edge distance over the rows they share. The force is proportional to
how far that clearance falls short of the target, applied along the
separating axis. The swept clearance is monotonic in separation, whereas a
sum of per-cell penetrations is not; monotonicity is what keeps explicit
stepping from settling into a limit cycle under deep overlap. The target is
aimed $1$\,mm beyond the clearance the layout is actually judged on, so that
the residual deficit inherent to a force balance lands inside that margin
and the true clearance still clears. \item \textbf{Table boundary.} A soft
wall acts at a $3$\,cm inset from the table edge, with a \emph{floor} on its
magnitude: an object past the margin feels at least a fixed inward force
however hard its neighbors pull, so internal springs cannot wedge it
permanently off the table. It is not a hard projection. An object is only
ever dragged back \emph{to} the margin line, so a scene that genuinely does
not fit settles into a bounded oscillation around that line rather than
being reported as solved. \item \textbf{Even spacing.} The consecutive
springs already make a row approximately even. A further force makes it
enforced: the group's gaps are measured edge-to-edge, members are ordered by
their \emph{current} positions rather than the declared order, since
relaxation may have reshuffled them, and each gap is pulled toward the
group's current mean gap by an equal and opposite pair of forces, so the row
equalizes without its center drifting. \end{itemize}

\paragraph{Relaxation.} Integration is overdamped, with no mass and no
velocity. Each step evaluates all four forces at the current configuration,
sums each object's force onto the group variables it belongs to, and
displaces every variable by a fixed multiple of that force, clamped to
$2$\,mm per axis. The clamp keeps a deep initial overlap, whose force is
enormous, from teleporting an object across the table, and it makes the
dynamics local: moving one object only changes its neighbor's spring force
at the \emph{next} evaluation, so a disturbance ripples outward one hop per
step and the layout is watched relaxing rather than solved in one shot.

The step budget is a ceiling of $500$, not a fixed cost. The loop exits
the step the layout is clean at the true clearance, which is the only
usable termination test: the balance between springs and contacts jitters
at sub-millimeter amplitude indefinitely, so a small-force criterion
would never fire.

\paragraph{Verdict and outputs.}
The relaxed configuration is then re-checked at the true thresholds with
no solve margin, and is reported as residual if any contact or boundary
violation survives. A second, independent check re-derives the layout
from the written-out program and re-tests it, together with the
blocking predicate the execution planner of
Appendix~\ref{app:dependency} will later use; disagreement marks the
scene degraded rather than aborting it, leaving the decision to the
offline verifier.

Refinement writes the layout in two forms. One is absolute, consumed by
execution. The other re-expresses the relaxed layout as an arrangement
program: the topology is untouched, with every relation, anchor and axis
exactly as extracted, while the metric values are re-measured from the
relaxed poses, with each absolute anchor and each offset taking its achieved
value and each even-spacing group taking its relaxed mean gap. This second
form is what makes the claim of \S\ref{sec:execution} checkable after the
fact: it is the same $S$ with a different $\hat\theta$.

\paragraph{Behavior on the benchmark.}
Refinement is cheap and usually gentle. The median scene relaxes in $14$
steps and the ninetieth percentile in $70$; $13$ of the 1{,}000 scenes
run to the $500$-step ceiling. $970$ scenes pass both checks, and $30$
are marked degraded. Marking is a record, not a filter: every scene is
executed, judged, and reported, so no result in this paper is computed
on a subset selected by the refinement stage. $5{,}068$ of the $7{,}450$ objects ($68.0\%$) move
at all, and those that do move by a median of $15.9$\,mm and a
ninetieth percentile of $82$\,mm.

The division of labour between $S$ and $\theta$ is visible in the same
numbers. Of the $4{,}941$ continuous offset fields in the benchmark,
$60.9\%$ come through refinement unchanged to within $0.1$\,mm and the
median change is zero, but the ninetieth percentile is $31.7$\,mm and the
ninety-ninth is $116$\,mm: the springs do stretch, and stretch a long way
when a scene is crowded. Meanwhile the relations with no parameter to
stretch, every stack and every shared line, are preserved exactly, in every
scene. Feasibility is bought entirely out of $\theta$.
\section{Dependency-Aware Execution Planning}
\label{app:dependency}

A refined layout says where every object ends up, not in what order to put
it there. Order matters because a tabletop is its own workspace: an object
cannot be lifted while something rests on it, and cannot be set down where
something still stands. Some scenes admit no ordering at all without
temporary displacement; two objects that must swap places are the smallest
example. The planner must therefore be able to move an object somewhere that
is neither its start nor its goal.

\subsection{Dependency Graph Construction}

Each object is represented on two substrates at once: the reconstructed
mesh, complete but only as good as the reconstruction, and the observed
partial point cloud, sensor-grounded but incomplete. Both are carried at
the object's current pose and at its goal pose, so every test below can
be asked of either geometry.

We write an edge $(i,j)$ to mean that $i$ cannot be handled until $j$
has been. Edges come in three kinds, produced by five tests.

\paragraph{Departure edges.} $i$ cannot leave where it is.
An object that something rests on cannot depart first, so the current
support graph contributes an edge from the lower object to each object
on it. Independently, an object may be pinned by an \emph{overhang} that
rests on nothing: for each $5$\,mm cell of $i$'s footprint we ask
whether another object occupies the $10$\,cm slab directly above $i$'s
surface there, and a blocker that does so in even one cell prevents $i$
from being lifted straight out. This is what stops the planner from
sliding a keyboard out from under a monitor arm.

\paragraph{Arrival edges.} $i$ cannot be placed yet. Anything currently
standing in the column above $i$'s goal region blocks it, because the
executor brings objects down from above; the test runs over the full column
rather than a fixed slab, so a bottle is not planned into the space beneath
a lampshade. Separately, a goal that is within $4$\,cm of an object that has
not yet moved is refused, on the grounds that placing $i$ there would
consume the access the gripper will need for its neighbor later. Finally, if
$i$'s goal rests on another object, that support must arrive first. This is
the only edge kind that records a positive prerequisite rather than an
obstruction.

\paragraph{Both substrates, then merged.}
Every geometric test is run twice, once on the mesh and once on the
observed cloud, and the two edge sets are merged and deduplicated. The
two disagree in opposite directions and that is the point: a
reconstruction failure invents blockers the real scene does not have,
while the partial cloud misses blockers it never observed. Taking the
union is conservative, and when the mesh proves untrustworthy the
planner can fall back to the cloud alone
(\S\ref{app:dep_fallback}).

One consistency pass runs before the search. Two objects can each appear
to block the other's departure, which is geometrically impossible for a
genuine stack; when the current support graph names one as resting on
the other, the contradicting edge is dropped, and when it names neither,
both are, since the pair is an artifact of overlapping reconstructions.

\paragraph{Relations that the geometry cannot see.}
Insertion is invisible to occupancy reasoning, so two facts are injected
from the program. Each \texttt{in\_holder} declaration becomes a goal
support edge, because the holder must be standing at its goal before
anything is dropped into it. And a holder and its contents are exempted
from each other's goal-occupancy test, in both directions: without the
reverse exemption a pen cup is reported as blocked by the very pens that
can only arrive by being placed inside it, a dependency nothing can
discharge.

\subsection{DFS with Buffer Moves}

The graph is a function of the current arrangement, not a fixed input.
Every move changes what occupies which region, so the search rebuilds it
from scratch at each node; Algorithm~\ref{alg:solver} is stated in those
terms.

\paragraph{Which moves are offered.}
Objects with no outgoing edge are ready and are offered as direct goal
moves. Buffer moves displace an object to a temporary pose; they are what
breaks a cycle when nothing is ready, and they are offered alongside the
direct moves at every node (see below). Two restrictions apply to the
choice of buffered object. A member that is itself blocked from departing
cannot be the one to move. And a buffer move is only offered against a
dependency it can actually discharge: displacing an object never
satisfies an arrival edge, since that edge means another object is
stacked on this one and needs it \emph{at its goal}, and offering it
anyway makes the search shuffle the same object indefinitely while the
object waiting on it never proceeds.

Buffer moves are enumerated after the direct goal moves, so the search
reaches them only by backtracking and prefers plans without detours. They
are nonetheless enumerated from the very first node rather than only once
nothing can move directly. Deferring them is a trap: by the time no
direct move remains, the objects that have already gone to their goals
have taken the free table space with them, and the scene no longer has
room for the detour it needed at the start.

\paragraph{Choosing a buffer pose.} A buffer pose is found by sweeping the
table in $\mathrm{SE}(2)$, in $2$\,cm cells and $90^{\circ}$ yaw steps, for
a placement that clears every other object's current footprint by $4$\,cm
and also clears the goal region the move is meant to release, preferring
poses near the object's current position so the detour stays short. The
chosen pose is then dropped vertically to rest on the table.

\paragraph{Search control.}
Distinct move orders reach identical arrangements, so a plain
depth-first search re-derives the same dead end once per permutation
that reaches it, which is exponential on a scene with a few stacks. The
search therefore memoizes states it has proved hopeless, keyed by the
arrived flags and the object poses rounded to the millimeter. The key
records the depth at which the state failed, because a state that
failed with few moves left may still succeed with more.
The DFS expands nodes up to depth $64$. The whole search is given a $10$\,s wall
clock, on the argument that a scene that does not solve quickly does not
solve at all.

\paragraph{Last resort.} A cycle made purely of departure edges cannot occur
among convex objects; it requires a member that is simultaneously the top
and the bottom of the ring, which happens when a non-convex object's canopy
reads as resting on its neighbor. In that case the spurious block the canopy
imposes on the object directly beneath its apex is released as an edge, the
analysis is re-run normally so the search still decides for itself what the
freed object does, and the resulting step is flagged for manual review
rather than presented as verified.

\begin{algorithm}[ht]
\caption{DFS execution planning }
\label{alg:solver}
\begin{algorithmic}[1]
\REQUIRE current and goal geometry on both substrates
\ENSURE ordered plan of \{goal, buffer\} moves, or failure
\STATE \textbf{Solve}$(state)$
\IF{all objects arrived}
    \RETURN $[\,]$
\ENDIF
\STATE $G \gets \textsc{BuildGraph}(state)$
       \COMMENT{3 edge types, both substrates}
\STATE $R \gets$ objects with no outgoing edge in $G$
\STATE $A \gets [\,\textsc{GoalMove}(o) : o \in R\,]$
       \COMMENT{direct moves first}
\STATE append $[\,\textsc{BufferMove}(b) : b$ free to leave, moving $b$
       discharges a pending edge$\,]$ to $A$
\FORALL{$a \in A$}
    \STATE $plan \gets \textsc{Solve}(\textsc{Apply}(state,a))$
    \IF{$plan \neq$ failure}
        \RETURN $[a] + plan$
    \ENDIF
\ENDFOR
\RETURN failure
\end{algorithmic}
\end{algorithm}

\subsection{Composite Moves, Fallbacks, and Behavior}
\label{app:dep_fallback}

\paragraph{Stacks that travel together.} Treating every object independently
makes the planner disassemble arrangements that need not be disturbed. A
plate of bread whose contents sit on it both before and after tidying would
be unloaded item by item to buffers, the bare plate moved, and the contents
replaced. That is many moves, heavy buffer pressure, and not how a person
moves a plate of food. Such a stack is instead solved as two nested
problems. In the outer problem the base and the children that rest on it in
\emph{both} arrangements collapse into one rigid composite that travels to
the base's goal in a single move, carrying its children at their current
relative poses. In the inner problem, with the base standing at its goal,
the children are shuffled into their own goal poses, buffering across the
whole table if they block each other. Only children present on the base in
both arrangements ride along; one that joins or leaves the stack is planned
normally, and stacks deeper than two levels fall back to flat planning.

\paragraph{Fallback ladder.}
The planner is run as a ladder, each rung tried only if the previous
returned no plan: the full graph from mesh and cloud together; then the
cloud alone, which is the right answer when a reconstruction is bad
enough to invent blockers; then the deadlock release described above;
and finally the same search with the access-clearance rules disabled,
which trades the gripper-access margin for a plan.

\paragraph{On the benchmark.}
Every one of the 1{,}000 scenes of \S\ref{sec:exp-main} yields a plan.
Plans contain $8.07$ moves on average (median $7$, ninetieth percentile
$11$, longest $65$), comprising $7{,}334$ direct goal moves, $600$
buffer moves, and $134$ composite moves. Detours are common but small:
$378$ scenes ($37.8\%$) need at least one buffer move, and those that do
average $1.59$ of them, though one crowded scene needs $57$. Composite
moves fire in $102$ scenes ($10.2\%$). No plan in the benchmark contains
a step produced by the deadlock release, so that rung of the ladder,
which is the only one whose output is not fully verified, never
determined a result we report.

\section{Implementation Details and Prompts}
\label{app:details}

\subsection{Computing Infrastructure}
\label{app:infra}

\paragraph{Hardware and software.}
Experiments run on a workstation with an NVIDIA GeForce RTX
5090 GPU, an Intel Core Ultra 9 285K CPU, 64\,GB of system memory, and
Ubuntu 24.04 LTS. Mesh reconstruction (RecGen) and pose estimation
(RGBTrack) are the exception: rather than running inline they are reached
as inference services, whose worker fleet spans two hosts, this workstation
and a second machine with an NVIDIA RTX Pro 6000. The timings of
\S\ref{app:real_details} are therefore not those of a single-GPU
deployment. The software stack is Python 3.11 with PyTorch
2.8.0+cu128, torchvision 0.23.0+cu128, torchaudio 2.8.0+cu128, Triton
3.4.0, and CUDA runtime 12.8.90.

\paragraph{Simulation.}
Two simulators are used, each matched to the setting it evaluates. The
head-to-head comparison with SG-Bot (\S\ref{sec:exp-sgbot}) runs inside
SG-Bot's own PyBullet 3.2.7 environment, so that both systems are
executed and rendered by the baseline's native pipeline. All remaining
simulated experiments run in RoboTwin~\cite{mu2025robotwin}, built on
SAPIEN~3.0.0b1~\cite{xiang2020sapien}, at commit \texttt{668952b}
(11 February 2026).

\paragraph{Perception components.}
We use the public releases of SAM 3~\cite{sam3}, Depth Anything
3~\cite{depth_anything_3}, RecGen~\cite{recgen},
RGBTrack~\cite{guo2025rgbtrack}, and AnyGrasp~\cite{fang2023anygrasp},
each as distributed by its authors during the experiment window below
and used unmodified: no component was retrained or fine-tuned for this
work. Monocular depth uses the \texttt{DA3METRIC-LARGE} checkpoint, the
variant fine-tuned for metric monocular depth.

\paragraph{Hosted models.}
The system calls hosted models rather than locally trained networks.
All experiments were run between May and July 2026, using each model as
deployed at the time: GPT-5.5 for reasoning and
GPT-Image-2~\cite{openai_chatgpt_images_2_2026} for image generation,
with Gemini 3.1 Pro, Claude Opus 4.8, and Claude Sonnet 5 used only as
judges.

\paragraph{Sampling configuration.}
All calls use each provider's default sampling parameters; we set no
temperature, top-$p$, or seed. GPT calls use medium reasoning effort,
except for latency-sensitive modules, which use low; Claude and Gemini
calls use their default reasoning effort.
Because these models are sampled rather than run deterministically,
repeated runs need not reproduce identical programs. Randomness in our
pipeline therefore originates in provider-side sampling rather than in
any seed we control. To keep comparisons paired, one goal image is
generated per scene and shared across applicable variants
(\S\ref{sec:exp-main}).

\subsection{Scene Parsing and Geometry}
\label{app:scene_parsing}

The scene is parsed once, before any reasoning about arrangement. The stage
must deliver a persistent inventory: every tabletop object as a named entity
carrying a mask, an observed partial point cloud in the table frame, a
complete mesh at metric scale, and a current 6-DoF pose. Everything
downstream refers to these entities, which are the \texttt{object\_id}
values the program is written over, the meshes the layout render draws and
registration aligns, and the two geometric substrates that refinement and
execution planning reason with.

\paragraph{Open-vocabulary segmentation.}
One routine segments a tabletop image into a table mask and a set of
item masks, and it is deliberately limited to that: it performs no
matching, no depth estimation, no reconstruction, and no pose reasoning.
The same routine is applied to the real observation here and to the
generated goal image in Appendix~\ref{app:grounding_assoc}.

A VLM first proposes English segmentation prompts from the image itself,
seeded with the scene's object list and asked for synonyms and more specific
variants, since an open-vocabulary segmenter responds better to ``milk
carton'' than to ``container''. The proposals are merged with the seed and
filtered against a stop list that removes both uselessly generic nouns and
the parts of the scene that are not tabletop objects: table, desk,
background, shadow, robot, gripper, hand. At most $32$ prompts survive, and
the generic prompt \texttt{object} is appended afterwards, so the catch-all
enters exactly once, under our control, rather than crowding out specific
prompts during expansion. SAM 3~\cite{sam3} then segments the image against
that vocabulary.

Three cleanup passes follow, in order. An over-segmentation merge shows the
labeled overlay to a VLM and asks which instance ids belong to one physical
object, which repairs the common failure of a mug and its handle, or a box
and its lid, arriving as separate instances. An overlap pass then merges
pairs whose masks coincide by at least $70\%$ of the smaller mask, iterating
until no such pair remains, which removes duplicates left by two prompts
naming the same thing. Finally a VLM filter drops instances clearly not on
the tabletop.

\paragraph{Observed geometry.} The calibrated depth map is back-projected
with the camera intrinsics and extrinsics into the world frame, and each
entity keeps the points falling inside its mask. This partial cloud is what
the object was actually seen to be. It is incomplete, since a mug is
observed from one side only, but it is not a guess, which is why the
collision test of Appendix~\ref{app:layout_optimization} and the dependency
tests of Appendix~\ref{app:dependency} consult it alongside the
reconstruction rather than trusting either alone.

\paragraph{Completion.}
Each entity's masked crop and partial cloud are completed by
RecGen~\cite{recgen} into a closed mesh, returned already at metric
scale together with the object's current 6-DoF pose in the world frame.
Meshes are simplified to at most $12{,}000$ faces, which bounds the cost
of the render-and-compare search of
Appendix~\ref{app:grounding_pose} and of the per-object rasterization
that refinement and planning perform at every step. No CAD model,
category prior, or object-specific training is used at any point: the
mesh a downstream stage manipulates is reconstructed from the single
observation of that scene.

\paragraph{Segmentation on the simulated benchmark.}
On the 1{,}000 simulated scenes of \S\ref{sec:exp-main} the item masks
for the \emph{messy observation} are read from the simulator's instance
buffer instead of being predicted, and the pipeline continues unchanged
from that point. This fixes one inventory for our system and for every
ablation and the reference, so a difference between two rows of
Table~\ref{tab:pairwise} cannot be an artifact of one run happening to
segment the scene differently. The generated goal image has no ground
truth by construction and is therefore always segmented by the predicted
path described above, in every experiment; the real-robot trials of
\S\ref{sec:exp-real} use the predicted path on both sides.

\subsection{Robot Execution and Repair}
\label{app:execution}

The program specifies target poses, and because it survives execution it also
specifies what to check afterwards. One procedure runs on the benchmark and on
the robot alike: the planner supplies the order, the program supplies what each
step must achieve, and after the last placement the arrangement is graded
against a fresh observation and repaired.

\paragraph{What drives a move.}
Three inputs are used for exactly one thing each. The planner of
Appendix~\ref{app:dependency} supplies the order, buffer detours
included, so the executor never derives an order of its own. The motion
is the goal transform of the object's \emph{observed partial cloud}
rather than of its mesh, since the cloud is the physical thing being
moved. The route is decided by the $\mathrm{SE}(2)$/$\mathrm{SE}(3)$ verdict of
\S\ref{app:grounding_pose} together with the program's
\texttt{in\_holder} declarations.

\paragraph{Execution branches.} Each step is routed by a fixed priority.
\emph{Insertion} comes first: if the program declares the object
\texttt{in\_holder} something, the step goes to a dedicated skill, and this
outranks the $\mathrm{SE}(2)$/$\mathrm{SE}(3)$ label because placing an item
into a container is a different motion rather than a harder rotation: stand
it upright, line it up over the opening, lower it in. Insertion needs the
opening's rim height and center, which can only be measured where the holder
actually is; a holder that is itself a plan step is therefore measured
immediately after it is placed, and that measurement is cached rather than
refreshed, since re-measuring once an item is in would read the item
protruding from the opening as the rim. Every remaining step is planar and
is executed directly by top-down transport, translating the object and
turning it by the declared yaw. In practice this covers all of them: the
$\mathrm{SE}(3)$ verdict is rare and almost always lands on an object the
program also declares \texttt{in\_holder}, so the non-planar cases are
precisely the ones insertion already handles.

\paragraph{Grasping.}
On the robot, AnyGrasp~\cite{fang2023anygrasp} is run in its ordinary
6-DoF mode, but only its \emph{position} is kept: a strict top-down
orientation is synthesized around it whose yaw is chosen geometrically so
the fingers straddle the object's point cloud. Candidates are ranked by
AnyGrasp's own score together with top-down alignment and proximity to
the object center, and filtered for gripper--scene collision. The
planar goal transform is then composed onto the selected grasp, so the
release height is the grasp height plus the object's vertical
displacement, never below the grasp height. Placement is open loop: nothing is re-perceived between the pick
and the release.

\paragraph{Re-perception and grading.} After the last placement the scene is
re-perceived and the program is re-evaluated against what is observed, never
against commanded poses. The scene is re-observed with the same camera and
segmenter used everywhere else, and masks are bound to objects by where each
was released. Object positions and orientations are read from the observed
masked depth exactly as in any other perception stage, with orientation
taken from the min-area 2D box's long edge.

Four relation families are graded: a shared horizontal line by the
spread of its members' centers along $y$, a shared vertical line by the
spread along $x$, \texttt{align\_axis} by the angle between the object's
long edge and the target axis, and \texttt{evenly\_spaced\_from\_anchor}
by the non-uniformity of its consecutive gaps. Two exclusions apply.
Objects stacked on another are not graded, since their placement is
dictated by their base and their masks are usually occluded. Objects
whose min-area box is nearly square (aspect ratio below $1.15$) are not
graded for orientation, because their long axis is not meaningful.

\paragraph{Correction.} Corrections are not capped by a budget: asking for a
line means the whole line should line up, so every offending object is
corrected. A member more than $5$\,mm off its anchor's line is nudged back
onto it, and an orientation error above $5^{\circ}$ is corrected in place. A
correction is discarded if the observed point clouds say it would \emph{newly}
overlap a neighbor. Objects already touching after placement are not the
correction's doing, so only a newly introduced overlap vetoes a move.

A correction is a nudge rather than a re-place, so the nudges can also collide
with one another and are topologically sorted: none may cross a neighbor that
has not yet moved away, or land where one is about to arrive. Two exemptions
keep that test honest rather than merely conservative. A pair is never
rejected for its starting configuration, which the executor demonstrably
achieved, only for becoming worse than it; and a neighbor the move recedes
from cannot become a problem.

\paragraph{Effect on the benchmark.}
We assess repair by comparing flagged constraints before and after
correction across all $1{,}000$ simulated scenes. Repair thresholds are
lower than those used to flag violations. Repair is triggered in
$904$ scenes ($90.4\%$), with $2{,}411$ object adjustments in total
($2.67$ per triggered scene). The number of flagged constraints falls
from $1{,}047$ to $421$ ($59.8\%$ fewer), and the share of scenes with
no flags rises from $34.3\%$ to $66.7\%$. Of the $657$ initially flagged
scenes, $502$ ($76.4\%$) have fewer flags, $153$ have the same number,
and $2$ have more. Two initially unflagged scenes acquire one flag each.

\subsection{Prompts and Key Parameters}

\paragraph{Free parameters.}
The pipeline exposes few constants of its own, since its reasoning
components are prompted rather than trained and its metric components
are third-party models used at their defaults. The ones that matter for
reproducing our results are the following:
all imaging, both observed and rendered, runs at $1280 \times 720$;
render-and-compare searches the six canonical orientations at a
$30^{\circ}$ angular resolution; layout refinement targets a $2$\,cm
minimum clearance and keeps the layout $3$\,cm inside the table edge;
and the post-execution repair stage corrects a member more than $5$\,mm
off its declared line, or more than $5^{\circ}$ off its declared axis
(Appendix~\ref{app:execution}).

The clearance is defined on the whole configuration rather than
pairwise in isolation: with every object placed at its target pose, we
ask that the closest-point distance between any two objects be at least
$2$\,cm, evaluated on both the reconstructed meshes and the observed
point clouds so that neither representation alone decides feasibility.
Because refinement is iterative and adjusts $\theta$ while holding the
declared relations fixed, this clearance is a best-effort objective
rather than a hard constraint: the solver drives the configuration
toward it but does not certify it, and a returned layout may leave some
pair below the target.

Scale and pose search is not ours to
parameterize: we delegate it to RGBTrack~\cite{guo2025rgbtrack} and
adopt its published defaults without modification, so no search range
is set on our side. None of the values above was tuned: we ran no
hyperparameter search, and each was fixed before the evaluations
reported in this paper.

\paragraph{Prompts.}
The prompts the system issues are reproduced verbatim below, one listing each,
covering goal generation, arrangement-program synthesis, metric grounding,
scene parsing, dependency analysis, and the pairwise judging protocol. Braces
mark the fields substituted at call time.

\begin{lstlisting}[
    style=promptblock,
    caption={Organization-plan prompt (Stage~1, \S\ref{sec:goalgen}).},
    label={prompt:organization-plan}
]
You are a careful table-arrangement planner. The image shows a messy table with several items on it. Your job is to write a concrete plan for rearranging the items so the table matches what the user is likely about to do.

USER'S STATED DIRECTION (may be "(not specified)"):
{user_intent}

REFERENCE STYLE (optional, may be "(none provided)"):
{reference_style_summary}

Step A -- Determine the WORKING INTENT (one short sentence):
- If the user's stated direction is concrete and actionable (e.g. "dining setup", "free up workspace", "meeting setup", "ready to read"), restate it as the working intent and move on.
- Otherwise (stated direction is "(not specified)" or too vague like "tidy up" / "organize this"), OBSERVE the scene and INFER a meaningful working intent:
  * Look at which item types are actually present on the table and ask: what activity do these items collectively suggest the user is about to do RIGHT NOW?
  * Examples of plausible inferences:
    - plates / bowls / cutlery / cups + food items present -> "single-person dining; the user is about to eat at this table".
    - laptop / notebook / pens / papers present -> "workspace / note-taking; the user is about to work or take notes at this table".
    - books / reading lamp / mug present -> "reading nook; the user is about to read at this table".
    - mostly drinkware (bottles / cans / glasses) and snacks -> "casual drinks; the user is about to have a drink at this table".
    - mixed clutter with no dominant activity signal -> "general tidy: group same-class items, no special zoning, just clean and aligned".
  * Pick the SINGLE most plausible intent given the dominant items; do not list multiple options. Do NOT default to dining unless dining items are actually present.
- If the user's stated direction is concrete but the scene clearly cannot support it (e.g. user says "dining setup" but the table only has a laptop and no dining items), still follow the user's stated direction -- the user's direction always wins over what the scene suggests.

Step B -- Plan the layout based on the working intent:
1. Identify every visible item type on the table.
2. Decide each item's target position based on the working intent. Examples to ground your reasoning:
   * "free up workspace" / "clear desk" -> push items toward the BACK and SIDES of the table; leave the FRONT-CENTER clear.
   * "single-person dining" / "ready to eat" -> plate or bowl roughly center-front (toward the diner); fork left of the plate; knife right of the plate (blade facing the plate); spoon right of the knife; drinkware (cup / glass / can / bottle / pitcher) at the upper-right; condiments / boxes / accessories grouped to the upper or side area, not in the eating zone; nothing on top of the plate.
   * "meeting setup" / "ready to take notes" -> laptop or notebook front-center; pens and small items at one side; cables / chargers grouped away.
   * "reading nook" -> book front-center, mug at upper-right, other items pushed to the sides.
   * "general tidy" -> group same-class items, align edges with the table, no special zoning.
3. General common-sense rules:
   - Items should sit horizontal/vertical relative to the table edges; no arbitrary tilt.
   - Plausible physics: items rest on the table; no unnatural stacking (books/boxes are fine to stack flat).
   - Don't place items on top of plates or bowls when the user is about to use them.
   - Duplicates of the same item type can sit next to each other if no obvious single-slot exists.

The working intent is the HIGHEST priority -- if a common-sense rule conflicts with the working intent, follow the intent.

Output format (exactly these two labeled sections, no extra prose before or after):
[WORKING_INTENT]
<one short sentence stating the working intent. If you inferred it from the scene, briefly note the items that drove the inference, e.g. "Inferred dining setup (plate + fork + cup present)." If the user stated it, just restate it.>

[PLAN]
<3-5 sentences in plain English describing the goal layout. Mention each visible item type and its target position. Describe orientation only when it actually matters, and AVOID the bare words "horizontal" / "vertical" -- they are ambiguous to the downstream image editor (horizontal in the image frame? parallel to which table edge?) and tend to flip elongated items like cutlery into the wrong pose. When orientation does not matter, just give the position and let the editor place the item naturally. When it does matter, anchor it to something concrete instead, e.g. "handle toward the diner", "long axis pointing away from the diner", "spine parallel to the left table edge". If you nonetheless use "horizontal" or "vertical", you MUST qualify it with the reference frame and the axis (relative to what, and along which direction). Do not include item counts, editing-process commentary, or numbered steps -- just the spatial plan.>

\end{lstlisting}

Braces in the listings below mark values substituted at call time: the
user's instruction, the object inventory, the mask ids offered for
assignment, and so on.

\begin{lstlisting}[
    style=promptblock,
    caption={Goal-image editing prompt (Stage~1, \S\ref{sec:goalgen}). Filled with the plan produced by Listing~\ref{prompt:organization-plan}.},
    label={prompt:image-editing}
]
Edit the image to produce this goal arrangement on the same table:

{plan}

Constraints:
- Same number of objects -- do not add or remove anything.
- Same camera viewpoint, same lighting, same table.
- Items rest flat on the table (gravity) and align horizontal/vertical with the table edges.
\end{lstlisting}

\begin{lstlisting}[
    style=promptblock,
    caption={Direct-tidy prompt, the \emph{w/o Plan} arm of the ablation in \S\ref{sec:exp-plan}. It carries the same intent-inference list, per-intent positioning examples and commonsense rules as Listing~\ref{prompt:organization-plan}, so the only variable under test is where the reasoning happens.},
    label={prompt:direct-tidy}
]
Edit this image of a messy table so the SAME table becomes a tidy, purposeful
arrangement -- how it should look right before the user does what they are about to
do here. Keep it photorealistic and keep every object already on the table.

THE USER'S STATED DIRECTION (may be "(not specified)"):
{user_direction}

First decide the WORKING INTENT for this table:
- If the direction is concrete (e.g. "dining", "free up workspace", "meeting setup",
  "ready to read"), use it directly.
- If it is missing or vague ("tidy up", "(not specified)"), infer the single most
  plausible activity from the items actually present: plates/bowls/cutlery/cups + food
  -> single-person dining; laptop/notebook/pens/papers -> workspace / note-taking;
  books/lamp/mug -> reading; mostly drinkware + snacks -> casual drinks; mixed clutter
  with no dominant signal -> just group and align, no special zoning. Do NOT default to
  dining unless dining items are actually present.

Then arrange every item to serve that intent:
- "free up workspace" -> push items to the BACK and SIDES; leave the FRONT-CENTER clear.
- "single-person dining / ready to eat" -> plate or bowl center-front toward the diner;
  fork left of the plate; knife right (blade toward the plate); spoon right of the knife;
  drinkware upper-right; condiments / boxes / accessories grouped to the upper or side
  area, never in the eating zone; nothing on top of the plate.
- "meeting / note-taking" -> laptop or notebook front-center; pens and small items to one
  side; cables / chargers grouped away.
- "reading" -> book front-center, mug upper-right, everything else to the sides.
- "general tidy" -> group same-class items and align them to the table edges.

Common-sense rules:
- Every item rests flat on the table under gravity; no floating, no arbitrary tilt, no
  unnatural stacking (flat books/boxes may stack).
- Orient elongated items by a concrete reference (cutlery handle toward the diner, book
  spine parallel to a table edge), not at random angles.
- Put duplicates of the same item type side by side.
The working intent has the highest priority: if a common-sense rule conflicts with it,
follow the intent.

Hard constraints (must hold):
- Exactly the same objects as the input -- do not add, remove, or substitute anything.
- Same camera viewpoint, same lighting, same table surface and background.
- Items sit flat and align to the table edges.
\end{lstlisting}

\begin{lstlisting}[
    style=promptblock,
    caption={Arrangement-program synthesis prompt (Stage~2, \S\ref{sec:program}). The grammar it teaches is the language of Appendix~\ref{app:dsl}.},
    label={prompt:dsl}
]
# VLM Layout Constraint Guide

Your task: from an image of a tidied goal tabletop, infer a set of executable
layout constraints (a DSL) describing where each object should be placed on the
table and with what orientation.

This is not an annotation task. Every geometric relation must be bound to an
`object_id` from the input object list.

## Inputs

1. **Current scene image**: the real messy table. Every object to be arranged
   carries a segmentation mask and a numeric label.
2. **Goal image**: the tidied table. **No segmentation, no numeric labels.** This
   is the geometric target you must parse.
3. **Object dictionary**: the key is the numeric label in the current scene image,
   the value is the `object_id` you must use when writing constraints. For example:

```json
{
  "1": "dinner_plate",
  "2": "fork",
  "3": "knife",
  "4": "cup"
}
```

The numeric labels serve only to locate objects in the current scene image.
**Only `object_id` values may appear in the output.**

The object dictionary is the authoritative list: every object in it must be fully
defined in the output, and you may not invent objects outside it. Anything visible
in the goal image but absent from the dictionary (background, tablecloth,
decorations) is ignored.

If an object in the dictionary is not clearly visible or is occluded in the goal
image, you must still emit constraints for it -- infer a reasonable position from
the structure already present in the image and from commonsense about the scene.

## Coordinate frame and orientation

The image is an oblique top-down view from a person seated at the table, looking
away from themselves: the long edge of the table is parallel to the top and bottom
edges of the image, and moving up the image corresponds to moving away from the
viewer.

In this view the table-normalized coordinate frame is:

- `x`: positive to the right, negative to the left. The table centre is `0`, and
  the left and right edges are near `-1` / `1`.
- `y`: **positive away from the viewer (up in the image)**, negative toward the
  viewer (down in the image). The table centre is `0`.
- `yaw`: rotation about the table normal (perpendicular to the table, opposite
  gravity). This is the object's only orientation degree of freedom.

Coordinates are table-normalized quantities, not physical lengths. You do not need
millimetre precision and you do not need to estimate specific angles -- the goal is
to build stable, executable, structurally correct geometric relations.

Orientation may only be defined through `align_axis`, whose values are:

- `"vertical"`: the object's principal axis is aligned with the **y** axis
  (pointing away from / toward the viewer).
- `"horizontal"`: the object's principal axis is aligned with the **x** axis
  (left-right).
- `"custom"`: a clearly visible oblique placement, aligned with neither the x nor
  the y axis. The specific angle is filled in by downstream pose estimation.
- `"any"`: orientation is meaningless or unimportant (rotationally symmetric
  objects such as plates, bowls, cups).

## Output format

Output a single JSON object. Do not output any explanatory text, Markdown, or code
fences. The top level contains only `constraints`:

```json
{
  "constraints": [
    {"type": "table_xy", "object": "dinner_plate", "x": 0.0, "y": 0.0},
    {"type": "align_axis", "object": "dinner_plate", "axis": "any"}
  ]
}
```

## Three hard rules

The DSL is parsed in order from top to bottom. Each constraint **writes** certain
fields, and some also **read** an anchor's fields.

**Rule 1 -- Completeness.** For every object in the dictionary, all three fields
`x`, `y` and `yaw` must be written.

**Rule 2 -- Single assignment.** Each field may be written **exactly once**.
Writing the same field twice immediately triggers an over-define error and the
whole DSL fails.

**Rule 3 -- Dependency order.** An anchor field that a constraint reads must
already have been written before it.

Before emitting, self-check object by object: how many times is x written? y? yaw?
Each must be exactly 1.

## Placement levels

Objects belong to different placement levels: those resting directly on the table
are one level, and those stacked on another object (`on_top_of`) or inserted into a
holder (`in_holder`) are another.

`evenly_spaced_from_anchor` **may only act on objects at the same level**. Bread
resting on a plate cannot participate in the same even-space group as the cutlery
and plates on the table.

`in_same_vertical_line` and `in_same_horizontal_line` carry no such restriction and
may be used across levels.

## Constraint reference

Only the types and field names below are permitted. Each is annotated with the
fields it reads and writes.

### table_x / table_y / table_xy

Absolute placement anchored to the table, independent of any other object.

```json
{"type": "table_x",  "object": "cup", "x": 0.3}
{"type": "table_y",  "object": "cup", "y": 0.2}
{"type": "table_xy", "object": "plate", "x": -0.2, "y": 0.1}
```

- Writes: `table_x` -> `object.x`; `table_y` -> `object.y`; `table_xy` ->
  `object.x` and `object.y`.
- Reads: nothing.

Use for reference objects, or when one axis cannot be characterised by relations to
other objects and can only be read off as an absolute position.

### align_axis

```json
{"type": "align_axis", "object": "fork", "axis": "vertical"}
```

- Writes: `object.yaw`.
- Reads: nothing.

### in_same_vertical_line

Make several objects share one `x` (same column, centres vertically aligned).

```json
{"type": "in_same_vertical_line", "objects": ["monitor", "keyboard"], "anchor": "monitor"}
```

- Writes: `x` of every object in `objects` except `anchor`.
- Reads: `anchor.x`.
- `anchor` must be inside `objects`. May cross levels.

### in_same_horizontal_line

Make several objects share one `y` (same row, centres horizontally aligned).

```json
{"type": "in_same_horizontal_line", "objects": ["keyboard", "mouse"], "anchor": "keyboard"}
```

- Writes: `y` of every object in `objects` except `anchor`.
- Reads: `anchor.y`.
- `anchor` must be inside `objects`. May cross levels.

### evenly_spaced_from_anchor

Arrange several objects **at the same level** at equal spacing along a single axis.

```json
{
  "type": "evenly_spaced_from_anchor",
  "objects": ["fork", "plate", "knife"],
  "anchor": "plate",
  "axis": "x",
  "mode": "footprint",
  "order": ["fork", "plate", "knife"],
  "spacing": 0.03
}
```

- Writes: the coordinate along `axis` of every object in `objects` except `anchor`.
- Reads: the `anchor`'s coordinate along `axis`.
- `axis`: `"x"` or `"y"`.
- `mode`: `"obj_center"` for centre-to-centre spacing, `"footprint"` for outline
  edge-to-edge spacing (better for avoiding collisions, and the default choice).
- `order`: the objects in increasing order along that axis.
- `spacing`: the spacing in table-normalized units.
- Defines one axis only; the other axis is usually supplied by a same-line
  constraint or by `table_x` / `table_y`.

Strategy: first pin down, on that axis, the most meaningful reference object in the
group (usually the scene's reference object, or the one adjacent to it) using other
constraints, then expand the whole group from it as anchor.

### x_offset_from / y_offset_from / xy_offset_from

Single-axis or two-axis relative offsets.

```json
{"type": "x_offset_from",  "object": "knife", "anchor": "plate", "dx": 0.25}
{"type": "y_offset_from",  "object": "cup",   "anchor": "plate", "dy": 0.2}
{"type": "xy_offset_from", "object": "cup",   "anchor": "plate", "dx": 0.25, "dy": 0.2}
```

Semantics: `object.x = anchor.x + dx`, `object.y = anchor.y + dy`.
`dx > 0` means the object is to the right of the anchor; `dy > 0` means the object
is on the side further from the viewer.

- Writes: the corresponding `object.x` and/or `object.y`.
- Reads: the corresponding `anchor.x` and/or `anchor.y`.

When only one axis needs defining, use the single-axis form; do not casually use
`xy_offset_from` and write the other axis as well -- that will collide with a
same-line constraint and trigger an over-define.

### on_top_of

A plain stacking/support relation: `object` lies flat on top of `anchor`. A bowl on
a plate, a spoon in a bowl, bread in a bread basket all express their vertical
relation this way.

```json
{"type": "on_top_of", "object": "bread", "anchor": "bread_basket"}
```

- Writes: **no fields**.
- Reads: nothing.

`on_top_of` **only declares the level relation; it does not define `x` / `y` /
`yaw`**. Those three fields must still be written by other constraints. For
concentric stacking, use `xy_offset_from` with `dx: 0, dy: 0`.

### in_holder

An elongated object placed **standing upright** into a holder that can maintain
that pose (a pen in a pen cup, a spoon in a mug). This is not a general
"object inside a container" relation -- an object lying flat as usual uses
`on_top_of`.

```json
{"type": "in_holder", "object": "pen", "holder": "pen_holder"}
```

- Writes: `object.x`, `object.y`, `object.yaw` (**all three at once**).
- Reads: `holder.x`, `holder.y`.

An object using `in_holder` therefore **does not need and is not allowed** to be
defined by any other constraint, including `align_axis`.

## Generation procedure

1. **Anchor the reference.** Find one or two salient, reliably positioned large
   objects in the goal image (plate, keyboard, tray, cutting board) and give them
   absolute positions with `table_xy`.
2. **Expand from near to far.** Around the reference objects, define the objects
   that have a clear geometric relation to them one by one; then use those
   newly defined objects as anchors and keep expanding outward. Follow the
   priority below when choosing constraints.
3. **Fill in orientation.** Except for `in_holder` objects, add one `align_axis`
   for every object. Use `"any"` when uncertain or rotationally symmetric.
4. **Self-check.** Confirm object by object that x / y / yaw are each written
   exactly once, and that every anchor field read has been written before it is
   read.

### Constraint selection priority

- If several objects' centres are clearly aligned vertically in the image ->
  `in_same_vertical_line` to define the shared `x`.
- If several objects' centres clearly form a left-right row ->
  `in_same_horizontal_line` to define the shared `y`.
- On top of a shared line, if the spacing in that row/column is clearly
  approximately uniform -> `evenly_spaced_from_anchor` for the other axis. If the
  spacing is not uniform, define the other axis one object at a time with
  `x_offset_from` / `y_offset_from`.
- When two objects have an independent two-dimensional relative position, use
  `xy_offset_from`.
- For an object with no reliable geometric relation to anything in the image, use
  `table_xy` to define its absolute position in the goal image directly.
- Express stacking with `on_top_of` to declare the level, then add the offset and
  `align_axis`; express upright insertion with `in_holder`.

Never write a row of clearly collinear objects as a chain of `xy_offset_from` --
that discards the "same row" and "evenly spaced" structural priors, and the error
accumulates along the chain.

Relations must be useful for execution and supported either by the goal image or by
solid commonsense. Do not pile on relations for the sake of structural complexity.

[Two worked examples follow in the prompt: a same-line-plus-even-spacing place
setting, and a desk scene exercising cross-level stacking, insertion, and
single-axis constraints. Appendix B walks through an equivalent program.]

Now infer layout constraints using TWO attached images.

Image 1 is the real current scene segmentation. It labels the REAL input objects
with numeric ids. Use it to establish which object_id each number refers to and
what each real object looks like. Do not copy the current scene's messy positions
as the target layout.

Image 2 is a tidy-scene reference image without segmentation labels. Use it as the
target arrangement style and layout prior. It may miss some real objects, merge
multiple real objects into one visible object, or contain extra objects that are
not in the real inventory. The output must always arrange the REAL objects from
Image 1 / the map below.

Important reasoning rules:
- If the tidy reference has one object but the real scene has multiple similar
  objects, arrange all real similar objects as an analogous group, preferably using
  same-line or evenly-spaced relations.
- If the tidy reference has extra objects not present in the real inventory, ignore
  those extra objects.
- If the tidy reference is missing a real object, infer a reasonable position from
  similar objects and common table layout.
- Always output constraints for object_id values, never numeric ids.
- Prefer structure priors such as in_same_horizontal_line, in_same_vertical_line,
  evenly_spaced_from_anchor, on_top_of, and in_holder only for upright insertion
  into a holder when visible or inferable.

Numeric-id to object_id map for the real current scene:
{object_id_map}

Return only the final JSON object with the top-level key constraints.
\end{lstlisting}

\begin{lstlisting}[
    style=promptblock,
    caption={Reference-mask assignment prompt (Appendix~\ref{app:grounding_assoc}).},
    label={prompt:mask-assignment}
]
You will receive two images.

Image 1 is a planned top-down tabletop layout. The object labels in Image 1 are
real object ids. Use the layout image together with the DSL constraints below to
understand each planned object's relative position, grouping, stacking, and
orientation.

Image 2 is the goal/reference image segmentation. Its visible masks are labeled
with numeric ids. These numeric ids are only reference mask labels for this task.

Task: assign every object id from Image 1 to one numeric goal mask id from Image 2.
Multiple objects may point to the same numeric goal mask because the goal image can
miss objects or merge several planned objects into one visible region.

If Image 2 contains more masks than needed, do not overthink every extra object. Do
reasonable thinking, but do not overthink. Choose the most reasonable corresponding
masks for the listed Image 1 objects so the overall tabletop layout matches as well
as possible. Unused Image 2 masks are allowed.

Return only a JSON object mapping each object id to one numeric mask id string. Do
not include Markdown, code fences, explanations, confidence scores, or extra keys.

Object ids to assign:
{object_ids}

Allowed numeric goal mask ids:
{goal_mask_labels}

DSL constraints for Image 1:
{layout_dsl}

Output schema example:
{
  "cup_1": "3",
  "plate_1": "1"
}
\end{lstlisting}

\begin{lstlisting}[
    style=promptblock,
    caption={SE(2)/SE(3) classification prompt (Appendix~\ref{app:grounding_pose}). The verdict gates each object's pose-candidate set; an object with no recoverable label defaults to SE(3).},
    label={prompt:se3}
]
You are given a before-and-after image pair of the same tabletop scene. Objects are
marked with matching labels across the two images. A label is either a plain number
(e.g. 3) marking a single object, or a number followed by a letter (e.g. 1A, 1B)
used when several distinct physical items in the LEFT image all correspond to the
SAME single labeled region (label 1) in the right image. Each lettered label
(1A, 1B, ...) is a SEPARATE physical object and MUST be classified on its own.
Classify each label's transformation from the left image to the right image as
either SE2 or SE3. Definitions:
- SE2: The object only changes tabletop translation and yaw, including possible
  height changes caused by stacking or support changes. The object keeps the same
  gravity-consistent orientation.
- SE3: The object undergoes a true 3D pose change, such as tilting, rolling,
  pitching, flipping, lying down, standing up, being inserted into a container,
  leaning against another object, or changing support mode.
The left image is a real photographic capture of a STABLE, current tabletop scene:
every object in it is at rest in a gravity-stable pose. The right image is its
organization/target result. Use the table as the plane anchor to decide whether an
SE3 change actually happened or not. Note that the camera view is not necessarily
level or top-down: the camera may be tilted, so an object that looks tilted in the
image may not actually be tilted relative to the table plane. Because the left scene
is physically stable, an object that appears tilted there is almost certainly just
standing upright under a tilted camera, not truly leaning.
Important:
- The right image may contain hallucinated appearance or shape changes.
- Do not classify an object as SE3 only because its texture, color, label, category
  detail, handle, or visual appearance changed.
- If the physical pose is still upright/on-table and only position/yaw changed,
  classify it as SE2.
- When several lettered labels share a base number (1A, 1B, ...), judge each
  lettered item independently against that same right-image region; they can receive
  different verdicts.
- Only SE3 objects require reasons.
- SE2 objects must not have reasons.
- Every label must appear exactly once, either in "SE2" or in "SE3", written exactly
  as drawn (keep any letter suffix).
Return only valid JSON. Do not include markdown, comments, explanations, or extra
text. Use exactly this schema:
{ "SE2": ["label"], "SE3": [ { "id": "label", "reason": "brief reason" } ] }
\end{lstlisting}

\begin{lstlisting}[
    style=promptblock,
    caption={Over-segmentation merge prompt (Appendix~\ref{app:scene_parsing}).},
    label={prompt:mask-merge}
]
You are given one segmentation visualization image of the current desk scene.

Each visible instance already has a text label drawn on the image.
Your task is ONLY to decide whether some instance masks should be merged because
they are over-segmented parts of the same real object.

Critical decision rule:
- Do NOT merge based on name similarity, text similarity, or id naming patterns.
- Merge ONLY when you can visually confirm they are actually one physical object
  split into multiple mask parts.
- Also merge when multiple segmented parts together form one macro-level
  carried/attached object set that should be treated as a single object in
  manipulation, for example keys attached to a wallet or keychain attached to
  another item.
- If they are separate physical objects (even with same/similar names), do NOT
  merge.
- A mask must point to a single movable item, e.g. if multiple building block
  stacking on together, you should not merge them into one, unless two masks are
  covering the same building block.

You must follow these rules strictly:
1. If no merge is needed, output exactly:
[]
2. If merges are needed, output ONLY a Python-style list of lists of instance ids,
   for example:
[['tissue_box_1', 'tissue_box_2'], ['id_1', 'id_2', 'id_3']]
3. Each inner list means these ids should be merged into one object.
4. Do not output explanations.
5. Do not output markdown code fences.
6. Only use ids from the candidate list below.
7. Do not create singleton groups (group size must be >= 2).
8. If uncertain, prefer conservative behavior (output [] or fewer merges).
9. Never merge only because labels/ids look related.

Candidate instance ids:
{instance_id_list}
\end{lstlisting}

\begin{lstlisting}[
    style=promptblock,
    caption={Off-table filter prompt (Appendix~\ref{app:scene_parsing}), the third cleanup pass.},
    label={prompt:offtable}
]
You are given one segmentation visualization image of the current desk scene.

Each visible instance already has a text label drawn on the image.
Your task is ONLY to identify instance ids that should be removed because they are
clearly outside the tabletop work area or clearly not on the desk surface.

Critical decision rule:
- Remove ONLY when you can visually confirm the instance is not supported by the
  tabletop, is fully off the desk, or clearly belongs to background/outer scene
  clutter rather than a tabletop object.
- Do NOT remove an instance merely because it is not the main target object.
- Do NOT remove an instance if it still appears to be a normal tabletop object on
  the desk.
- Do NOT remove an object that is partially beyond the table edge if it still
  appears stably resting on the tabletop.
- If uncertain, keep it.

You must follow these rules strictly:
1. If no removal is needed, output exactly:
[]
2. If removals are needed, output ONLY a Python-style list of instance ids, for
   example:
['box_2', 'cup_1']
3. Do not output explanations.
4. Do not output markdown code fences.
5. Only use ids from the candidate list below.
6. If uncertain, prefer conservative behavior (output [] or fewer removals).

Candidate instance ids:
{instance_id_list}
\end{lstlisting}

\begin{lstlisting}[
    style=promptblock,
    caption={Current-support detection prompt (Appendix~\ref{app:dependency}).},
    label={prompt:support}
]
You are given an image of a tabletop scene with object labels.

The scene contains exactly these objects -- use these EXACT ids and nothing else:
{object_list}

Extract only direct physical support relations between objects.

A support relation exists only when one object is physically placed on top of
another object, and the lower object supports the upper object.

Output format:
[
    (<upper_item>, <supporting_item>),
    ...
]

Rules:
1. Use ONLY the exact object ids listed above, copied verbatim -- same spelling,
   same underscores, same case. Do NOT transcribe labels off the image and do
   NOT invent names; every id you output must be one of the ids listed above.
2. Only output object-to-object support relations.
3. Do NOT include objects that are directly supported by the table.
4. Do NOT include the table as a supporting item.
5. Output only the direct supporting object, not indirect supports.
   For example, if cup is on plate and plate is on table, output only ("cup", "plate").
6. If an object merely touches another object but is not vertically supported by it,
   do not output that relation.
7. Return a valid Python list of tuples.
8. Do not output any explanation or extra text.
\end{lstlisting}

\begin{lstlisting}[
    style=promptblock,
    caption={Pairwise judging prompt (\S\ref{sec:exp-protocol}). Presentation order is swapped on the second pass.},
    label={prompt:judge}
]
You are an impartial judge comparing two photographs of a tabletop arrangement.
The FIRST image is "Image A"; the SECOND image is "Image B".

The two images may differ slightly in rendering style or object count. Do NOT
let visual style or one extra item decide the judgement. Judge the arrangement
itself: focus on placement, layout, and whether the scene satisfies the user's
request.

User request:
"{user_prompt}"

Answer the following two questions independently of each other.

Q1 -- Tidiness:
Which arrangement is more tidy and neatly organized? Consider whether items are
aligned, evenly spaced, upright, and free of messy clutter or careless overlap.

Q2 -- User request:
Which arrangement better satisfies the user's request above? Consider whether
the object placement supports the intended activity, access direction, grouping,
and any explicit spatial requirements in the request.

For EACH question pick exactly one verdict:
  "A"   -- Image A is clearly better
  "B"   -- Image B is clearly better
  "tie" -- roughly equal, or no clear winner
and give a concise reason.

Respond with ONLY a JSON object, no extra text, in exactly this form:
{
  "tidy": {"winner": "A", "reason": "..."},
  "user_intent": {"winner": "A", "reason": "..."}
}
\end{lstlisting}

\fi

\end{document}